\documentclass[a4paper,11pt]{amsart}
\usepackage{style}

\usepackage[hyperref,doi=false,url=false,isbn=false,giveninits=true,backref=true,
  style=alphabetic,maxbibnames=99,backend=bibtex,natbib=true]{biblatex}
\providecommand{\E}{\mathbb{E}}
\providecommand{\Id}{\mathrm{Id}}
\providecommand{\nhidd}{\mathbf{n}_{\mathrm{hidd}}}
\providecommand{\diag}{\operatorname{diag}}

\providecommand{\poly}{\mathsf{P}}
\providecommand{\cB}{\mathcal{B}}
\providecommand{\cU}{\mathcal{U}}

\newcommand{\Col}{\mathsf{Col}}
\newcommand{\Row}{\mathsf{Row}}
\newcommand{\Mat}{\mathsf{Mat}}
\newcommand{\Scal}{\mathsf{Scal}}
\providecommand{\sr}{\mathsf{r}}      
\newcommand{\colmul}{\textsc{ColMul}}
\newcommand{\rowmul}{\textsc{RowMul}}
\newcommand{\cononlin}{\textsc{CoNonLin}}
\newcommand{\pairl}{\textsc{Pair}}
\newcommand{\colgram}{\textsc{ColGram}}
\newcommand{\rowgram}{\textsc{RowGram}}
\newcommand{\gdl}{\textsc{GD}}

\title{Quantitative limits of tensor programs for backward passes and gradient descent}
\author{Eloy Mosig Garc\'\i a}
\address{Department of Mathematics, University of Pisa, Italy}
\email{eloy.mosig@phd.unipi.it}

\begin{document}

\begin{abstract}
  We extend the quantitative theory of Gaussian-process limits of wide random
  neural network with arbitrary architectures to backward passes, which compute gradients of the hidden states of the network. Using the tensor programs formalism,  we bound the Wasserstein distance between the
  joint law of the forward and backward variables of a finite-width network and
  its Gaussian limit. Under a non-degeneracy condition, the bound is of order
  inverse square-root of the widths, which is optimal in general. As
  consequences, we obtain the same rate for the neural tangent kernel at
  initialization and, up to a logarithmic factor, for finitely many steps of
  gradient descent in the NTK parametrization. In probability, the latter bound
  holds uniformly over a fixed training time. In $L^p$ it does not, and the error
  can become of order one after logarithmically many steps.
\end{abstract}

\maketitle

\section{Introduction}
\label{sec:intro}

Wide random neural networks are close to Gaussian processes: at initialization
their preactivations converge to a centred Gaussian process as the widths grow,
and under gradient descent in the NTK parametrization their outputs follow a
dynamics driven by a deterministic kernel \cite{jacot,Lee2020}. Tensor programs
\cite{yang1,yang2, yang2021tp2b} establish these limits for essentially every architecture, as
almost sure limits without rates. Quantitative versions concern mostly the forward
pass at initialization, for fully connected networks
\cite{BasteriTrevisan2023,Favaro2025} and for every $\netsor$
program \cite{base-article}. The tangent kernel and training also involve the
backward pass, in which the same random matrices act on the other side. To the best of our knowledge, this paper is the first work to extend the quantitative theory to tangent kernel and training for general architectures.

\emph{Setting.} We give each vector of a program a type: a column, on which
matrices act on the left, or a row, on which they act on the right. Differentials are interpreted as
rows, and a backward pass propagates them through the matrices of the forward pass,
$\sv\mapsto\sv\sW$, multiplying them coordinatewise by derivatives of the
activations. We call \emph{forward--backward} the programs in which rows read
columns but no column depends on a row (Definition~\ref{def:fb-program}); they
contain the backward passes of $\netsor$ programs whose activations have bounded
and Lipschitz derivatives (Proposition~\ref{prop:admissible}). As in
\cite{base-article}, each program has a finite-width execution, whose variables represent the actual hidden states of the finite-width network, and an infinite-width one, which represents their wide limit and in which the outputs of the matrix multiplications are Gaussian vectors with recursively computed covariances.

\emph{Main results.} For a forward--backward program whose infinite-width Gram
matrices are non-degenerate, Theorem~\ref{thm:main} gives a coupling of the two
executions such that, for every $p\ge1$,
\[
\nor{\Bigl(\frac{z^{(\ell)}-\bar z^{(\ell)}}{\kappa_\ell}\Bigr)_{\ell}}_{L^p}
\le\scc\sum_{m}\frac1{\sqrt m},
\]
jointly over all variables, with $m$ ranging on the widths of the hidden layers and with $\kappa_\ell=\sqrt{\dim z^{(\ell)}}$ for column variables and
$\kappa_\ell=1$ for row variables. We show that this rate is optimal in general (\cref{rem:optimality}). It
extends to the empirical kernels and to the tangent kernel at initialization
(Corollaries~\ref{cor:kernel-lln} and~\ref{cor:ntk}). For $T$ steps of gradient
descent in the NTK parametrization, Theorem~\ref{thm:ntk} gives, with
$N$ the minimum between the widths of the hidden layers and $\cX$ a finite set of inputs,
\[
\nor{\max_{t\le T}\max_{x\in\cX}\abs{y_t(x)-\bar y_t(x)}}_{L^p}
\le\scc\sqrt{\frac{\log N}{N}},
\]
where $y_t$ represents the output of the finite-width network and 
 $\bar y_t$ follows the limiting dynamics \eqref{eq:limit-dynamics}, driven by
the limiting tangent kernel and started from the Gaussian limit of the initial
outputs. The constant in Theorem~\ref{thm:ntk} depends on $T$ and the learning rate $\eta$. In probability, the same rate holds
uniformly over all $T$ and $\eta$ with a given training time $\eta T$
(Proposition~\ref{prop:fixed-time}); in $L^p$ it does not, and at a fixed
learning rate the error can be of order one after $\log_2N+O(1)$ steps
(Proposition~\ref{prop:breakdown}).

\emph{Related work.}
Gaussian-process limits of random networks go back to \cite{neal1996bayesian}
for one hidden layer. For deep fully connected networks they were proved in
\cite{matthews2018gaussian}, with all widths growing simultaneously, and in
\cite{lee2018deep}, with widths growing one layer at a time. They were extended
to convolutional networks \cite{novak2019bayesian,garrigaalonso2019deep}, to
attention \cite{hron2020infinite}, to every architecture expressed by a tensor
program \cite{yang0,yang1}, to non-Gaussian weights \cite{hanin2023random} and
to convergence in function space \cite{bracale2021largewidth}. The tangent
kernel was introduced in \cite{jacot}, and its limit was computed for
convolutional \cite{arora}, graph \cite{du2019graph} and recurrent
\cite{alemohammad2021recurrent} networks; its near-constancy during training
underlies the convergence of gradient descent to global minima for wide
networks \cite{du2019gradient,allenzhu2019convergence,zou2020gradient}.
Corrections of order $1/n$ to these limits were computed in
\cite{yaida2020nongaussian,dyer2020asymptotics,huang2020dynamics,roberts2022principles}.
Gradient independence was first used as a heuristic in the analysis of signal
propagation through the backward pass
\cite{schoenholz2017deep,pennington2017resurrecting}.
The backward passes and the tangent kernel at initialization
were treated qualitatively in \cite{yang2} through the language $\netsort$, with
gradient independence justified by a structural condition; here it is enforced by
the types. 
The literature on quantitative CLTs for wide neural networks is extensive; detailed comparisons follow Theorems~\ref{thm:main} and~\ref{thm:ntk} regarding the available results at initialization and training time, respectively.
Besides the works compared there, quantitative Gaussian approximations at
initialization were obtained in function space for shallow networks
\cite{eldan2021nonasymptotic,klukowski2022rate,cammarota2024quantitative,wiederhold2026lifting}
and for deep ones \cite{balasubramanian2024gaussian}, by second-order Poincaré
inequalities \cite{bordino2024nonasymptotic} and Stein's method
\cite{apollonio2025normal}, and in total variation through entropic bounds
\cite{celli2025entropic}. For shallow networks with general weights,
\cite{carvalho2023wide} expands the deviation from Gaussianity in powers of
$n^{-1/2}$ and follows it along training.

\emph{Organization.} Section~\ref{sec:programs} defines typed programs, their
executions and the non-degeneracy assumption. Section~\ref{sec:conditional}
computes the conditional laws of the weight matrices and those of the hidden states, in the finite-width and infinite-width executions. Section~\ref{sec:main} states our main results, proved
in Section~\ref{sec:proof}. Section~\ref{sec:training} extends the results to finite training steps, and
Section~\ref{sec:conclusion} discusses open directions.

\section{Typed programs}
\label{sec:programs}

Tensor programs \cite{yang1,yang2} are an abstract language for computational graphs
built from random matrices and coordinatewise nonlinearities. In
\cite{base-article} we proved quantitative Gaussian-process limits for the forward
pass of such programs. Here we extend that analysis to programs that also contain
backward passes, in which the weight matrices sampled for the forward computation
are reused, on the other side, to propagate gradients.
\cite{yang2} does this by introducing the extended language $\netsort$. Here a
lighter device suffices: we give each vector a type recording its orientation, a
column, on which matrices act on the left, or a row, on which they act on the
right. Forbidding the identification of rows with columns (condition~(1) of
Definition~\ref{def:fb-program}) keeps the columns from depending on the rows, and
gradient independence then follows from the types (Proposition~\ref{prop:gia})
instead of a condition on the readout weights.

\subsection{Notation}
\label{subsec:notation}

Elements of $\R^n=\R^{n\times1}$ are columns and elements of $\R^{1\times n}$ are
rows. For a column $z$,
$\diag(z)$ is the diagonal matrix with entries $z_i$. We write $\nor\cdot$ for the
Euclidean norm of a row or a column and the Frobenius norm of a matrix,
$\nor\cdot_{\mathrm{op}}$ for the operator norm, and
$\nor X_{L^p}:=\E\sqa{\nor X^p}^{1/p}$. The Moore--Penrose pseudo-inverse of a
matrix $A$ is denoted by $A^{+}$ \cite{Penrose_1955}; for a scalar, $t^{+}=t^{-1}$ if
$t\ne0$ and $t^{+}=0$ otherwise. For $p\ge1$, the Wasserstein distance between two
probability measures $\mu,\nu$ with finite $p$-th moments is
\[
W_p(\mu,\nu)^p:=\inf_{\gamma\in\Gamma(\mu,\nu)}\int\nor{x-y}^p\,d\gamma(x,y),
\]
where $\Gamma(\mu,\nu)$ is the set of couplings of $\mu$ and $\nu$
\cite{villani_transport}; for random variables we write $W_p(X,Y)$ for the distance
between their laws.

\subsection{Programs}
\label{subsec:programs}

A program declares variables of four types, and we record the type and the
dimension of a variable with a colon:
\begin{itemize}
\item $\sz:\Col(n)$, a column of $\R^n$;
\item $\sv:\Row(n)$, a row of $\R^{1\times n}$, that is, a covector on $\Col(n)$;
\item $\ss:\Scal$, a real number;
\item $\sW:\Mat(n,m)$, a matrix of $\R^{n\times m}$, that is, a linear map
  $\R^m\to\R^n$.
\end{itemize}
The \emph{inputs} of a program are columns (\emph{data}) and rows (\emph{seeds}),
which are deterministic, and matrices, which are random
(see Subsection~\ref{subsec:executions}).

The duality pairing $\sv\sh$ for $\sv:\Row(n)$ and $\sh:\Col(n)$ is canonical. The
identifications $\sh^\flat=\sh^\top$ and $\sv^\sharp=\sv^\top$, and the Gram products
$\sh^\top\sk$, $\sv\sv'^\top$, use the Euclidean metric. Through these identifications a row may be used
where a column is expected, and conversely.

\begin{definition}[Typed program primitives]
\label{def:program}
A program is a finite sequence of lines, each of which declares a new variable from
previously declared ones by one of the following instructions, with
dimension-compatible inputs:
\begin{center}
\small\renewcommand{\arraystretch}{1.3}\setlength{\tabcolsep}{4pt}
\begin{tabular}{lll}
\colmul:   & $\sg=\sW\sh$, & $\sW:\Mat(n,m)$, $\sh:\Col(m)$, $\sg:\Col(n)$;\\
\rowmul:   & $\su=\sv\sW$, & $\sv:\Row(n)$, $\su:\Row(m)$;\\
\nonlin:   & $\sh=\varphi(\sz_1,\dots,\sz_k;\ss)$, & $\sz_i:\Col(n)$, $\sh:\Col(n)$, componentwise;\\
\cononlin: & $\sv=\sum_{i}\su_i\,D_{j_i}\varphi_i(\sz_1,\dots,\sz_k;\ss)$, & $\su_i:\Row(n)$, $\sz_j:\Col(n)$, $\sv:\Row(n)$;\\
\pairl:    & $\ss=\sv\sh$, & $\sv:\Row(n)$, $\sh:\Col(n)$;\\
\colgram:  & $\ss=\sh^\top\sk$, & $\sh,\sk:\Col(n)$;\\
\rowgram:  & $\ss=\sv\sv'^\top$, & $\sv,\sv':\Row(n)$;\\
\gdl:      & $\sW'=\sW-\eta_\sW\sum_{j=1}^{J}\sk_j\sh_j^\top$, & $\sk_j:\Col(n)$, $\sh_j:\Col(m)$.
\end{tabular}
\end{center}
Here $\ss=(\ss_1,\dots,\ss_q)$ are scalars, $\varphi,\varphi_i:\R^k\times\R^q\to\R$ act
componentwise, and $D_j\varphi$ is the Jacobian of $\varphi$ in its $j$-th argument,
the diagonal matrix $\diag(\partial_j\varphi(\sz_1,\dots,\sz_k;\ss))$; we write
$\chi_i:=\partial_{j_i}\varphi_i$, so that a \cononlin\ line reads
$\sv=\sum_i\su_i\diag(\chi_i(\sz;\ss))$. In a \gdl\ line the learning rate
$\eta_\sW>0$ and the number of terms $J\in\N$ are deterministic. We denote by $M$ the number of lines of a program.
\end{definition}

Programs with input columns and matrices only, and with \colmul\ and \nonlin\ lines
without scalar arguments, are the $\netsor$ programs of \cite{yang1} in the form
used in \cite{base-article}: columns are the $\sH$-vars, and outputs of \colmul\
lines the $\sG$-vars.

\begin{definition}[Hidden widths; structural constants]
\label{def:structural}
A dimension $n$ is a \emph{hidden width} if some output of a \colmul\ or \rowmul\
line of shape $n$ has a descendant, possibly itself, that is later used as the argument of a \colmul\
or \rowmul\ line; the collection of hidden widths is denoted by $\nhidd$, and the
dimensions of the data and seeds by $\nin$. We assume that no data or seed has a hidden width as
dimension: $\nin\cap\nhidd=\emptyset$. Quantities that stay fixed as the hidden widths
grow, e.g. the number of lines and their dependency pattern, the data and seeds, the
dimensions in $\nin$, the functions of the \nonlin\ and \cononlin\ lines and their
regularity constants, the exponent $p$ of the Wasserstein distance, are called
\emph{structural constants}. For the remainder of the article we write $\scc<\infty$ for a constant depending only on
structural constants, and allow its value to change from line to line.
\end{definition}

\subsection{Backward passes}
\label{subsec:backward-passes}

Let $\cT$ be a program built from \colmul\ and \nonlin\ lines, with output
$\sy:\Col(d_{\mathrm{out}})$, and let $f:=\se\sy$ (a \pairl\ line) for some
$\se:\Row(d_{\mathrm{out}})$.
The seed $\se$ selects what is propagated: backpropagation does not compute the
Jacobian of $\sy$, a matrix, but its product $\se\,\partial\sy/\partial\sz$ with one
row, which is the gradient of the scalar $f$. Taking for $\se$ a coordinate row gives
the gradient of one output coordinate; for a loss $\mathcal L(\sy)$, taking
$\se=\partial\mathcal L/\partial\sy$ gives the gradient of $\mathcal L$, since
$\partial\mathcal L/\partial\sz=(\partial\mathcal L/\partial\sy)(\partial\sy/\partial\sz)$.
Gradients of $f$ are covectors, $df=\frac{\partial f}{\partial\sz}\,d\sz$, hence rows:
\begin{equation}
\label{eq:uv-notation}
\sv_{\sg}:=\frac{\partial f}{\partial\sg}:\Row(\dim\sg),
\qquad
\su_{\sh}:=\frac{\partial f}{\partial\sh}:\Row(\dim\sh).
\end{equation}
The chain rule reads, for $\sg=\sW\sh$ and $\sh=\psi(\sg_1,\dots,\sg_q)$,
\begin{equation}
\label{eq:chain-rule}
\su_{\sh}=\sv_{\sg}\sW\ \ (\rowmul),
\qquad
\sv_{\sg_r}=\su_{\sh}\,D_r\psi(\sg_1,\dots,\sg_q)\ \ (\cononlin),
\qquad
\sv_{\sy}=\se,
\end{equation}
contributions being summed (again a \cononlin\ line) when a variable is the argument
of several lines. The backward pass mirrors the forward one line by line,
\[
\begin{array}{lll}
\text{forward:}&\sg^{(\ell+1)}=\sW^{(\ell+1)}\sh^{(\ell)}\ \ (\colmul),&\sh^{(\ell)}=\varphi(\sg^{(\ell)})\ \ (\nonlin),\\[2pt]
\text{backward:}&\su^{(\ell)}=\sv^{(\ell+1)}\sW^{(\ell+1)}\ \ (\rowmul),&\sv^{(\ell)}=\su^{(\ell)}D\varphi(\sg^{(\ell)})\ \ (\cononlin),
\end{array}
\]
and the weight gradients are the rank-one matrices
$\nabla_{\sW^{(\ell)}}f=\sv^{(\ell)\sharp}\sh^{(\ell-1)\top}$, the update of a
\gdl\ line with $\sk=\sv^{(\ell)\sharp}$. The metric enters only at this last step,
through $\sharp$, to turn the differential $d\sW\mapsto\sv^{(\ell)}\,d\sW\,\sh^{(\ell-1)}$
into a matrix.

\subsection{Forward--backward programs}
\label{subsec:fb-programs}

Theorem~\ref{thm:main} applies to the following class of programs. It extends the
$\netsor$ programs of \cite{base-article}, made of columns only, by rows propagated
through the transposed matrices, and it contains the backward passes of
Subsection~\ref{subsec:backward-passes} (Proposition~\ref{prop:admissible}). It plays
the role of the BP-like $\netsort$ programs of \cite[Definition~A.3]{yang2}, which
include the backward passes of networks whose readout weights are not used elsewhere
\cite[Condition~1 and Remark~A.4]{yang2}. The rows read the columns, but nothing
flows back from the rows into the columns, which is condition~(1), nor from the
observables, which is condition~(2). Training violates condition~(1)
(Section~\ref{sec:training}).

\begin{definition}[Forward--backward programs]
\label{def:fb-program}
A program is \emph{forward--backward} if:
\begin{enumerate}
\item it contains no \gdl\ lines and does not use the identifications $\sharp,\flat$;
\item scalar variables are not arguments of later lines (they are observables);
\item the functions $\varphi$ are Lipschitz, the $\chi_i$ bounded and Lipschitz;
\item the row arguments of \cononlin\ lines are not seeds;
\item the output dimension of every \rowmul\ line is in $\nhidd$.
\end{enumerate}
\end{definition}

In a forward--backward program no column depends on a row or on a scalar: by
Definition~\ref{def:program} the only instructions with a $\Col$ output are \colmul\
and \nonlin, whose arguments are columns, matrices and scalars, the last being
excluded by (2), and a row could enter them only through $\sharp$, which is
excluded by (1). Moving all column lines first, in their original order, therefore
respects the dependency pattern. We always take forward--backward programs in this
order, which we call the \emph{column-first order}: the column lines are $1,\dots,\ell_0$ and form a $\netsor$ program, followed
by the row and scalar lines; in particular, for every $\Mat$-input all \colmul\
lines precede all \rowmul\ lines.

\begin{proposition}[Backward passes are forward--backward programs]
\label{prop:admissible}
Let $\cT$ be a program of \colmul\ and \nonlin\ lines whose functions have bounded
and Lipschitz partial derivatives, and whose output $\sy$ is produced by a \colmul\
line and is the argument of no other line. Then $\cT$ followed by its backward pass
\eqref{eq:chain-rule}, without the backward lines whose output length is not a hidden
width, is a forward--backward program.
\end{proposition}
\begin{proof}
The lines of $\cT$ are \colmul\ and \nonlin\ lines on columns, with Lipschitz
functions. The lines created by \eqref{eq:chain-rule} are of two kinds: for each
\colmul\ line $\sg=\sW\sh$ of $\cT$ the \rowmul\ line $\su_\sh=\sv_\sg\sW$, and for
each \nonlin\ line $\sh=\psi(\sg_1,\dots,\sg_q)$ the \cononlin\ lines
$\sv_{\sg_r}=\su_\sh D_r\psi(\sg_1,\dots,\sg_q)$, with
$\chi=\partial_r\psi$ bounded and Lipschitz by hypothesis; when a variable is the
argument of several lines, the sum of the contributions is a \cononlin\ line with
$\varphi_i$ the identity, so $\chi_i\equiv1$. There are no \gdl\ lines nor
identifications, and the only scalar
line, $f=\se\sy$, is not used later: (1)--(3) hold. Since $\sy$ is produced by a
\colmul\ line $\sy=\sW\sh$ and is not the argument of other lines, the seed
$\sv_\sy=\se$ enters only $\su_\sh=\se\sW$, so (4) holds; (5) holds because the
backward lines with output length not in $\nhidd$ have been removed. The remaining
lines do not use the removed ones: a \cononlin\ line has rows of the length of its
output, and the row argument $\sv_\sg$ of a remaining \rowmul\ line
$\su_\sh=\sv_\sg\sW$ is either the seed or has hidden length, since a \colmul\ output
$\sg\ne\sy$ that is an ancestor of $\sy$ is followed, on the way to $\sy$, by a
\colmul\ line whose argument has the length of $\sg$.
\end{proof}

The hypothesis on the partial derivatives is stronger than the Lipschitz assumption
of \cite{base-article}, since they become the coefficients $\chi_i$. It holds for
$\tanh$, the logistic function, GELU and softplus, and other regular approximations of the ReLU, but not for ReLU itself.

\subsection{Executions}
\label{subsec:executions}

As in \cite{base-article}, we realize a program in two ways: at finite
width, with random matrices, and at infinite width, where the matrices are not
realized and the vectors they produce are Gaussian, with covariances computed
recursively.

\begin{definition}[Executions]
\label{def:executions}
Let $\cT$ be a forward--backward program. In both executions, input columns and
rows are realized as the given deterministic vectors, and \nonlin\ and \cononlin\
lines by applying the corresponding functions coordinatewise.
\begin{itemize}
\item \emph{Finite width.} Every $\sW:\Mat(n,m)$ is realized as a random matrix
  $W\in\R^{n\times m}$ with i.i.d.\ $\cN(0,\tfrac1m)$ entries, independent across
  $\Mat$-inputs. A \colmul\ line $\sg=\sW\sh$ is realized as the random vector
  $g=Wh\in\R^n$ and a \rowmul\ line $\su=\sv\sW$ as $u=vW\in\R^{1\times m}$, with the
  same sample of $W$ in all lines; a \colgram, \rowgram\ or \pairl\ line as the
  product $h^\top k$, $vv'^\top$ or $vh$ of the executions of its arguments. We write
  $z$ for the finite-width execution of $\sz$.
\item \emph{Infinite width.} The $\Mat$-inputs are not realized. For $\sW:\Mat(n,m)$, the outputs of the \colmul\ lines $\sg=\sW\sh$, $\sg'=\sW\sh'$ are
  jointly centred Gaussian vectors $\bar g, \bar g'$ with
  \[
  \Cov(\bar g,\bar g')=\tfrac1m\,\bar h^*\bar h'\,\Id_n,
  \]
  where the star product denotes the following inner product of square-integrable
  random vectors: for columns $\bar z,\bar z'$
  and rows $\bar r,\bar r'$ of the same length,
    \[
  \bar z^*\bar z':=\E\sqa{\bar z^\top\bar z'},
  \qquad
  \bar r\,\bar r'^*:=\E\sqa{\bar r\,\bar r'^\top},
  \]
   and, for matrices $\bar A,\bar B$ whose columns, respectively rows, are such
  vectors, $\bar A^*\bar B$ and $\bar A\bar B^*$ denote the matrices of these
  products.

  Similarly, the outputs of all \rowmul\ lines form a centred Gaussian family, independent of
  the columns, with
  \[
  \Cov(\bar u^\top,\bar u'^\top)=\tfrac1m\,\bar v\,\bar v'^*\,\Id_m
  \quad\text{for }\su=\sv\sW,\ \su'=\sv'\sW .
  \]
  In particular $\Cov(\bar g,\bar u^\top)=0$ for every \colmul\ output $\sg$ and every
  \rowmul\ output $\su$, also of the same matrix. Outputs of lines of distinct
  $\Mat$-inputs are independent. A \colgram, \rowgram\ or \pairl\ line is realized as
  the deterministic number $\bar h^*\bar k$, $\bar v\,\bar v'^*$ or $\E\sqa{\bar v\bar h}$.
  In general, we write $\bar z$ for the infinite-width execution of $\sz$.
\end{itemize}
\end{definition}

The infinite-width execution is well defined line by line, in column-first order:
the covariances of a new output involve only earlier variables and, for each
$\sW:\Mat(n,m)$, those of its \colmul\ outputs and of its \rowmul\ outputs are
$\tfrac1m$ times Gram matrices in $L^2$, tensored with $\Id_n$, respectively
$\Id_m$, hence positive semidefinite; so each new output can be realized on an
enlarged probability space. On the column lines, which form a $\netsor$ program,
this is the execution of \cite[(3)]{base-article}, except that the star product is
not divided by the length: the factor $\tfrac1m$ is carried by the variance of
$\sW$, since a \colmul\ and a \rowmul\ line of $\sW$ pair vectors of different
lengths, $m$ and $n$, and must both produce it.

For a line $\ell$, let $\cF_\ell$ and $\bF_\ell$ be the $\sigma$-algebras generated by
the finite- and infinite-width executions of the first $\ell$ lines. In column-first
order, $\bF^{\mathrm{col}}:=\bF_{\ell_0}$ is generated by the infinite-width
executions of the columns, and it is a sub-$\sigma$-algebra of $\bF_\ell$ for every
$\ell\ge\ell_0$. Fix $\sW:\Mat(n,m)$ and a line $\ell$. Let $\sg^{(i)}=\sW\sz^{(i)}$,
$i\le k$, be the \colmul\ lines of $\sW$ up to line $\ell$, and
$\su^{(i)}=\sr^{(i)}\sW$, $i\le j$, its \rowmul\ lines up to line $\ell$. We gather
their finite-width executions in
\begin{equation}
\label{eq:GHUV-matrices}
\begin{aligned}
H&:=\bra{z^{(1)},\dots,z^{(k)}}\in\R^{m\times k},
&\qquad
G&:=\bra{g^{(1)},\dots,g^{(k)}}=WH\in\R^{n\times k},
\\
V&:=\begin{pmatrix}r^{(1)}\\ \vdots\\ r^{(j)}\end{pmatrix}\in\R^{j\times n},
&\qquad
U&:=\begin{pmatrix}u^{(1)}\\ \vdots\\ u^{(j)}\end{pmatrix}=VW\in\R^{j\times m},
\end{aligned}
\end{equation}
and their infinite-width executions in the matrices $\bH,\bG,\bV,\bU$, defined in
the same way. The Gram matrices of the arguments are $H^\top H$ and $VV^\top$ at finite
width, and $\bH^*\bH$ and $\bV\bV^*$ at infinite width. We write $H_\sW$, \dots\ when
the matrix has to be specified, and drop $\ell$ when it is clear.

\begin{proposition}[Gradient independence]
\label{prop:gia}
Let $\sr:\Row(N)$ be a variable of a forward--backward program, other than a seed.
Then $\E\sqa{\bar r\mid\bF^{\mathrm{col}}}=0$; consequently
$\E\sqa{\bar r\,\bar\zeta}=0$ for every column $\bar\zeta$ obtained by applying a
function of polynomial growth coordinatewise to finitely many columns of length $N$,
and in particular every \pairl\ line $\ss=\sr\sz$ has $\bar\ss=0$. Moreover, for
every row $\sr$, seeds included, and every output $\sg$ of a \colmul\ line of length
$N$,
\begin{equation}
\label{eq:row-col-uncorrelated}
\E\sqa{\bar r\,\bar g}=0.
\end{equation}
\end{proposition}

\begin{proof}
By induction on the lines $\ell>\ell_0$. The output of a \rowmul\ line is centred
and independent of $\bF^{\mathrm{col}}$ by Definition~\ref{def:executions}. For a
\cononlin\ line $\sv=\sum_i\su_i\diag(\chi_i(\sz))$, the coefficients
$\chi_i(\bar z)$ are bounded and $\bF^{\mathrm{col}}$-measurable and, by
Definition~\ref{def:fb-program}(4), the $\su_i$ are not seeds, so
$\E\sqa{\bar v\mid\bF^{\mathrm{col}}}=\sum_i\E\sqa{\bar u_i\mid\bF^{\mathrm{col}}}\diag(\chi_i(\bar z))=0$.
The consequences follow by conditioning on $\bF^{\mathrm{col}}$, with respect to
which columns are measurable. For a seed, \eqref{eq:row-col-uncorrelated} holds
because the seed is deterministic and $\E\bar g=0$.
\end{proof}

Thus the outputs of \rowmul\ lines are independent of the columns, while the other
rows depend on them through the coefficients of \cononlin\ lines, but remain
uncorrelated with them. This is the gradient independence phenomenon from \cite{yang2}, derived
rather than postulated; uncorrelation is all that the conditional means of
Section~\ref{sec:conditional} see.

\subsection{Non-degeneracy}
\label{subsec:nondeg}

The conditional parameters of Section~\ref{sec:conditional} are built from
pseudo-inverses $t\mapsto t^{+}$ and square roots, neither of which is Lipschitz
at $0$. The following lower bound on the limiting Gram matrices keeps them away
from $0$, and makes the quantitative estimates of Section~\ref{sec:proof}
possible.
\begin{assumption}[Uniform non-degeneracy]
\label{ass:nondeg}
There is $\lambda>0$, independent of the widths, such that for every
$\sW:\Mat(n,m)$, with $\bar H_\sW$ and $\bar V_\sW$ as in \eqref{eq:GHUV-matrices}
at the last line of the program,
\[
\lmin\bigl(\tfrac1m\,\bar H_\sW^*\bar H_\sW\bigr)\ge\lambda\ \ \text{if }m\in\nhidd,
\qquad
\lmin\bigl(\bar V_\sW\bar V_\sW^*\bigr)\ge\lambda\ \ \text{if }n\in\nhidd .
\]
\end{assumption}
At an earlier line, $\tfrac1m\bH_\sW^*\bH_\sW$ and $\bV_\sW\bV_\sW^*$ are principal
submatrices of the matrices above, so by Cauchy interlacing the same lower bounds hold
at every line. By \eqref{eq:pairing-repr} below, these Gram matrices do not depend
on the hidden widths, so the assumption only asks that they be invertible.

\begin{remark}[Non-hidden widths]
\label{rem:nonhidden}
Let $n\notin\nhidd$. A line other than \colmul\ and \rowmul\ has vector arguments of
the length of its output, so a vector of length $n$ is a function of the inputs of
length $n$ and of the outputs of \colmul\ and \rowmul\ lines of shape $n$; if the
vector is the argument of a \colmul\ or \rowmul\ line, the latter do not occur, by
Definition~\ref{def:structural}. The arguments of length $n$ of \colmul\ and
\rowmul\ lines are therefore functions of the inputs alone: they are the same
deterministic vectors in both executions, and so are their Gram matrices.
\end{remark}

\subsection{Scales}
\label{subsec:scales}

For $\sW:\Mat(n,m)$ with entries of variance $\tfrac1m$ and deterministic
$h\in\R^m$, $v\in\R^{1\times n}$,
\begin{equation}
\label{eq:norm-asymmetry}
\E\nor{Wh}^2=\tfrac nm\nor h^2,
\qquad
\E\nor{vW}^2=\nor v^2 :
\end{equation}
a \colmul\ line preserves $\nor\cdot^2/\dim$, a \rowmul\ line preserves $\nor\cdot$.
In a backward pass the seed has norm of order one, and so has every row derived
from it, although it is spread over a growing number of coordinates; the same
\rowmul\ line applied to a row of norm $\sqrt n$ would return rows of that norm.

\begin{definition}[Scale constants]
\label{def:scale}
In a forward--backward program, the \emph{scale constant} of a vector variable is
\[
\kappa_\sz:=\sqrt{\dim\sz}\ \text{ if }\sz\text{ is a column},
\qquad
\kappa_\sz:=1\ \text{ if }\sz\text{ is a row}.
\]
For a scalar line with arguments $\sz,\sz'$ we set $\kappa_\ss:=\kappa_\sz\kappa_{\sz'}$.
\end{definition}

\subsection{Examples}
\label{subsec:examples}

\begin{example}[A recurrent network]
\label{ex:rnn}
The forward and backward pass of a recurrent network unrolled over two time steps,
with inputs $\sx_1,\sx_2$, form the following forward--backward program, already in
column-first order.
\begin{algorithm}
\floatname{algorithm}{Program}
\caption{Time-unrolled recurrent architecture with backpropagation}
\label{alg:rnn-backprop}
\begin{algorithmic}
\Require $\sx_1,\sx_2:\Col(d)$ \Comment{data}
\Require $\sW_x:\Mat(n,d)$, \quad $\sW_h:\Mat(n,n)$, \quad $\sW_o:\Mat(d_{\mathrm{out}},n)$
\Require $\se:\Row(d_{\mathrm{out}})$ \Comment{seed}
\State \algline $\sg_1=\sW_x\sx_1:\Col(n)$ \Comment{\colmul}
\State \algline $\sh_1=\phi(\sg_1):\Col(n)$ \Comment{\nonlin}
\State \algline $\sg_3=\sW_h\sh_1:\Col(n)$ \Comment{\colmul}
\State \algline $\sg_2=\sW_x\sx_2:\Col(n)$ \Comment{\colmul}
\State \algline $\sh_2=\psi(\sg_2,\sg_3):\Col(n)$ \Comment{\nonlin}
\State \algline $\sy=\sW_o\sh_2:\Col(d_{\mathrm{out}})$ \Comment{\colmul}
\State \algline $\su_2=\se\sW_o:\Row(n)$ \Comment{\rowmul}
\State \algline $\sv_2=\su_2D_1\psi(\sg_2,\sg_3):\Row(n)$ \Comment{\cononlin}
\State \algline $\sv_3=\su_2D_2\psi(\sg_2,\sg_3):\Row(n)$ \Comment{\cononlin}
\State \algline $\su_1=\sv_3\sW_h:\Row(n)$ \Comment{\rowmul}
\State \algline $\sv_1=\su_1D\phi(\sg_1):\Row(n)$ \Comment{\cononlin}
\end{algorithmic}
\end{algorithm}
Here $\su_i:=\su_{\sh_i}$ and $\sv_i:=\sv_{\sg_i}$. The input gradients
$\su_{\sx_1},\su_{\sx_2}$ are not computed, $d$ not being a hidden width; the only
hidden width is $n$. The weight gradients, $\sv_1^\sharp\sx_1^\flat+\sv_2^\sharp\sx_2^\flat$
for $\sW_x$, $\sv_3^\sharp\sh_1^\flat$ for $\sW_h$ and $\se^\sharp\sh_2^\flat$ for $\sW_o$,
need only these lines, but forming them requires the identifications $\sharp$ and
$\flat$.
The scale constants are $\kappa_{\sg_i}=\kappa_{\sh_i}=\sqrt n$,
$\kappa_\sy=\sqrt{d_{\mathrm{out}}}$ and $\kappa=1$ for every row, and they are the
actual orders of magnitude: for instance
$\E\nor{\bar g_1}^2=\tfrac nd\nor{x_1}^2$, and the readout \rowmul\ at line~7 preserves
the norm of the seed, $\E\nor{\bar u_2}^2=\nor e^2$, while spreading it over $n$
coordinates; line~10 preserves the norm again. Lines~8, 9
and~11 are \cononlin\ lines, linear in $\su_2$, resp.\ $\su_1$, with coefficients
depending on columns.
\end{example}

\section{Conditional laws}
\label{sec:conditional}

Throughout this section the program is forward--backward. In both executions,
conditionally on the previous lines, the output of a \colmul\ or \rowmul\ line is
Gaussian. At finite width this follows from conditioning the Gaussian matrices on
the observations made so far; we set up that recursion, solve it in closed form,
and show that the same formulas describe the infinite-width execution. We then
derive the coordinatewise structure of the infinite-width execution.

\subsection{Conditional parameters}
\label{subsec:cond-params}

Let $W\in\R^{n\times m}$ be Gaussian with mean $\mu$ and separable covariance
$L\otimes R$, that is $\Cov\bra{W_{ab},W_{cd}}=L_{ac}R_{bd}$, with $L\in\R^{n\times n}$
and $R\in\R^{m\times m}$ positive semidefinite. For a deterministic column
$z\in\R^m$ and row $r\in\R^{1\times n}$, $Wz\sim\cN\bra{\mu z,\ (z^\top Rz)\,L}$ and
$rW\sim\cN\bra{r\mu,\ (rLr^\top)\,R}$, the covariance of a row being that of its
transpose. If $(X,Y)$ is jointly Gaussian, then conditionally on $Y=y$ the
variable $X$ is Gaussian with
\begin{equation}
\label{eq:conditional-gaussian}
\mu_{X\mid Y=y}=\mu_X+\Sigma_{XY}\Sigma_Y^{+}\bra{y-\mu_Y},
\qquad
\Sigma_{X\mid Y=y}=\Sigma_X-\Sigma_{XY}\Sigma_Y^{+}\Sigma_{YX},
\end{equation}
see e.g.\ \cite{rao1973linear,Ando2005}; for matrix-valued variables, covariances
are $4$-index tensors and the products are tensor contractions, as in
\cite[Section~3.2]{base-article}. Conditioning on a \emph{right} observation $Wz=g$
by \eqref{eq:conditional-gaussian}, with $\Sigma_{W,Wz}=L\otimes Rz$
and $\Sigma_{Wz}^{+}=(z^\top Rz)^{+}L^{+}$, and using $LL^{+}L=L$ in the covariance,
gives again a Gaussian matrix with separable covariance, in which only the mean and
$R$ have changed. Conditioning on a \emph{left} observation $rW=u$ is the same
computation applied to $W^\top$, which has mean $\mu^\top$ and covariance
$R\otimes L$, and changes only the mean and $L$. The resulting formulas are the
first lines of \eqref{eq:update-col} and \eqref{eq:update-row} below.

In the finite-width execution, conditionally on $\cF_\ell$, each $\sW:\Mat(n,m)$ is
therefore Gaussian with separable covariance, with \emph{conditional parameters}
$\mu_{\sW\mid\cF_\ell}\in\R^{n\times m}$, $L_{\sW\mid\cF_\ell}\in\R^{n\times n}$ and
$R_{\sW\mid\cF_\ell}\in\R^{m\times m}$, initialized at $\mu_{\sW\mid\cF_0}=0$,
$L_{\sW\mid\cF_0}=\tfrac1m\Id_n$ and $R_{\sW\mid\cF_0}=\Id_m$; distinct $\Mat$-inputs
remain conditionally independent. In the infinite-width execution we define the
\emph{barred parameters} $\bmu_{\sW\mid\bF_\ell}$, $\bL_{\sW\mid\bF_\ell}$,
$\bR_{\sW\mid\bF_\ell}$ by the same initial values and the second lines of
\eqref{eq:update-col} and \eqref{eq:update-row}, which are the first lines with
products of executed vectors replaced by their expectations. Only the \colmul\ and
\rowmul\ lines of $\sW$ change its parameters. Abbreviating $\mu,L,R$ and
$\bmu,\bL,\bR$ for the parameters at $\ell-1$:
\begin{itemize}
\item if line $\ell$ is $\sg=\sW\sz$, then
  $g\mid\cF_{\ell-1}\sim\cN\bra{\mu z,\ (z^\top Rz)\,L}$, the factors $L$, $\bL$ do
  not change, and
  \begin{equation}
  \label{eq:update-col}
  \begin{aligned}
  \mu_{\sW\mid\cF_\ell}&=\mu+LL^{+}(g-\mu z)\,(z^\top Rz)^{+}\,(Rz)^\top,
  &
  R_{\sW\mid\cF_\ell}&=R-Rz\,(z^\top Rz)^{+}\,(Rz)^\top,
  \\
  \bmu_{\sW\mid\bF_\ell}&=\bmu+\bL\bL^{+}(\bar g-\bmu\bar z)\,(\bar z^*\bR\bar z)^{+}\,(\bR\bar z)^*,
  &
  \bR_{\sW\mid\bF_\ell}&=\bR-\bR\bar z\,(\bar z^*\bR\bar z)^{+}\,(\bR\bar z)^*;
  \end{aligned}
  \end{equation}
\item if line $\ell$ is $\su=\sr\sW$, then
  $u\mid\cF_{\ell-1}\sim\cN\bra{r\mu,\ (rLr^\top)\,R}$, the factors $R$, $\bR$ do
  not change, and
  \begin{equation}
  \label{eq:update-row}
  \begin{aligned}
  \mu_{\sW\mid\cF_\ell}&=\mu+Lr^\top\,(rLr^\top)^{+}\,(u-r\mu)\,RR^{+},
  &
  L_{\sW\mid\cF_\ell}&=L-Lr^\top\,(rLr^\top)^{+}\,rL,
  \\
  \bmu_{\sW\mid\bF_\ell}&=\bmu+\bL\bar r^*\,(\bar r\bL\bar r^*)^{+}\,(\bar u-\bar r\bmu)\,\bR\bR^{+},
  &
  \bL_{\sW\mid\bF_\ell}&=\bL-\bL\bar r^*\,(\bar r\bL\bar r^*)^{+}\,\bar r\bL;
  \end{aligned}
  \end{equation}
\item any other line changes nothing.
\end{itemize}
For programs with \colmul\ and \nonlin\ lines only, the finite-width recursion is
that of \cite[Section~3.2]{base-article}, up to the projector $LL^{+}$, which is then
the identity.

In the second lines of \eqref{eq:update-col} and \eqref{eq:update-row} the
arguments $\bar g, \bar z, \bar u$ and $\bar r$ are random vectors, but the products between them are
deterministic. Precisely, columns of length $m$ are elements of the Hilbert space
$L^2(\Omega;\R^m)$ with inner product $\bar x^*\bar y=\E\sqa{\bar x^\top\bar y}$, and rows
of length $n$ of $L^2(\Omega;\R^{1\times n})$ with $\bar r\bar r'^*$. 
We will show that on these spaces
$\bR$ and $m\bL$ are orthogonal projectors (Lemma~\ref{lem:struct-cov}). Each update of the mean adds a term $\bar X\otimes\bar Y$,
with $\bar X$ a random column of length $n$ and $\bar Y$ a random row of length $m$, so
that $\bmu$ is a finite sum $\sum_i\bar X_i\otimes\bar Y_i$, acting on a column $\bar h$ by
$\sum_i\bar X_i\,\E\sqa{\bar Y_i\bar h}$ and on a row $\bar r$ by $\sum_i\E\sqa{\bar r\bar X_i}\,\bar Y_i$.

Statements in this section are given for both executions. Proofs are written
for the finite-width execution; the infinite-width ones are the same, with every
variable, parameter and $\sigma$-algebra barred and every product of executed
vectors replaced by its expectation: $x^\top y$ by $\bar x^*\bar y$, $xy^\top$ by
$\bar x\bar y^*$, and a product $rz$ of a row and a column by $\E\sqa{\bar r\bar z}$.
The places where they need a separate argument are indicated.

\subsection{Two facts of linear algebra}
\label{subsec:linalg}

We collect two elementary facts about matrices, neither of which involves the
program: the first governs the covariance factors, the second the conditional mean.
Both hold verbatim in any real Hilbert space, in particular in $L^2$. For $N\in\N$,
$w\in\R^N$ and $M\in\R^{N\times N}$ symmetric positive semidefinite, set
\begin{equation}
\label{eq:one-step-update}
\Phi_w(M):=M-\bra{Mw}\bra{w^\top Mw}^{+}\bra{w^\top M}.
\end{equation}
This is the generalized Schur complement of $w^\top Mw$ in the matrix with
blocks $M$, $Mw$, $w^\top M$, $w^\top Mw$ \cite{schurcompl}, that is, the conditional
covariance of a Gaussian vector with covariance $M$ given its projection on $w$.
Schur complements and pseudo-inverses are understood in the operator-theoretic sense
\cite{Ando2005}, therefore the lemmas below hold in any Hilbert space.
By \eqref{eq:update-col}--\eqref{eq:update-row}, the covariance factors evolve by
iterated applications of these maps,
\begin{equation}
\label{eq:updates-as-Phi}
R_{\sW\mid\cF_\ell}=\Phi_{z}\bra{R_{\sW\mid\cF_{\ell-1}}},
\qquad
L_{\sW\mid\cF_\ell}=\Phi_{r^\top}\bra{L_{\sW\mid\cF_{\ell-1}}},
\end{equation}
according to whether line $\ell$ is $\sg=\sW\sz$ or $\su=\sr\sW$, the other factor
being unchanged.

\begin{lemma}[Iterated projection update]
\label{lem:iterated-projection}
Let $N\in\N$, let $P_0\in\R^{N\times N}$ be an orthogonal projector, let
$\lambda>0$ and let $w_1,\dots,w_r\in\R^N$. Then
\[
\Phi_{w_r}\circ\dots\circ\Phi_{w_1}\bra{\lambda P_0}=\lambda\,\Pi ,
\]
where $\Pi$ is the orthogonal projector onto
$\im P_0\cap\spann\cur{w_1,\dots,w_r}^{\perp}$. In particular $\Pi$ depends on
$w_1,\dots,w_r$ only through their span, and for $P_0=\Id_N$, writing
$W:=\bra{w_1,\dots,w_r}\in\R^{N\times r}$,
\begin{equation}
\label{eq:iterated-projector}
\Phi_{w_r}\circ\dots\circ\Phi_{w_1}\bra{\lambda\Id_N}
=\lambda\bra{\Id_N-WW^{+}} .
\end{equation}
\end{lemma}

\begin{proof}
Since $w^\top(\lambda M)w=\lambda\,w^\top Mw$ is a nonnegative scalar and
$(\lambda a)^{+}=\lambda^{-1}a^{+}$ for $\lambda>0$ and $a\ge0$, each $\Phi_w$ is
positively homogeneous of degree one,
\[
\Phi_w(\lambda M)
=\lambda M-\lambda^2\bra{Mw}\lambda^{-1}\bra{w^\top Mw}^{+}\bra{w^\top M}
=\lambda\,\Phi_w(M),
\]
so $\lambda$ factors out of the whole composition and we may take $\lambda=1$. It
is then enough to show that $\Phi_w(P)$ is the orthogonal projector onto
$\im P\cap\cur w^{\perp}$ for every orthogonal projector $P$: iterating gives the
projector onto
$\im P_0\cap\cur{w_1}^{\perp}\cap\dots\cap\cur{w_r}^{\perp}
=\im P_0\cap\spann\cur{w_1,\dots,w_r}^{\perp}$, a subspace that depends only on the
span; and for $P_0=\Id_N$ that subspace is $\bra{\im W}^{\perp}$, whose projector is
$\Id_N-WW^{+}$.

If $Pw=0$, then $w^\top Pw=0$, so $\Phi_w(P)=P$, while $w\perp\im P$ gives
$\im P\cap\cur w^{\perp}=\im P$. If $Pw\ne0$, then $w^\top Pw=\nor{Pw}^2>0$ and
$\Phi_w(P)=P-\bra{w^\top Pw}^{-1}Pww^\top P$, which is symmetric and satisfies
\[
\Phi_w(P)^2
=P-2\,\frac{Pww^\top P}{w^\top Pw}
+\frac{Pw\bra{w^\top Pw}w^\top P}{\bra{w^\top Pw}^2}
=\Phi_w(P),
\]
hence is an orthogonal projector. For every $x\in\R^N$ we have
$\Phi_w(P)x\in\im P$ and
$w^\top\Phi_w(P)x=w^\top Px-\bra{w^\top Pw}\bra{w^\top Pw}^{-1}w^\top Px=0$, so
$\im\Phi_w(P)\subseteq\im P\cap\cur w^{\perp}$; conversely, if
$y\in\im P\cap\cur w^{\perp}$, then $Py=y$ and $w^\top y=0$, so $\Phi_w(P)y=y$. The
claim follows by uniqueness of the orthogonal projector onto a subspace.
\end{proof}

The second tool is the classical formula of Greville \cite{greville}\ for the pseudo-inverse of a
matrix to which one column has been appended, in the form in which we shall use it.

\begin{lemma}[Rank-one update of $BA^{+}$]
\label{lem:greville}
Let $A\in\R^{N\times r}$ and $a\in\R^{N}$, set $A':=\bra{A,a}$ and
$a^\perp:=\bra{\Id_N-AA^{+}}a$. Let $B\in\R^{q\times r}$ and $\beta\in\R^{q}$, and
write $B':=\bra{B,\beta}$.
\begin{enumerate}
\item[\emph{(i)}] If $a^\perp\ne0$, then
\begin{equation}
\label{eq:greville}
B'A'^{+}=BA^{+}+\bra{\beta-BA^{+}a}\frac{a^{\perp\top}}{\nor{a^\perp}^2},
\qquad
A'A'^{+}=AA^{+}+\frac{a^\perp a^{\perp\top}}{\nor{a^\perp}^2}.
\end{equation}
\item[\emph{(ii)}] If $a^\perp=0$, then $A'A'^{+}=AA^{+}$, and $B'A'^{+}=BA^{+}$
provided $\beta=BA^{+}a$.
\end{enumerate}
\end{lemma}
 
\begin{proof}
Greville's formula for the pseudo-inverse of a matrix with one column appended
gives
\[
A'^{+}=\begin{pmatrix}A^{+}-A^{+}ab^\top\\ b^\top\end{pmatrix},
\qquad
b=\frac{a^\perp}{\nor{a^\perp}^2}\ \text{ if }a^\perp\ne0,
\]
and $b=\bra{1+\nor{A^{+}a}^2}^{-1}\bra{A^{+}}^\top A^{+}a$ otherwise. Multiplying
on the left by $B'=\bra{B,\beta}$ yields, in both cases,
\begin{equation}
\label{eq:greville-generic}
B'A'^{+}=BA^{+}+\bra{\beta-BA^{+}a}b^\top .
\end{equation}
Taking $B=A$ and $\beta=a$ in \eqref{eq:greville-generic} gives
$A'A'^{+}=AA^{+}+a^\perp b^\top$, which is the second identity in \emph{(i)} and,
when $a^\perp=0$, the first assertion of \emph{(ii)}. The second assertion of
\emph{(ii)} is immediate from \eqref{eq:greville-generic}, the value of $b$ being
irrelevant once the residual vanishes.
\end{proof}
 
Part \emph{(ii)} is stated so that the explicit form of $b$ in the degenerate case
is never needed: in both applications in Lemma~\ref{lem:struct-mean} the residual $\beta-BA^{+}a$ vanishes
whenever $a^\perp$ does.

\subsection{Projections onto the observed directions}
\label{subsec:observations}

Fix $\sW:\Mat(n,m)$ and a line $\ell$, let $H,G,V,U$ be as in
\eqref{eq:GHUV-matrices}, and set
\begin{equation}
\label{eq:PQ}
P:=HH^{+}\in\R^{m\times m},
\qquad
Q:=V^{+}V\in\R^{n\times n},
\end{equation}
the orthogonal projections onto the span of the column arguments and onto the span
of the transposed row arguments. In the infinite-width execution $\bP,\bQ$ are
defined in the same way, as operators, the pseudo-inverses being taken for the star
product, e.g.\ $\bH^{+}=(\bH^*\bH)^{+}\bH^*$.

At finite width, $P$ and $Q$ have a simple  geometric\ meaning. For deterministic
orthogonal projectors $P,Q$, the four blocks
\[
W=QWP+QW(\Id_m-P)+(\Id_n-Q)WP+(\Id_n-Q)W(\Id_m-P)
\]
of a matrix with i.i.d.\ $\cN(0,\tfrac1m)$ entries are independent, being images of
$W$ under orthogonal projections of $\R^{n\times m}$ with orthogonal ranges. A \colmul\
line $\sg=\sW\sh$ observes $W$ on the span of its argument, so the column
observations determine $WP=GH^{+}$; a \rowmul\ line $\su=\sv\sW$ observes $W$ on the
left, so the row observations determine $QW=V^{+}U$. The first three blocks are thus
determined by the observations, and one expects the conditional law of $W$ to be
that of the fourth block, shifted by the other three. This is only a heuristic:
the arguments are random and depend on $W$ through the previous lines. The structure
lemmas below show that it is nonetheless correct, in both executions.

\subsection{Structure lemmas}
\label{subsec:structure}

We determine the conditional parameters in closed form. By the column-first order of forward-backward programs (see \cref{subsec:fb-programs}),
all \colmul\ lines of $\sW$ precede its \rowmul\ lines: up to line $\ell$, either only
\colmul\ lines of $\sW$ have occurred, and then $V$ and $U$ are empty and $Q=0$, or all
$k$ of them have, followed by $j\ge1$ \rowmul\ lines, and then $H$, $G$ and $P$ are
fixed.

\begin{lemma}[Covariance factors]
\label{lem:struct-cov}
For every $\ell$,
\[
L_{\sW\mid\cF_\ell}=\tfrac1m\bra{\Id_n-Q},
\qquad
R_{\sW\mid\cF_\ell}=\Id_m-P ,
\]
 and in the infinite-width execution
\[
\bL_{\sW\mid\bF_\ell}=\tfrac1m\bra{\Id_n-\bQ},
\qquad
\bR_{\sW\mid\bF_\ell}=\Id_m-\bP .
\]
\end{lemma}

\begin{proof}
By \eqref{eq:updates-as-Phi}, on the pair $(L,R)$ a \colmul\ line acts as
$\Id\times\Phi_z$, a \rowmul\ line as $\Phi_{r^\top}\times\Id$, and every other line
trivially, so
\[
\bra{L_{\sW\mid\cF_\ell},R_{\sW\mid\cF_\ell}}
=\Bigl(\Phi_{r^{(j)\top}}\circ\dots\circ\Phi_{r^{(1)\top}}\bigl(\tfrac1m\Id_n\bigr),\
\Phi_{z^{(k)}}\circ\dots\circ\Phi_{z^{(1)}}\bra{\Id_m}\Bigr).
\]
By \eqref{eq:iterated-projector} with $\lambda=1$, the second entry is
$\Id_m-HH^{+}=\Id_m-P$; with $\lambda=\tfrac1m$ and the columns $r^{(i)\top}$, that is
the matrix $V^\top$, the first is $\tfrac1m\bra{\Id_n-V^\top V^{\top+}}=\tfrac1m\bra{\Id_n-Q}$,
since $V^\top V^{\top+}=(V^{+}V)^\top=Q$.
\end{proof}

We turn to the conditional mean. Let $G,H,U,V$ and $P,Q$ be as in \eqref{eq:GHUV-matrices}
and \eqref{eq:PQ} at line $\ell-1$, $\mu_\ell:=\mu_{\sW\mid\cF_\ell}$, and for the
argument of line $\ell$ set
\begin{equation}
\label{eq:perp}
z^\perp:=\bra{\Id_m-P}z,
\qquad
r^\perp:=r\bra{\Id_n-Q}.
\end{equation}
Substituting Lemma~\ref{lem:struct-cov} into \eqref{eq:update-col}--\eqref{eq:update-row}:
for a \colmul\ line no \rowmul\ line of $\sW$ has occurred, so $L=\tfrac1m\Id_n$,
$LL^{+}=\Id_n$, $z^\top Rz=\nor{z^\perp}^2$ and $(Rz)^\top=z^{\perp\top}$; for a \rowmul\
line $Lr^\top=\tfrac1m r^{\perp\top}$, $rLr^\top=\tfrac1m\nor{r^\perp}^2$ and
$RR^{+}=\Id_m-P$. Hence
\begin{align}
\label{eq:mu-col-reduced}
\mu_\ell&=\mu_{\ell-1}+\bra{g-\mu_{\ell-1}z}\frac{z^{\perp\top}}{\nor{z^\perp}^2},
\\
\label{eq:mu-row-reduced}
\mu_\ell&=\mu_{\ell-1}+\frac{r^{\perp\top}}{\nor{r^\perp}^2}\bra{u-r\mu_{\ell-1}}\bra{\Id_m-P},
\end{align}
whenever the orthogonal component does not vanish; when it does, the pseudo-inverse
vanishes and $\mu_\ell=\mu_{\ell-1}$.

\begin{lemma}[Conditional mean]
\label{lem:struct-mean}
For every $\ell$,  with $G,H,U,V$ and $P,Q$ taken at line $\ell$,
\begin{equation}
\label{eq:mu-closed}
\mu_{\sW\mid\cF_\ell}=GH^{+}+V^{+}U\bra{\Id_m-P};
\end{equation}
in particular $\mu_{\sW\mid\cF_\ell}=GH^{+}$ as long as no \rowmul\ line of $\sW$ has
occurred. Moreover $VG=UH$, and hence
\begin{equation}
\label{eq:mu-closed-alt}
\mu_{\sW\mid\cF_\ell}=V^{+}U+\bra{\Id_n-Q}GH^{+}.
\end{equation}
In the infinite-width execution $\E\sqa{\bV\bG}=\E\sqa{\bU\bH}=0$, and
\[
\bmu_{\sW\mid\bF_\ell}=\bG\bH^{+}+\bV^{+}\bU\bra{\Id_m-\bP}
=\bV^{+}\bU+\bra{\Id_n-\bQ}\bG\bH^{+}.
\]
\end{lemma}

\begin{proof}
At finite width $VG=UH$ is associativity, $V(WH)=(VW)H$. In the
infinite-width execution both sides vanish: $\E\sqa{\bV\bG}=0$ by
\eqref{eq:row-col-uncorrelated}, and $\E\sqa{\bU\bH}=0$ since the \rowmul\ outputs are
centred and independent of the columns.  Then \eqref{eq:mu-closed-alt} follows from \eqref{eq:mu-closed} and
$V^{+}UP=V^{+}UHH^{+}=V^{+}VGH^{+}=QGH^{+}$. We prove \eqref{eq:mu-closed} by induction
on $\ell$; at $\ell=0$ both sides vanish, and lines other than \colmul\ and \rowmul\
lines of $\sW$ do not change the $\sigma$-algebras $\cF_\ell$ and $\bF_\ell$.
 In the induction step, $G,H,U,V,P,Q$ denote the data at line $\ell-1$, as in
\eqref{eq:mu-col-reduced}--\eqref{eq:mu-row-reduced}.

\emph{\colmul\ line $\sg=\sW\sz$.} Here $V,U$ are empty, $\mu_{\ell-1}=GH^{+}$, and $H,G$
gain the columns $z,g$. If $z^\perp\ne0$, then by \eqref{eq:mu-col-reduced} and
Lemma~\ref{lem:greville}\emph{(i)} with $A=H$, $a=z$, $B=G$, $\beta=g$,
\[
\mu_\ell=GH^{+}+\bra{g-GH^{+}z}\frac{z^{\perp\top}}{\nor{z^\perp}^2}=(G,g)(H,z)^{+}.
\]
If $z^\perp=0$, then $\mu_\ell=\mu_{\ell-1}$ and $g=GH^{+}z$: at finite width the
conditional covariance $\tfrac1m\nor{z^\perp}^2\Id_n$ of $g$ vanishes, and in the
infinite-width execution this is \cite[Lemma~3.6]{base-article}.\
Lemma~\ref{lem:greville}\emph{(ii)} gives $(G,g)(H,z)^{+}=GH^{+}$.

\emph{\rowmul\ line $\su=\sr\sW$.} Here $G,H,P$ are fixed, and $V,U$ gain the rows
$r,u$. Write $b:=rV^{+}$. By the induction hypothesis, and since
$H^{+}(\Id_m-P)=0$,
\begin{equation}
\label{eq:residual-row-clean}
\bra{u-r\mu_{\ell-1}}\bra{\Id_m-P}=\bra{u-bU}\bra{\Id_m-P}.
\end{equation}
If $r^\perp\ne0$, inserting \eqref{eq:residual-row-clean} into \eqref{eq:mu-row-reduced},
\[
\mu_\ell=GH^{+}+\Bigl[V^{+}U+\frac{r^{\perp\top}}{\nor{r^\perp}^2}\bra{u-bU}\Bigr]\bra{\Id_m-P}
=GH^{+}+\binom{V}{r}^{+}\binom{U}{u}\bra{\Id_m-P},
\]
by the transpose of Lemma~\ref{lem:greville}\emph{(i)} with $A=V^\top$, $a=r^\top$,
$B=U^\top$, $\beta=u^\top$. If $r^\perp=0$, then $\mu_\ell=\mu_{\ell-1}$, and $u=bU$: at
finite width the conditional covariance $\tfrac1m\nor{r^\perp}^2(\Id_m-P)$ of $u$
vanishes, so $u=r\mu_{\ell-1}=bVGH^{+}+bU(\Id_m-P)=bU$  since $VG=UH$; in
the infinite-width execution $\bar u-b\bU$ is centred Gaussian with covariance
$\tfrac1m\bar r^\perp\bar r^{\perp*}\Id_m=0$ by Definition~\ref{def:executions}. The
transpose of Lemma~\ref{lem:greville}\emph{(ii)} gives $\binom{V}{r}^{+}\binom{U}{u}=V^{+}U$.
\end{proof}

\begin{corollary}[Conditional laws of the outputs]
\label{cor:gvars}
Fix $\sW:\Mat(n,m)$ and a line $\ell$,  let $G,H,U,V$ and $P,Q$ be as in
\eqref{eq:GHUV-matrices} and \eqref{eq:PQ} at line $\ell$,  and
$z^\perp:=\bra{\Id_m-P}z$, $r^\perp:=r\bra{\Id_n-Q}$ as in \eqref{eq:perp}.
\begin{enumerate}
\item[\emph{(i)}] If line $\ell+1$ is $\sg=\sW\sz$, then conditionally on $\cF_\ell$
the execution $g$ is Gaussian with
\begin{equation}
\label{eq:cond-law-col}
\mu_{g\mid\cF_\ell}= GH^{+}z,
\qquad
\Sigma_{g\mid\cF_\ell}=\tfrac1m\nor{z^\perp}^2\,\Id_n .
\end{equation}
\item[\emph{(ii)}] If line $\ell+1$ is $\su=\sr\sW$, then conditionally on $\cF_\ell$
the execution $u$ is Gaussian with
\begin{equation}
\label{eq:cond-law-row}
\mu_{u\mid\cF_\ell}= rV^{+}U+\bra{r^\perp G}H^{+},
\qquad
\Sigma_{u\mid\cF_\ell}=\tfrac1m\nor{r^\perp}^2\bra{\Id_m-P}.
\end{equation}
\item[\emph{(iii)}] In the infinite-width execution, conditionally on $\bF_\ell$,
\begin{equation}
\label{eq:infinite-cov-identity}
\bar g\sim\cN\bigl(\bG\bH^{+}\bar z,\ \tfrac1m\,\bar z^{\perp*}\bar z^\perp\,\Id_n\bigr),
\qquad
\bar u\sim\cN\bigl(\bar r\bV^{+}\bU,\ \tfrac1m\,\bar r^\perp\bar r^{\perp*}\,\Id_m\bigr),
\end{equation}
with $\bar z^\perp:=\bra{\Id_m-\bP}\bar z$ and $\bar r^\perp:=\bar r\bra{\Id_n-\bQ}$.
\end{enumerate}
\end{corollary}

\begin{proof}
(i) No \rowmul\ line of $\sW$ precedes line $\ell+1$, so
$L_\ell=\tfrac1m\Id_n$ and $\mu_\ell=GH^{+}$ by Lemmas~\ref{lem:struct-cov}
and~\ref{lem:struct-mean}; hence $g\mid\cF_\ell\sim\cN\bra{\mu_\ell z,(z^\top R_\ell z)L_\ell}$
has mean $GH^{+}z$\ and covariance $\tfrac1m\nor{z^\perp}^2\Id_n$.
(ii) The covariance is $(rL_\ell r^\top)R_\ell=\tfrac1m\nor{r^\perp}^2(\Id_m-P)$. For the
mean, by \eqref{eq:mu-closed} and $VG=UH$,
\[
 r\mu_\ell=rGH^{+}+rV^{+}U-rV^{+}UHH^{+}=rGH^{+}+rV^{+}U-rQGH^{+}=rV^{+}U+\bra{r^\perp G}H^{+}.
\]
(iii) For a \colmul\ line, the claim is the conditional law of the
infinite-width execution of a $\netsor$ program,
\cite[(36)--(37) and Lemma~3.6]{base-article}. For a \rowmul\ line of $\sW$, by
Definition~\ref{def:executions} the \rowmul\ outputs of $\sW$ are independent of the
columns and of the \rowmul\ outputs of the other matrices jointly; every other variable of
the first $\ell$ lines is a function of these, so conditioning $\bar u$ on $\bF_\ell$
amounts to conditioning it on $\bU$. Gaussian regression with
$\Cov(\bar u^\top,\bU^\top)=\tfrac1m\,\bar r\bV^*\otimes\Id_m$ and
$\Cov(\bU^\top)=\tfrac1m\,\bV\bV^*\otimes\Id_m$ gives the mean
$\bar r\bV^*(\bV\bV^*)^{+}\bU=\bar r\bV^{+}\bU$ and the covariance
$\tfrac1m\bigl(\bar r\bar r^*-\bar r\bV^*(\bV\bV^*)^{+}\bV\bar r^*\bigr)\Id_m
=\tfrac1m\,\bar r^\perp\bar r^{\perp*}\,\Id_m$.
\end{proof}

The conditional law of a new row output sees the columns only through
$uP=rWHH^{+}=(rG)H^{+}$, a function of the past: along $\Ran P$ the row output is
determined by the column observations, and only $u\bra{\Id_m-P}$ is fresh. This gives
the projector $\Id_m-P$ in the covariance of \eqref{eq:cond-law-row}; writing
$rG=rV^{+}UH+r^\perp G$, by $VG=UH$, gives the mixed term $(r^\perp G)H^{+}$ in the
mean. In the infinite-width execution $\bar u$ is independent of the columns by
Definition~\ref{def:executions}, so no component of it is determined by them, and its
covariance is a multiple of $\Id_m$. Proposition~\ref{prop:gia} makes this consistent
with the barred recursion: since $\E\sqa{\bar r\bG}=\E\sqa{\bV\bG}=0$ by
\eqref{eq:row-col-uncorrelated}, the counterpart $\E\sqa{\bar r^\perp\bG}\bH^{+}$ of the
mixed term vanishes, and $\bar r\bmu=\bar r\bV^{+}\bU$ is the mean in (iii). With the
finite-width coefficients $rV^{+}$ and $\nor{r^\perp}^2$ inserted in (iii), the two laws
agree on $(\Ran P)^\perp$ and differ only along $\Ran P$, whose dimension is at most the
number of \colmul\ lines of $\sW$.

\begin{example}[Example~\ref{ex:rnn}, continued]
\label{ex:rnn-cont}
The matrix $\sW_x$ is used only by \colmul\ lines, at lines~1 and~4, with arguments
$\sx_1,\sx_2$ and outputs $\sg_1,\sg_2$; it is the only matrix  with two column
observations. Write
$X:=(x_1,x_2)\in\R^{d\times2}$, $G_x:=(g_1,g_2)\in\R^{n\times2}$, and
$\mu_\ell,R_\ell$ for its parameters. After line~1,  by
\eqref{eq:update-col},
\[
R_1=\Id_d-\frac{x_1x_1^\top}{\nor{x_1}^2},
\qquad
\mu_1=g_1\frac{x_1^\top}{\nor{x_1}^2}.
\]
At line~4, with $x_2^\perp:=R_1x_2$, assumed non-zero, \eqref{eq:update-col} gives
\[
\mu_4=\mu_1+\bra{g_2-\mu_1x_2}\frac{ x_2^{\perp\top}}{\nor{x_2^\perp}^2},
\qquad
R_4=R_1-\frac{x_2^\perp  x_2^{\perp\top}}{\nor{x_2^\perp}^2}=\Id_d-XX^{+},
\]
since $x_1,x_2^\perp$ are an orthogonal basis of $\spann\cur{x_1,x_2}$. By
Lemma~\ref{lem:greville}, $\mu_4=G_xX^{+}$, in agreement with
Lemma~\ref{lem:struct-mean}; $L_{\sW_x}=\tfrac1d\Id_n$ is never updated. If $d=2$ and
$x_1,x_2$ are linearly independent, then $R_4=0$ and $\mu_4=W_x$:  the two
observations reveal $W_x$ on a basis of $\R^d$, and determine it completely.

 The matrix $\sW_o:\Mat(d_{\mathrm{out}},n)$ is observed once on each side, at
lines~6 and~7. Write $h:=h_2$ and $\mu_\ell,L_\ell,R_\ell$ for its parameters. After
line~6, \eqref{eq:update-col} gives
\[
R_6=\Id_n-\frac{hh^\top}{\nor h^2},
\qquad
\mu_6=y\,\frac{h^\top}{\nor h^2}.
\]
At line~7, \eqref{eq:update-row} with $L=\tfrac1n\Id_{d_{\mathrm{out}}}$ and $R=R_6$
gives, since $h^\top R_6=0$,
\[
L_7=\frac1n\Bigl(\Id_{d_{\mathrm{out}}}-\frac{e^\top e}{\nor e^2}\Bigr),
\qquad
\mu_7=y\,\frac{h^\top}{\nor h^2}+\frac{e^\top}{\nor e^2}\,u_2R_6
=\Bigl(\Id_{d_{\mathrm{out}}}-\frac{e^\top e}{\nor e^2}\Bigr)y\,\frac{h^\top}{\nor h^2}+\frac{e^\top}{\nor e^2}\,u_2,
\]
the second form by $u_2h=eW_oh=ey$. These are \eqref{eq:mu-closed}  and
\eqref{eq:mu-closed-alt}\ with $H=h$,
$G=y$, $V=e$, $U=u_2$. The covariance $L_7\otimes R_6$ has rank
$(d_{\mathrm{out}}-1)(n-1)$: the two observations have read off
$n+d_{\mathrm{out}}-1$ of the $nd_{\mathrm{out}}$ degrees of freedom of $W_o$.
 Since the readout weights are used both forward and backward, the backward row
is partly determined by the forward pass: with $P=hh^\top/\nor h^2$,
\[
u_2P=u_2h\,\frac{h^\top}{\nor h^2}=(ey)\,\frac{h^\top}{\nor h^2},
\]
the component of $u_2$ along $h_2$, read off from the network output. Its norm
$\abs{ey}/\nor{h_2}$ is of order $n^{-1/2}$, against $\nor{u_2}$ of order one. In
the infinite-width execution this component is absent: $\bar u_2$ is independent of
$\bar h_2$, and $\E\sqa{e\bar y}=0$.\ The
matrix $\sW_h:\Mat(n,n)$, with arguments $\sh_1$ at line~3 and $\sv_3$ at line~10, is
also observed once on each side, and is treated in the same way.
\end{example}

\subsection{Coordinatewise structure of the infinite-width execution}
\label{subsec:limit}

We collect the two further properties of the infinite-width execution used in the
proof: rows have coordinates of order $N^{-1/2}$, also conditionally on the
columns, and distinct coordinates are independent. The first is a quantitative
complement to Proposition~\ref{prop:gia}, proved by the same induction; unlike it, it
needs the conditional law of the \rowmul\ outputs, Corollary~\ref{cor:gvars}(iii).

\begin{lemma}[Conditional moments of rows]
\label{lem:row-moments}
Under Assumption~\ref{ass:nondeg}, let $\sr:\Row(N)$ be a variable other than a seed. For
every $1\le p<\infty$\ and $a\le N$, almost surely,
\[\E\sqa{\abs{\bar r_a}^p\mid\bF^{\mathrm{col}}}^{1/p}\le\frac{\scc}{\sqrt N}.\]
\end{lemma}

\begin{proof}
Write $\nor X_{p,\mathrm{col}}:=\E\sqa{\abs X^p\mid\bF^{\mathrm{col}}}^{1/p}$,  the
conditional $L^p$ norm. Minkowski's inequality holds almost surely,
$\nor{X+X'}_{p,\mathrm{col}}\le\nor X_{p,\mathrm{col}}+\nor{X'}_{p,\mathrm{col}}$, and
$\nor{YX}_{p,\mathrm{col}}=\abs Y\nor X_{p,\mathrm{col}}$ for $\bF^{\mathrm{col}}$-measurable $Y$.\ We argue by induction on the lines
$\ell>\ell_0$. For a \cononlin\ line $\sv=\sum_i\sr_i\diag(\chi_i(\sz))$, whose
$\sr_i$ are not seeds by Definition~\ref{def:fb-program}(4),
$\nor{\bar v_a}_{p,\mathrm{col}}\le\max_i\nor{\chi_i}_\infty\sum_i\nor{\bar r_{i,a}}_{p,\mathrm{col}}\le\scc/\sqrt N$.
For a \rowmul\ line $\su=\sr\sW$ with $\sW:\Mat(n,N)$, by Corollary~\ref{cor:gvars}(iii),
$\bar u=b\,\bU+\bar\xi$, with $b:=\bar r\bV^{+}$\ deterministic and $\bar\xi$ independent of
$\bF_{\ell-1}$, centred Gaussian with covariance
$\tfrac1N\bar r^\perp\bar r^{\perp*}\Id_N\le\tfrac1N\bar r\bar r^*\Id_N$. Here
$\bar r\bar r^*=\sum_{a\le n}\E\abs{\bar r_a}^2\le\scc$, by the induction hypothesis if
$\sr$ is not a seed and because seeds are structural otherwise. If $n\in\nhidd$, the
same bounds the entries of $\bar r\bV^*$, so $\abs b\le\scc$ by
Assumption~\ref{ass:nondeg}; if $n\notin\nhidd$, then $\bar r$ and $\bV$ are
functions of the inputs alone (Remark~\ref{rem:nonhidden}), and $b$ is a structural
constant. Hence
$\nor{(b\,\bU)_a}_{p,\mathrm{col}}\le\scc/\sqrt N$ by induction and
$\nor{\bar\xi_a}_{p,\mathrm{col}}\le\scc/\sqrt N$, and  Minkowski's inequality\
concludes.
\end{proof}

At finite width the coordinates are not independent as soon as \rowmul\ lines are
present, the conditional covariance $\tfrac1m\nor{r^\perp}^2(\Id_m-P)$ of
Corollary~\ref{cor:gvars}(ii) not being diagonal; in the infinite-width execution
the covariance is a multiple of the identity (Corollary~\ref{cor:gvars}(iii)), and
independence is restored.  The next lemma makes this precise: up to its scale,
every variable of length $N$ is, coordinate by coordinate, one and the same function of
a Gaussian vector attached to the coordinate and of the coordinates of the inputs of
length $N$. Since no input has a hidden width, for $N\in\nhidd$ the coordinates are
i.i.d.

\begin{lemma}[Coordinatewise structure]
\label{lem:coordinatewise}
Let $N$ be a dimension of the program. Let $\iota_a\in\R^{I_N}$, $a\le N$, be the
$a$-th coordinates of its inputs of length $N$; $I_N=0$ if $N\in\nhidd$, by
Definition~\ref{def:structural}. There are an integer $D_N$, at most the
number of \colmul\ and \rowmul\ lines with output dimension $N$, and random vectors
$\zeta_1,\dots,\zeta_N\overset{\text{i.i.d.}}{\sim}\cN(0,\Id_{D_N})$, the families
attached to distinct dimensions being independent, such that for every column or
row $\sz$ of length $N$ there is a Borel function $F_\sz:\R^{D_N}\times\R^{I_N}\to\R$,
independent of the hidden widths, with
\begin{equation}
\label{eq:coord-repr}
\bar z_a=\frac{\kappa_\sz}{\sqrt N}\,F_\sz(\zeta_a,\iota_a),\quad a\le N,
\qquad\qquad
\abs{F_\sz(y,\iota)}\le\scc\bra{1+\abs y+\abs\iota}.
\end{equation}
Consequently, for $\sz,\sz'$ of length $N$, columns or rows, the normalized product
\begin{equation}
\label{eq:pairing-repr}
\frac1{\kappa_\sz\kappa_{\sz'}}\,\E\sum_{a\le N}\bar z_a\bar z'_a=\frac1N\sum_{a\le N}\E\sqa{F_\sz(\zeta_1,\iota_a)F_{\sz'}(\zeta_1,\iota_a)}
\end{equation}
does not depend on the hidden widths, and
\begin{equation}
\label{eq:linear-growth}
\nor{\bar z/\kappa_\sz}_{L^q}\le\max_{a\le N}\nor{F_\sz(\zeta_1,\iota_a)}_{L^q}\le\scc
\qquad\text{for every }q<\infty .
\end{equation}
\end{lemma}

Note that $\sum_a\bar z_a\bar z'_a$ is $\bar z^\top\bar z'$, $\bar z\bar z'^\top$ or
$\bar z\bar z'$, according to the types, and its expectation is the corresponding
star product, or $\E\sqa{\bar z\bar z'}$ for a row and a column.

\begin{proof}
\eqref{eq:pairing-repr} and \eqref{eq:linear-growth} follow from \eqref{eq:coord-repr},
the $\zeta_a$ being identically distributed and
$\nor{\bar z}^2/\kappa_\sz^2=\tfrac1N\sum_aF_\sz(\zeta_a,\iota_a)^2$.
We prove \eqref{eq:coord-repr} by induction on the lines, together with the
width-independence of \eqref{eq:pairing-repr}.  During the induction, $D_N$
denotes the current number of Gaussian coordinates attached to the dimension $N$, and
each $F_\sz$ is a function of $(y,\iota)\in\R^{D_N}\times\R^{I_N}$. At each \colmul\ or
\rowmul\ line with output dimension $N$ one coordinate is appended to every $\zeta_a$,
so that $D_N$ increases by one; we then write $y=(y',y_{D_N})$ with
$y'\in\R^{D_N-1}$, and regard the functions built before as functions of $y'$
only.

\emph{Inputs.} For the $j$-th input of length $N$,
$F_\sz(y,\iota):=\tfrac{\sqrt N}{\kappa_\sz}\iota_j$, with $N$ structural.

\emph{\nonlin\ line} $\sh=\varphi(\sz_1,\dots,\sz_k)$.  The columns
$\sh,\sz_1,\dots,\sz_k$ have length $N$, hence scale $\kappa=\sqrt N$
(Definition~\ref{def:scale}), and \eqref{eq:coord-repr} reads
$\bar z_{i,a}=F_{\sz_i}(\zeta_a,\iota_a)$; since
$\bar h_a=\varphi(\bar z_{1,a},\dots,\bar z_{k,a})$, we set\
$F_\sh:=\varphi(F_{\sz_1},\dots,F_{\sz_k})$, with linear growth since $\varphi$ is
Lipschitz.

\emph{\cononlin\ line} $\sv=\sum_i\su_i\diag(\chi_i(\sz))$.  The column $\sz$
has scale $\sqrt N$ and the rows $\sv,\su_i$ have scale $1$, so
$\bar z_a=F_\sz(\zeta_a,\iota_a)$ and $\bar u_{i,a}=F_{\su_i}(\zeta_a,\iota_a)/\sqrt N$;
since $\bar v_a=\sum_i\chi_i(\bar z_a)\bar u_{i,a}$, we set\
$F_\sv:=\sum_i\chi_i(F_\sz)F_{\su_i}$, with linear growth since the $\chi_i$ are bounded.

\emph{\colmul\ line} $\sg=\sW\sh$, $\sW:\Mat(N,m)$. By Corollary~\ref{cor:gvars}(iii),
\[
\bar g=\bG a+\bar s^{1/2}Z,
\qquad
a=(\bH^*\bH)^{+}\bH^*\bar h,
\quad
\bar s=\tfrac1m\,\bar h^{\perp*}\bar h^\perp,
\]
with $Z\sim\cN(0,\Id_N)$ independent of $\bF_{\ell-1}$.  The coefficients are
functions of the normalized products $\tfrac1m\bH^*\bH$, $\tfrac1m\bH^*\bar h$,
$\tfrac1m\bar h^*\bar h$ of columns of length $m$, $a$ being invariant under the
normalization, hence deterministic and width-independent by the induction
hypothesis. Appending $Z_a$ to $\zeta_a$,
$F_\sg(y,\iota)=\sum_ia_iF_{\sg^{(i)}}(y',\iota)+\bar s^{1/2}y_{D_N}$.

\emph{\rowmul\ line} $\su=\sv\sW$, $\sW:\Mat(n,N)$. By Corollary~\ref{cor:gvars}(iii),
\[
\bar u=b\,\bU+\bar\xi,
\qquad
b=\bar v\bV^*(\bV\bV^*)^{+},
\]
with $\bar\xi\sim\cN\bra{0,\tfrac1N\bar v^\perp\bar v^{\perp*}\Id_N}$ independent of
$\bF_{\ell-1}$, and $b$, $\bar v^\perp\bar v^{\perp*}$ are star products of rows of
length $n$, deterministic and width-independent. Appending
$\sqrt N\,\bar\xi_a(\bar v^\perp\bar v^{\perp*})^{-1/2}$ to $\zeta_a$ (a fresh standard
Gaussian coordinate if $\bar v^\perp=0$),
$F_\su(y,\iota)=\sum_ib_iF_{\su^{(i)}}(y',\iota)+(\bar v^\perp\bar v^{\perp*})^{1/2}y_{D_N}$.

In both cases the new coordinate is independent of everything built before, so the
$\zeta_a$ remain i.i.d.\ standard Gaussian, and the linear growth is preserved, all
coefficients being structural.
\end{proof}

Lemma \ref{lem:coordinatewise} implies that the vectors $(\bar z_a)_\sz$, $a\le N$, are independent, and identically
distributed when $N\in\nhidd$; coordinates of columns are of order one and
coordinates of rows of order $N^{-1/2}$. The size of the fluctuations of the
products about their means follows by Rosenthal's inequality \cite{Rosenthal1970}:
for $p\ge2$ and independent centred $X_1,\dots,X_N\in L^p$,  with $\scc$
depending only on $p$,
\begin{equation}
\label{eq:rosenthal}
\nor{\sum_{a\le N}X_a}_{L^p}^p\le\scc\max\cur{\sum_{a\le N}\nor{X_a}_{L^p}^p,\
\bra{\sum_{a\le N}\nor{X_a}_{L^2}^2}^{p/2}}.
\end{equation}

\begin{corollary}[Fluctuations of the limiting kernels]
\label{cor:fluctuations}
Let $\sz,\sz'$ be columns or rows of length $N\in\nhidd$, and $p\ge1$. Then
\begin{equation}
\label{eq:limit-fluct}
\nor{\sum_{a\le N}\bar z_a\bar z'_a-\E\sum_{a\le N}\bar z_a\bar z'_a}_{L^p}\le\scc\,\frac{\kappa_\sz\kappa_{\sz'}}{\sqrt N}.
\end{equation}
In particular $\nor{\bar r\bar z}_{L^p}\le\scc$ for a row $\sr$ and a column $\sz$.
\end{corollary}

\begin{proof}
It suffices to take $p\ge2$. Since $N\in\nhidd$ there are no inputs of length $N$, and by
Lemma~\ref{lem:coordinatewise}
$\sum_a\bar z_a\bar z'_a/(\kappa_\sz\kappa_{\sz'})=\tfrac1N\sum_{a\le N}X_a+\E\sqa{F_\sz(\zeta_1)F_{\sz'}(\zeta_1)}$ with
$X_a:=F_\sz(\zeta_a)F_{\sz'}(\zeta_a)-\E\sqa{F_\sz(\zeta_1)F_{\sz'}(\zeta_1)}$ i.i.d.,
centred and bounded in $L^p$ by \eqref{eq:coord-repr}. By Rosenthal's inequality \eqref{eq:rosenthal},
\[
\nor{\frac1N\sum_{a\le N}X_a}_{L^p}\le\scc\bra{\frac{\nor{X_1}_{L^2}}{\sqrt N}+\frac{\nor{X_1}_{L^p}}{N^{1-1/p}}}\le\frac{\scc}{\sqrt N}.
\]
For a row and a column, $\E\sqa{\bar r\bar z}=0$ by Proposition~\ref{prop:gia}, the
row not being a seed, and $\kappa_\sr\kappa_\sz=\sqrt N$.
\end{proof}

\section{Main results}
\label{sec:main}

\begin{theorem}[Quantitative CLT with backward lines]
\label{thm:main}
Let the program be forward--backward and satisfy Assumption~\ref{ass:nondeg}, let
$\Lambda\subseteq\{1,\dots,M\}$ be the set of lines with a column or row output,
$\sz^{(\ell)}$ their variables and $\kappa_\ell$ their scale constants, and set
$\rho:=\max\nhidd/\min\nhidd$.  There is a coupling of the two executions such
that, for every $p\ge1$,
\begin{equation}
\label{eq:main-coupling}
\nor{\Bigl(\frac{z^{(\ell)}-\bar z^{(\ell)}}{\kappa_\ell}\Bigr)_{\ell\in\Lambda}}_{L^p}
\le \scc\sum_{m\in\nhidd}\frac1{\sqrt m};
\end{equation}
in particular,
\begin{equation}
\label{eq:main-bound}
W_p\Bigl(\bigl(z^{(\ell)}/\kappa_\ell\bigr)_{\ell\in\Lambda},
         \bigl(\bar z^{(\ell)}/\kappa_\ell\bigr)_{\ell\in\Lambda}\Bigr)
\le \scc\sum_{m\in\nhidd}\frac1{\sqrt m}.
\end{equation}
 Here $\scc$ depends only on $p$, $\lambda$, $\rho$ and structural constants.  It
does not depend on $\rho$ if the program has no \rowmul\ line $\sv\sW$ with
$\sW:\Mat(n,m)$, $n\in\nhidd$ and $n>m$.
\end{theorem}

The normalization is variable-dependent: a uniform normalization by $\sqrt{\dim}$
would leave the estimate valid but void on the rows, both sides being of order
$n^{-1/2}$. The dependence on $\rho$ is absent without \rowmul\ lines
\cite{base-article}; it appears because a \rowmul\ line converts an error measured on
a width $n$ into an error measured on a width $m$,  at a cost $\sqrt{n/m}$, which
matters only when $n>m$,\ see term (III) in
Subsection~\ref{subsec:induction}.

For programs without backward lines, Theorem~\ref{thm:main} is the main result of
\cite{base-article}; what is new is the joint law of the forward and the backward
variables. The infinite-width limits of the backward passes and of the tangent kernel
at initialization were obtained for general architectures in \cite{yang0,yang2}, as
almost sure limits without rates, with gradient independence justified under a
structural condition, the Simple GIA Check of \cite{yang2}; here it follows from the types (Proposition~\ref{prop:gia}). Other quantitative bounds at initialization concern the
forward pass of fully connected networks. For their outputs, \eqref{eq:main-bound}
gives the rate of \cite[Theorem~1.1]{BasteriTrevisan2023}, there in 2-Wasserstein distance. Under non-degeneracy of the output covariances,
\cite[Theorem~4.2]{trevisan2023wide} improves it to $\sum_{m\in\nhidd}m^{-1}$, and
\cite{Favaro2025} obtains the rate $n^{-1}$ in total variation at a single input, for
hidden widths of order $n$, with a matching lower bound. 
These faster rates concern a fixed number of output coordinates; for the entire normalized execution, which is what \eqref{eq:main-coupling} controls, the rate $\sum_{m\in\nhidd}m^{-1/2}$ is optimal (Remark~\ref{rem:optimality}).
Non-Gaussian weights are
treated in \cite{celli2026wide,giovagnini2026universalitydeepneuralnetworks,balasubramanian2025universality}. The
derivatives with respect to the input considered in \cite{Favaro2025} are forward
quantities in our sense: they are computed by forward-mode differentiation, a program
of \colmul\ and \nonlin\ lines. For the derivatives with respect to the parameters,
and for the tangent kernel at initialization, we are aware only of
non-distributional results for fully connected networks: high-probability bounds on
the distance between the tangent kernel and its limit, for ReLU networks of width
polynomial in the depth and in the inverse precision \cite{arora}, for networks at
the edge of chaos with activations $s\mapsto as+b\abs s$ \cite{terjek2025mlps}, and,
of order $n^{-1/2}$ up to logarithms, for smooth activations
\cite{zhou2026minimax}; and the order of the fluctuations of the tangent kernel of
ReLU networks, which are not negligible unless the depth is small compared with the
width \cite{hanin2020finite}. Corollary~\ref{cor:ntk} below gives the rate
$\sum_{m\in\nhidd}m^{-1/2}$ in $L^p$, for every forward--backward program satisfying the hypotheses of Theorem~\ref{thm:main}.

\begin{corollary}[Kernel LLN]
\label{cor:kernel-lln}
Under the hypotheses of Theorem~\ref{thm:main}, let $\sz,\sz'$ be columns or rows of
common length $n\in\nhidd$, and set
$K_{\sz\sz'}:=\E\sum_a\bar z_a\bar z'_a/(\kappa_\sz\kappa_{\sz'})$. For every $p\ge1$,
\begin{equation}
\label{eq:kernel-lln}
\nor{\frac{\sum_{a\le n}z_az'_a}{\kappa_\sz\kappa_{\sz'}}-K_{\sz\sz'}}_{L^p}\le\scc\sum_{m\in\nhidd}\frac1{\sqrt m}.
\end{equation}
\end{corollary}

Here $K_{\sz\sz'}=\E\sqa{F_\sz(\zeta_1)F_{\sz'}(\zeta_1)}$ in the notation of
Lemma~\ref{lem:coordinatewise}, and $K_{\sz\sz'}=0$ for a row and a column by
Proposition~\ref{prop:gia}. Since $\sum_az_az'_a$ is $z^\top z'$, $zz'^\top$ or $zz'$
according to the types, \eqref{eq:kernel-lln} holds for every \colgram, \rowgram\ and
\pairl\ line $\ss$ with arguments of length in $\nhidd$, in the form
$\nor{(\ss-\bar\ss)/\kappa_\ss}_{L^p}\le\scc\sum_{m\in\nhidd}m^{-1/2}$.
 The restriction to $n\in\nhidd$ is essential: for $n\notin\nhidd$ a product of
two vectors of length $n$ is a sum of a bounded number of terms, and in general no law of large
numbers holds. For a fully connected network evaluated on finitely many inputs, a
program of \colmul\ and \nonlin\ lines, the columns $h(\sg(x_1),\dots,\sg(x_k))$,
with $h$ Lipschitz, give the entries of the empirical kernels of
\cite[(4.4)]{trevisan2023wide}, and \eqref{eq:kernel-lln} recovers the rate
$\sum_mm^{-1/2}$ of \cite[Theorem~4.1]{trevisan2023wide}.

\begin{remark}[Optimality]
\label{rem:optimality}
The rate in \eqref{eq:main-coupling} and \eqref{eq:main-bound} cannot be improved
in general for $\netsor$ programs. Let $\sx:\Col(1)$ with value $x=1$,
$\sW_1:\Mat(n,1)$, $\sW_2:\Mat(n,n)$, $\sW_3:\Mat(1,n)$, and consider the program
with lines $\sg_1=\sW_1\sx:\Col(n)$, $\sg_2=\sW_2\sg_1:\Col(n)$ and
$\sy=\sW_3\sg_2:\Col(1)$. The only hidden width is $n$, and
Assumption~\ref{ass:nondeg} holds with $\lambda=1$. By
Corollary~\ref{cor:gvars}(i), $g_2\overset{d}{=}\sqrt{S_n}\,Z_n$ with
$S_n:=\nor{g_1}^2/n$ and $Z_n\sim\cN(0,\Id_n)$ independent of $g_1$, while
$\bar g_2\overset{d}{=}Z_n$. Set $B_n:=\nor{Z_n}^2/n$. By the central limit
theorem and the delta method,
$\sqrt n\bigl(\sqrt{S_nB_n}-1\bigr)$ converges in distribution to $\cN(0,1)$ and
$\sqrt n\bigl(\sqrt{B_n}-1\bigr)$ to $\cN(0,\tfrac12)$; since
$\abs{\sqrt a-1}\le\abs{a-1}$ for $a\ge0$, their second moments are bounded by
$n\E(S_nB_n-1)^2=4+4/n$ and $n\E(B_n-1)^2=2$, so their first absolute moments
converge, to $\sqrt{2/\pi}$ and $\sqrt{1/\pi}$ respectively. The map
$f(w):=\abs{\nor w-1}$ is $1$-Lipschitz on $\R^n$; hence there is $n_0\in\N$ such
that, for every $n\ge n_0$ and every coupling of the two executions,
\[
\nor{\frac{g_2-\bar g_2}{\sqrt n}}_{L^p}
\ge W_1\Bigl(\frac{g_2}{\sqrt n},\frac{\bar g_2}{\sqrt n}\Bigr)
\ge\abs{\E f\bigl(g_2/\sqrt n\bigr)-\E f\bigl(Z_n/\sqrt n\bigr)}
\ge\frac{\sqrt2-1}{2\sqrt{\pi}}\,\frac1{\sqrt n}.
\]
Likewise, Corollary~\ref{cor:kernel-lln} with $\sz=\sz'=\sg_1$ concerns
$\nor{g_1}^2/n-K_{\sg_1\sg_1}=S_n-1$. Since $\sqrt n(S_n-1)$ converges in
distribution to $\cN(0,2)$ and $n\E(S_n-1)^2=2$, its first absolute moment
converges to $2/\sqrt\pi$, so
$\nor{S_n-1}_{L^p}\ge\E\abs{S_n-1}\ge 1/\sqrt{\pi n}$ for $n\ge n_0$, possibly
after enlarging $n_0$, and the corollary is sharp as well.
\end{remark}

The corollary is used inside the induction proving Theorem~\ref{thm:main}; to avoid
circularity we prove it in the following conditional form. For $r\le M$ let
$\nhidd(r)$ be the hidden widths of the program truncated after line $r$, and,
given a coupling of the two executions of the truncated program,
\begin{equation}
\label{eq:Delta-r}
\Delta_r:=\bra{\frac{z^{(\ell)}-\bar z^{(\ell)}}{\kappa_\ell}}_{\ell\in\Lambda,\ \ell\le r}.
\end{equation}
If the coupling satisfies
\begin{equation}
\label{eq:lln-hyp}
\nor{\Delta_r}_{L^p}\le\scc\sum_{m\in\nhidd(r)}\frac1{\sqrt m}
\qquad\text{for every }p\ge1,
\end{equation}
then \eqref{eq:kernel-lln} holds for all $\sz,\sz'$ produced up to line $r$, of length
$n\in\nhidd$, with $\nhidd(r)\cup\cur n$ in place of $\nhidd$.
 If a \colmul\ or \rowmul\ line $\ell\le r$ has an argument of length
$n\in\nhidd$, then $n\in\nhidd(r)$: the argument is not an input, so, as in
Remark~\ref{rem:nonhidden}, it descends from an output of shape $n$, and it is used
at line $\ell$.

\begin{proof}[Proof of \cref{cor:kernel-lln}]
 We prove the conditional form; \cref{cor:kernel-lln} is the case $r=M$, since
\eqref{eq:main-coupling} is \eqref{eq:lln-hyp} with $r=M$. Fix $p\ge1$ and work on
the probability space of a coupling satisfying \eqref{eq:lln-hyp}. Set
\[
X:=\frac{z}{\kappa_\sz},\qquad\bar X:=\frac{\bar z}{\kappa_\sz},\qquad
X':=\frac{z'}{\kappa_{\sz'}},\qquad\bar X':=\frac{\bar z'}{\kappa_{\sz'}},
\]
vectors of length $n$. Since $X-\bar X$ and $X'-\bar X'$ are components of
$\Delta_r$, we have $\nor{X-\bar X},\nor{X'-\bar X'}\le\nor{\Delta_r}$. By the
definition of $K_{\sz\sz'}$,
\begin{equation}
\label{eq:lln-split}
\sum_{a\le n}X_aX'_a-K_{\sz\sz'}
=\sum_{a\le n}\bra{X_a-\bar X_a}X'_a
+\sum_{a\le n}\bar X_a\bra{X'_a-\bar X'_a}
+\Bigl(\sum_{a\le n}\bar X_a\bar X'_a-\E\sum_{a\le n}\bar X_a\bar X'_a\Bigr).
\end{equation}
First we bound the first two terms. By the Cauchy--Schwarz inequality in $\R^n$ and
H\"older's inequality,
\[
\begin{aligned}
\nor{\sum_{a\le n}\bra{X_a-\bar X_a}X'_a}_{L^p}
&\le\nor{\Delta_r}_{L^{2p}}\nor{X'}_{L^{2p}},\\
\nor{\sum_{a\le n}\bar X_a\bra{X'_a-\bar X'_a}}_{L^p}
&\le\nor{\bar X}_{L^{2p}}\nor{\Delta_r}_{L^{2p}}.
\end{aligned}
\]
By \eqref{eq:linear-growth} with $q=2p$, $\nor{\bar X}_{L^{2p}},\nor{\bar X'}_{L^{2p}}\le\scc$;
by \eqref{eq:lln-hyp} with $2p$ in place of $p$,
$\nor{\Delta_r}_{L^{2p}}\le\scc\sum_{m\in\nhidd(r)}m^{-1/2}\le\scc$, the number of hidden
widths being structural. Hence
$\nor{X'}_{L^{2p}}\le\nor{\bar X'}_{L^{2p}}+\nor{\Delta_r}_{L^{2p}}\le\scc$, so that
the first two terms of \eqref{eq:lln-split} have $L^p$ norm at most
$\scc\sum_{m\in\nhidd(r)}m^{-1/2}$.

Now we bound the last term of \eqref{eq:lln-split}. Since $n\in\nhidd$,
\eqref{eq:limit-fluct} of \cref{cor:fluctuations}, divided by
$\kappa_\sz\kappa_{\sz'}$, gives
\[
\nor{\sum_{a\le n}\bar X_a\bar X'_a-\E\sum_{a\le n}\bar X_a\bar X'_a}_{L^p}\le\frac{\scc}{\sqrt n}.
\]

Inserting these bounds in \eqref{eq:lln-split},
\[
\nor{\sum_{a\le n}X_aX'_a-K_{\sz\sz'}}_{L^p}
\le\scc\sum_{m\in\nhidd(r)}\frac1{\sqrt m}+\frac{\scc}{\sqrt n}
\le\scc\sum_{m\in\nhidd(r)\cup\cur n}\frac1{\sqrt m},
\]
which is \eqref{eq:kernel-lln} with $\nhidd(r)\cup\cur n$ in place of $\nhidd$.
\end{proof}

\begin{corollary}[Tangent kernel at initialization]
\label{cor:ntk}
Under the hypotheses of Theorem~\ref{thm:main}, suppose that the program contains the
forward pass of a program $\cA$ at two inputs $x,x'$ and the backward passes of
$f_\se:=\se\sy$ and $f_{\se'}:=\se'\sy$, for two seeds $\se,\se'$. For each
$\sW:\Mat(n_\sW,m_\sW)$ of $\cA$, $\nabla_\sW f_\se(x)=\sum_{\sg=\sW\sh}v_\sg(x)^\sharp h(x)^\top$,
the sum running over the \colmul\ lines of $\sW$, and the tangent kernel is
\[
\begin{aligned}
\Theta_{\se\se'}(x,x')&:=\sum_\sW\frac1{m_\sW}\tr\bigl(\nabla_\sW f_\se(x)^\top\nabla_\sW f_{\se'}(x')\bigr)\\
&=\sum_\sW\frac1{m_\sW}\sum_{\substack{\sg=\sW\sh\\ \sg'=\sW\sh'}}\bigl(v_\sg(x)v_{\sg'}(x')^\top\bigr)\bigl(h(x)^\top h'(x')\bigr),
\end{aligned}
\]
where $v_\sg$ is computed with seed $\se$ and $v_{\sg'}$ with seed $\se'$. Set
\[
\bar\Theta_{\se\se'}(x,x'):=\sum_\sW\sum_{\substack{\sg=\sW\sh\\ \sg'=\sW\sh'}}
K_{\sv_\sg(x)\sv_{\sg'}(x')}\,K_{\sh(x)\sh'(x')}.
\]
If each of these rows and columns has length in $\nhidd$ or is an input, then for
every $p\ge1$
\[
\nor{\Theta_{\se\se'}(x,x')-\bar\Theta_{\se\se'}(x,x')}_{L^p}\le\scc\sum_{m\in\nhidd}\frac1{\sqrt m}.
\]
\end{corollary}

\begin{proof}
For each pair of lines in the double sum, set
$a:=v_\sg(x)v_{\sg'}(x')^\top$, $b:=\tfrac1{m_\sW}h(x)^\top h'(x')$ and
$\bar a:=K_{\sv_\sg(x)\sv_{\sg'}(x')}$, $\bar b:=K_{\sh(x)\sh'(x')}$; since rows have scale
$1$ and columns of length $m_\sW$ scale $\sqrt{m_\sW}$, $a$ and $b$ are the normalized
products of \cref{cor:kernel-lln}. Then
\[
ab-\bar a\bar b=(a-\bar a)\,b+\bar a\,(b-\bar b),
\qquad
\nor{ab-\bar a\bar b}_{L^p}\le\nor{a-\bar a}_{L^{2p}}\nor b_{L^{2p}}+\abs{\bar a}\nor{b-\bar b}_{L^p}.
\]
By \eqref{eq:linear-growth} and the Cauchy--Schwarz inequality, $\abs{\bar a},\abs{\bar b}\le\scc$.
If the length is in $\nhidd$, \cref{cor:kernel-lln} gives
$\nor{a-\bar a}_{L^{2p}},\nor{b-\bar b}_{L^{2p}}\le\scc\sum_{m\in\nhidd}m^{-1/2}$; if both
vectors are inputs, the products are deterministic and $a=\bar a$, resp.\ $b=\bar b$.
Hence $\nor b_{L^{2p}}\le\abs{\bar b}+\nor{b-\bar b}_{L^{2p}}\le\scc$ and
$\nor{ab-\bar a\bar b}_{L^p}\le\scc\sum_{m\in\nhidd}m^{-1/2}$. Summing over the
structurally many pairs of lines concludes.
\end{proof}

\section{Proof of Theorem~\ref{thm:main}}
\label{sec:proof}

\subsection{Tools}

In either execution the observations of a matrix are driven by Gaussian noises
through a triangular factor of the Gram matrix of its arguments
(\cref{lem:cholesky-representation}); \cref{lem:cholesky} controls this factor.

\begin{lemma}[Stability of the Cholesky factor]
\label{lem:cholesky}

Let $\lambda,K>0$, and let $C,\bar C\in\R^{k\times k}$ be upper triangular with
non-negative diagonal, with $\Gamma:=C^\top C$ and $\bar\Gamma:=\bar C^\top\bar C$.
If $\lmin(\bar\Gamma)\ge\lambda$ and $\nor{\bar\Gamma}_F\le K$, then
\[
\nor{C-\bar C}_F\le c\,\bra{1+(\tr\Gamma)^{1/2}}\nor{\Gamma-\bar\Gamma}_F,
\]
with $c$ depending only on $k$, $\lambda$ and $K$.
\end{lemma}

\begin{proof}
 For a positive definite $A\in\R^{k\times k}$ let $\mathrm{chol}(A)$ be the unique
upper-triangular matrix with positive diagonal such that
$\mathrm{chol}(A)^\top\mathrm{chol}(A)=A$; the map $\mathrm{chol}$ is smooth on the
open cone of positive definite matrices.\
Since $\bar\Gamma$ is positive definite and $\bar C$ has non-negative diagonal,
$\bar C=\mathrm{chol}(\bar\Gamma)$. Let
$B:=\cur{A:\nor{A-\bar\Gamma}_F\le\lambda/2}$; every symmetric $A\in B$ satisfies
$\lmin(A)\ge\lambda/2$.

If $\Gamma\in B$, then $\Gamma$ is positive definite, the diagonal of $C$ is
positive, and $C=\mathrm{chol}(\Gamma)$ by uniqueness. The bound then follows from
the mean value inequality on the segment from $\bar\Gamma$ to $\Gamma$: this segment
lies in $B$, by convexity, and hence in the open cone where $\mathrm{chol}$ is
$C^1$. Its derivative is bounded on $B$ uniformly in $\bar\Gamma$: every such ball
lies in the compact set
\[
\mathcal K:=\cur{A\ \text{symmetric}:\ \lmin(A)\ge\lambda/2,\ \nor A_F\le K+\lambda/2}
\]
of positive definite matrices, so that
$M:=\sup_{\mathcal K}\nor{D\,\mathrm{chol}}<\infty$ depends only on $k$, $\lambda$
and $K$. So $\nor{C-\bar C}_F\le M\nor{\Gamma-\bar\Gamma}_F$.

If $\Gamma\notin B$, the distance $\nor{\Gamma-\bar\Gamma}_F$ exceeds $\lambda/2$, so
$1<\tfrac2\lambda\nor{\Gamma-\bar\Gamma}_F$. Since $\nor C_F^2=\tr(C^\top C)=\tr\Gamma$,
and likewise for $\bar C$,
\[
\nor{C-\bar C}_F\le(\tr\Gamma)^{1/2}+(\tr\bar\Gamma)^{1/2}
\le\tfrac2\lambda\bra{(\tr\Gamma)^{1/2}+(\tr\bar\Gamma)^{1/2}}\nor{\Gamma-\bar\Gamma}_F ,
\]
and $\tr\bar\Gamma\le\sqrt k\,K$.
\end{proof}
\begin{lemma}[Cholesky representation of the observations]
\label{lem:cholesky-representation}
Let $\sW:\Mat(n,m)$ have \colmul\ lines $r_1<\dots<r_k$ followed by \rowmul\ lines
$t_1<\dots<t_j$, with $H,G,V,U$ as in \eqref{eq:GHUV-matrices}.
\begin{enumerate}
\item[\emph{(i)}] Suppose that the \colmul\ lines are realized as
\begin{equation}
\label{eq:col-noise}
g^{(i)}=\mu_{\sW\mid\cF_{r_i-1}}h^{(i)}+\sqrt{s_i}\,Z^{(i)},
\qquad
s_i:=\tfrac1m\,h^{(i)\top}R_{\sW\mid\cF_{r_i-1}}h^{(i)},
\end{equation}
with $Z^{(i)}\sim\cN(0,\Id_n)$ independent of the first $r_i-1$ lines,  and in the
infinite-width execution as
\[
\bar g^{(i)}=\bmu_{\sW\mid\bF_{r_i-1}}\bar h^{(i)}+\sqrt{\bar s_i}\,\bar Z^{(i)},
\qquad
\bar s_i:=\tfrac1m\,\bar h^{(i)*}\bR_{\sW\mid\bF_{r_i-1}}\bar h^{(i)},
\]
with $\bar Z^{(i)}\sim\cN(0,\Id_n)$ independent of $\bF_{r_i-1}$; this is possible
by \eqref{eq:update-col} and \eqref{eq:infinite-cov-identity}. Then, with
$Z:=(Z^{(1)},\dots,Z^{(k)})\in\R^{n\times k}$,
\[
G=ZC,\qquad\bG=\bar Z\bar C,
\]
where $C,\bar C$ are upper triangular with non-negative diagonal,
$C^\top C=\tfrac1mH^\top H$, $\bar C^\top\bar C=\tfrac1m\bH^*\bH$, and $\bar C$ is
deterministic.
\item[\emph{(ii)}] Let $\mu^{\mathrm{col}}=GH^{+}$ and $R=\Id_m-P$ be the mean and the
right factor of $\sW$ after its \colmul\ lines. Suppose that the \rowmul\ lines are
realized as
\begin{equation}
\label{eq:row-noise}
u^{(i)}=v^{(i)}\mu_{\sW\mid\cF_{t_i-1}}+\sigma_i\,Y^{(i)}R,
\qquad
\sigma_i:=\bigl(v^{(i)}L_{\sW\mid\cF_{t_i-1}}v^{(i)\top}\bigr)^{1/2},
\end{equation}
with $Y^{(i)}\in\R^{1\times m}$ a standard Gaussian row independent of the first
$t_i-1$ lines, and in the infinite-width execution as
$\bar u^{(i)}=\bar v^{(i)}\bmu_{\sW\mid\bF_{t_i-1}}+\bar\sigma_i\bar Y^{(i)}$, with
$\bar\sigma_i:=\bigl(\bar v^{(i)}\bL_{\sW\mid\bF_{t_i-1}}\bar v^{(i)*}\bigr)^{1/2}$ and
$\bar Y^{(i)}$ a standard Gaussian row independent of $\bF_{t_i-1}$; this is
possible by \eqref{eq:update-row} and \eqref{eq:infinite-cov-identity}. If the program
is forward--backward, then, with $Y\in\R^{j\times m}$ the matrix of rows $Y^{(i)}$,
\[
U=V\mu^{\mathrm{col}}+D^\top YR,\qquad\bU=\bar D^\top\bar Y,
\]
where $D,\bar D$ are upper triangular with non-negative diagonal,
$D^\top D=\tfrac1mVV^\top$, $\bar D^\top\bar D=\tfrac1m\bV\bV^*$, and $\bar D$ is
deterministic.
\end{enumerate}
\end{lemma}

\begin{proof}
\emph{(i)} By induction on $k$; for $k=1$, $C=\sqrt{s_1}=\nor{h^{(1)}}/\sqrt m$. Let
$G',H',Z',C'$ refer to the first $k-1$ lines, with $G'=Z'C'$ and
$C'^\top C'=\tfrac1mH'^\top H'$. No \rowmul\ line precedes $r_k$, so
$\mu_{\sW\mid\cF_{r_k-1}}=G'H'^{+}$ by Lemma~\ref{lem:struct-mean}, and by
\eqref{eq:col-noise}, with $h:=h^{(k)}$,
\[
g^{(k)}=G'H'^{+}h+\sqrt{s_k}\,Z^{(k)},\qquad
s_k=\tfrac1m\bra{\nor h^2-\nor{H'H'^{+}h}^2},
\]
so that $G=ZC$ with
\[
C:=\begin{pmatrix}C'&C'H'^{+}h\\0&\sqrt{s_k}\end{pmatrix}.
\]
By $C'^\top C'=\tfrac1mH'^\top H'$ and $H'^\top H'H'^{+}=H'^\top$, the blocks of
$C^\top C$ are $\tfrac1mH'^\top H'$, $\tfrac1mH'^\top h$ and
$\tfrac1m\nor{H'H'^{+}h}^2+s_k=\tfrac1m\nor h^2$. The infinite-width case is identical,
with star products; $\bar C$ is deterministic, being built from them.

\emph{(ii)} By induction on $j$. After the \colmul\ lines only the \rowmul\ lines
change the parameters of $\sW$, so $R_{\sW\mid\cF_{t_i-1}}=R$ and
$\mu_{\sW\mid\cF_{t_1-1}}=\mu^{\mathrm{col}}$; for $j=1$, $D=\sigma_1=\nor{v^{(1)}}/\sqrt m$.
Let $V',U',Y',D'$ refer to the first $j-1$ lines, with
$U'=V'\mu^{\mathrm{col}}+D'^\top Y'R$ and $D'^\top D'=\tfrac1mV'V'^\top$, and write
$v:=v^{(j)}$, $b:=vV'^{+}$, $v^\perp:=v-bV'$. By Corollary~\ref{cor:gvars}(ii),
\eqref{eq:row-noise} and $GH^{+}=\mu^{\mathrm{col}}$,
\[
u^{(j)}=bU'+v^\perp\mu^{\mathrm{col}}+\sigma_jY^{(j)}R,
\qquad\sigma_j=\nor{v^\perp}/\sqrt m .
\]
Substituting the induction hypothesis, $bV'\mu^{\mathrm{col}}+v^\perp\mu^{\mathrm{col}}=v\mu^{\mathrm{col}}$,
and $U=V\mu^{\mathrm{col}}+D^\top YR$ with
\[
D:=\begin{pmatrix}D'&D'b^\top\\0&\sigma_j\end{pmatrix}.
\]
By $D'^\top D'=\tfrac1mV'V'^\top$ and $V'V'^\top b^\top=V'(V'^{+}V')^\top v^\top=V'v^\top$,
the blocks of $D^\top D$ are $\tfrac1mV'V'^\top$, $\tfrac1mV'v^\top$ and
$\tfrac1m\nor{bV'}^2+\sigma_j^2=\tfrac1m\nor v^2$. The infinite-width case is
identical, with two differences: the term $\E\sqa{\bar v^\perp\bG}\bH^{+}$ vanishes,
by \eqref{eq:row-col-uncorrelated}, and the right factor acts on $\bar Y$ as the
identity, by Corollary~\ref{cor:gvars}(iii).
\end{proof}

\begin{lemma}[Column measurability in the coupling]
\label{lem:fwd-measurable}
Let the program be forward--backward and satisfy Assumption~\ref{ass:nondeg}, and
suppose that each \colmul\ line is realized as in \eqref{eq:col-noise} with the
same noise in both executions, $\bar Z^{(i)}=Z^{(i)}$. Then:
\begin{enumerate}
\item[\emph{(i)}] the finite-width execution of every column is
  $\bF^{\mathrm{col}}$-measurable;
\item[\emph{(ii)}] for every row $\sr:\Row(n)$ other than a seed, $p<\infty$ and
  $a\le n$, almost surely in the coupling,
  $\E\sqa{\abs{\bar r_a}^p\mid\bF^{\mathrm{col}}}^{1/p}\le\scc/\sqrt n$.
\end{enumerate}
\end{lemma}

\begin{proof}
\emph{(i)} For a \colmul\ line $\sg=\sW\sh$, by Corollary~\ref{cor:gvars}(i),
\begin{equation}
\label{eq:col-coupling-explicit}
g=GH^{+}h+\sqrt s\,Z,\qquad\bar g=\bG\bH^{+}\bar h+\sqrt{\bar s}\,Z,
\qquad s=\tfrac1m\nor{h^\perp}^2,\quad\bar s=\tfrac1m\,\bar h^{\perp*}\bar h^\perp,
\end{equation}
where $\bH^{+}\bar h$ and $\bar s$ are deterministic. If $\bar s>0$, then
$Z=\bar s^{-1/2}(\bar g-\bG\bH^{+}\bar h)$ is a function of the infinite-width
columns; this is the case if $m\in\nhidd$, since then $\bar s$ is the Schur
complement of the last diagonal entry of the normalized Gram matrix $\bar\Gamma$ of
$(\bH,\bar h)$, so that $\bar s=1/(\bar\Gamma^{-1})_{kk}\ge\lmin(\bar\Gamma)\ge\lambda$,
by Assumption~\ref{ass:nondeg} and the remark after it. If $\bar s=0$, then
$m\notin\nhidd$, so $H=\bH$ and $h=\bar h$ are deterministic
(Remark~\ref{rem:nonhidden}), $s=\bar s=0$, and $g=GH^{+}h$ does not involve $Z$.
By induction on $\ell\le\ell_0$, the finite-width columns of the first $\ell$ lines
are functions of the noises with $\bar s>0$ of these lines, and these noises are
functions of the infinite-width columns of the same lines; \nonlin\ lines preserve
both statements.

\emph{(ii)} Let $X:=(\bar z^{(\ell)})_{\ell\le\ell_0}$, so that
$\bF^{\mathrm{col}}=\sigma(X)$. By Lemma~\ref{lem:row-moments} and the Doob--Dynkin
lemma \cite[Theorem~20.1]{billingsley1995probability} there is a Borel function
$\psi_a\le(\scc/\sqrt n)^p$ with
\[
\E\sqa{\abs{\bar r_a}^p\mathbbm 1_B(X)}=\E\sqa{\psi_a(X)\mathbbm 1_B(X)}
\qquad\text{for every Borel set }B .
\] Both sides depend only on the joint law of $(X,\bar r)$, which the
coupling preserves, so $\psi_a(X)=\E\sqa{\abs{\bar r_a}^p\mid\bF^{\mathrm{col}}}$ in
the coupling.
\end{proof}

\subsection{Induction}
\label{subsec:induction}

\emph{The coupling.} On a common probability space, let $Z^{(r)}\sim\cN(0,\Id_n)$, for
every \colmul\ line $r$ with output of length $n$, and $Y^{(r)}\sim\cN(0,\Id_m)$, a row
of length $m$, for every \rowmul\ line $r$ with output of length $m$, all independent.
We define both executions line by line from these noises: inputs, \nonlin\
and \cononlin\ lines as in Definition~\ref{def:executions}, \colmul\ lines by
\eqref{eq:col-noise} and \rowmul\ lines by \eqref{eq:row-noise}, with
$\bar Z^{(r)}=Z^{(r)}$ and $\bar Y^{(r)}=Y^{(r)}$. In either execution the first $r-1$
lines are functions of their noises, so the noise of line $r$ is independent of
them, and by Corollary~\ref{cor:gvars} the output of line $r$ has the correct
conditional law given the previous lines; hence each execution has its law. We prove,
by induction on $r\le M$, that, with $\Delta_r$ as in \eqref{eq:Delta-r},

\begin{equation}
\label{eq:induction-bound}
\nor{\Delta_r}_{L^p}\le\scc\sum_{m\in\nhidd(r)}\frac1{\sqrt m}
\qquad\text{for every }p\ge1 .
\end{equation}
Here $\scc$ depends also on $\lambda$ and $\rho$.  Taking $r=M$ gives
\eqref{eq:main-coupling} for this coupling, and \eqref{eq:main-bound} follows, the
Wasserstein distance being bounded by the $L^p$ distance under any coupling;\
Corollary~\ref{cor:kernel-lln} follows from its conditional form. Scalar lines play no role and are skipped.

\emph{Moment bounds.} For every column or row $\sz$ produced up to line $r-1$, by
\eqref{eq:linear-growth} and the induction hypothesis,
\begin{equation}
\label{eq:moment-bounds}
\nor{\frac{z}{\kappa_\sz}}_{L^q}\le\nor{\frac{\bar z}{\kappa_\sz}}_{L^q}+\nor{\Delta_{r-1}}_{L^q}\le\scc
\qquad\text{for every }q<\infty,
\end{equation}
and every expectation $\E\sum_a\bar z_a\bar z'_a/(\kappa_\sz\kappa_{\sz'})$ is bounded by a
structural constant, by \eqref{eq:pairing-repr}.

\emph{Base case.} For $r=0$ there are only inputs, with the same execution in both
rules, so $\Delta_0=0$.  For the inductive step, $\Delta_r$ is $\Delta_{r-1}$ with
the component $(z^{(r)}-\bar z^{(r)})/\kappa_r$ appended, so
$\nor{\Delta_r}_{L^p}\le\nor{\Delta_{r-1}}_{L^p}+\nor{(z^{(r)}-\bar z^{(r)})/\kappa_r}_{L^p}$;
since $\nhidd(r-1)\subseteq\nhidd(r)$, it suffices to show
$\nor{(z^{(r)}-\bar z^{(r)})/\kappa_r}_{L^p}\le\scc\sum_{m\in\nhidd(r)}m^{-1/2}$.

Now we distinguish cases for the $r$-th line.

\subsubsection*{\nonlin\ lines}
Let line $r$ be $\sh=\varphi(\sz_1,\dots,\sz_q):\Col(n)$. All scales are $\sqrt n$,
and since $\varphi$ is Lipschitz,
\[
\frac{\nor{h-\bar h}}{\sqrt n}\le\Lip(\varphi)\Bigl(\sum_{s\le q}\frac{\nor{z_s-\bar z_s}^2}{n}\Bigr)^{1/2}\le\sqrt q\,\Lip(\varphi)\nor{\Delta_{r-1}} .
\]

\subsubsection*{\cononlin\ lines}
Let line $r$ be $\sv=\sum_{i\le k}\su_i\diag(\chi_i(\sz)):\Row(n)$, with
$\sz=(\sz_1,\dots,\sz_q)$ columns. All rows have scale $1$. Split
\begin{equation}
\label{eq:cononlin-split}
v-\bar v=\underbrace{\sum_{i\le k}\bra{u_i-\bar u_i}\diag(\chi_i(z))}_{\mathrm{(A)}}
+\underbrace{\sum_{i\le k}\bar u_i\diag\bra{\chi_i(z)-\chi_i(\bar z)}}_{\mathrm{(B)}} .
\end{equation}
Since the $\chi_i$ are bounded,
$\nor{\mathrm{(A)}}\le\max_i\nor{\chi_i}_\infty\sum_i\nor{u_i-\bar u_i}\le\scc\nor{\Delta_{r-1}}$.
For (B), set $\alpha_i:=\chi_i(z)-\chi_i(\bar z)\in\R^n$, which is
$\bF^{\mathrm{col}}$-measurable by Lemma~\ref{lem:fwd-measurable}(i); the $\su_i$ are
not seeds. For $p\ge2$, $\nor{\mathrm{(B)}}^2\le k\sum_i\sum_a\alpha_{i,a}^2\bar u_{i,a}^2$,
and by Minkowski's inequality in conditional $L^{p/2}$ and
Lemma~\ref{lem:fwd-measurable}(ii),
\[
\E\sqa{\nor{\mathrm{(B)}}^p\mid\bF^{\mathrm{col}}}^{2/p}
\le k\sum_{i,a}\alpha_{i,a}^2\,\E\sqa{\abs{\bar u_{i,a}}^p\mid\bF^{\mathrm{col}}}^{2/p}
\le\frac{\scc}{n}\sum_i\nor{\alpha_i}^2\le\frac{\scc}{n}\sum_{s\le q}\nor{z_s-\bar z_s}^2,
\]
the $\chi_i$ being Lipschitz. Taking expectations,
$\nor{\mathrm{(B)}}_{L^p}\le\scc\nor{\Delta_{r-1}}_{L^p}$, each $(z_s-\bar z_s)/\sqrt n$
being a component of $\Delta_{r-1}$; the case $p<2$ follows from $p=2$. In both kinds of line $\nhidd(r)=\nhidd(r-1)$, and
\eqref{eq:induction-bound} follows.

The two remaining cases are line $r$ being a \colmul\ or
\rowmul\ line of $\sW:\Mat(n,m)$, with $k$ \colmul\ and $j$ \rowmul\ lines of $\sW$ up
to line $r$ included. For these two cases we recall some notation from Section \ref{sec:conditional}. Let $H,G,V,U$ be as in \eqref{eq:GHUV-matrices} at line $r$,
$P:=HH^{+}$ as in \eqref{eq:PQ}, $R:=\Id_m-P$ and $\mu^{\mathrm{col}}:=GH^{+}$; let
$Z:=(Z^{(1)},\dots,Z^{(k)})\in\R^{n\times k}$ and $Y\in\R^{j\times m}$ collect the
noises of these lines, and let $\varepsilon_k$, $\varepsilon_j$ be the last vectors of
the canonical bases of $\R^k$, $\R^j$. By \cref{lem:cholesky-representation},
\[
G=ZC,\quad \bG=Z\bar C,\qquad U=V\mu^{\mathrm{col}}+D^\top YR,\quad \bU=\bar D^\top Y,
\]
with $C,\bar C,D,\bar D$ upper triangular with non-negative diagonal,
$C^\top C=\tfrac1mH^\top H$, $\bar C^\top\bar C=\tfrac1m\bH^*\bH$,
$D^\top D=\tfrac1mVV^\top$, $\bar D^\top\bar D=\tfrac1m\bV\bV^*$, and $\bar C,\bar D$
deterministic.

\subsubsection*{\colmul\ lines}
Let line $r$ be $\sg=\sW\sh$ with $\sW:\Mat(n,m)$, the $k$-th \colmul\ line of $\sW$.
The coupling is \eqref{eq:col-noise} with the same noises, $\bar Z=Z$, that is
\eqref{eq:col-coupling-explicit}.  Since $G=ZC$ and $\bG=Z\bar C$,
$g-\bar g=Z(C-\bar C)\varepsilon_k$.\ If $m\notin\nhidd$, the column arguments of $\sW$ are
deterministic and the same in both executions (Remark~\ref{rem:nonhidden}), so
$C=\bar C$, both being built from the same Gram data by the recursion of
Lemma~\ref{lem:cholesky-representation}(i), and $g=\bar g$. Let $m\in\nhidd$. Set
$\Gamma:=\tfrac1mH^\top H$ and
$\bar\Gamma:=\tfrac1m\bH^*\bH$. Then $\lmin(\bar\Gamma)\ge\lambda$ by
Assumption~\ref{ass:nondeg} and the remark after it, and
$\nor{\bar\Gamma}_F\le\scc$ by \eqref{eq:pairing-repr}.
 Since $\nor{g-\bar g}\le\nor Z_F\nor{C-\bar C}_F$,\
Lemma~\ref{lem:cholesky} and H\"older's inequality give
\[
\nor{\frac{g-\bar g}{\sqrt n}}_{L^p}
\le\scc\nor{\frac{\nor Z_F}{\sqrt n}}_{L^{3p}}\nor{1+(\tr\Gamma)^{1/2}}_{L^{3p}}\nor{\Gamma-\bar\Gamma}_{L^{3p}} .
\]
 The first factor is bounded since $\nor Z_F^2$ is chi-squared with $nk$ degrees
of freedom, so that $\nor Z_F^2/n$ has moments bounded in terms of $k$ only; the
second by \eqref{eq:moment-bounds}, since $\tr\Gamma=\sum_i\nor{h^{(i)}}^2/m$. The
third is a sum over the $k^2$ entries
$\tfrac1m\bra{h^{(i)\top}h^{(i')}-\bar h^{(i)*}\bar h^{(i')}}$, each at most
$\scc\sum_{m'\in\nhidd(r)}m'^{-1/2}$ in $L^{3p}$ by the conditional form of
Corollary~\ref{cor:kernel-lln} at stage $r-1$: its hypothesis \eqref{eq:lln-hyp} is
the induction hypothesis, and $m\in\nhidd(r)$, the $h^{(i)}$ having length $m$ and
being arguments of lines up to $r$.

\subsubsection*{\rowmul\ lines}
Let line $r$ be $\su=\sv\sW$ with $\sW:\Mat(n,m)$, the $j$-th \rowmul\ line of $\sW$.
By Definition~\ref{def:fb-program}(5), $m\in\nhidd$, and all $k$ \colmul\ lines of
$\sW$ precede line $r$. The coupling is \eqref{eq:row-noise} with
the same noises, $\bar Y=Y$.  Then
\[
u-\bar u
=\underbrace{\varepsilon_j^\top\bra{D-\bar D}^\top Y}_{\mathrm{(I)}}
\ \underbrace{-\,\varepsilon_j^\top D^\top YP}_{\mathrm{(II)}}
\ +\ \underbrace{v\,\mu^{\mathrm{col}}}_{\mathrm{(III)}} .
\]
Indeed, the last rows of $U$ and $\bU$ are
\[
u=v\,\mu^{\mathrm{col}}+\varepsilon_j^\top D^\top YR,
\qquad
\bar u=\varepsilon_j^\top\bar D^\top Y,
\]
and $R=\Id_m-P$. Thus (I) is the error in the row Gram data, while (II) and (III) are
the components of $u$ along $\Ran P$, the noise and the part determined by the column
observations, which are absent in the infinite-width execution (see the discussion
after Corollary~\ref{cor:gvars}).

\emph{Term \textnormal{(I)}.} If $n\notin\nhidd$, the rows $V=\bV$ are
deterministic (Remark~\ref{rem:nonhidden}), so $D=\bar D$ by the recursion of
Lemma~\ref{lem:cholesky-representation}(ii), and (I) vanishes. Let $n\in\nhidd$.
 The matrices $\sqrt m\,D$, $\sqrt m\,\bar D$ are upper triangular with
non-negative diagonal, with $(\sqrt mD)^\top(\sqrt mD)=VV^\top$ and
$(\sqrt m\bar D)^\top(\sqrt m\bar D)=\bV\bV^*$;
$\lmin(\bV\bV^*)\ge\lambda$ by Assumption~\ref{ass:nondeg} and the remark after it, and
$\nor{\bV\bV^*}_F\le\scc$ by \eqref{eq:pairing-repr}. Since
$\nor{\mathrm{(I)}}\le\nor Y_F\nor{D-\bar D}_F=m^{-1/2}\nor Y_F\nor{\sqrt mD-\sqrt m\bar D}_F$,\
Lemma~\ref{lem:cholesky} and H\"older's inequality give
\[
\nor{\mathrm{(I)}}_{L^p}
\le\scc\nor{\frac{\nor Y_F}{\sqrt m}}_{L^{3p}}\nor{1+(\tr VV^\top)^{1/2}}_{L^{3p}}\nor{VV^\top-\bV\bV^*}_{L^{3p}}
\le\scc\sum_{m'\in\nhidd(r)}\frac1{\sqrt{m'}},
\]
 the first factor being bounded since $\nor Y_F^2$ is chi-squared with $jm$
degrees of freedom, the second by \eqref{eq:moment-bounds}, since
$\tr VV^\top=\sum_i\nor{v^{(i)}}^2$, and the third, a sum over $j^2$ entries, by the
conditional form of Corollary~\ref{cor:kernel-lln}, with $n\in\nhidd(r)$ as for the
\colmul\ lines.

\emph{Term \textnormal{(II)}.}  Since $\varepsilon_j$ is a unit vector,
$\nor{\mathrm{(II)}}\le\nor D_{\op}\nor{YP}_{\op}\le\nor D_F\nor{YP}_F$, and by the
Cauchy--Schwarz inequality
\[
\nor{\mathrm{(II)}}_{L^p}\le\nor{\nor D_F}_{L^{2p}}\nor{\nor{YP}_F}_{L^{2p}} .
\]
For the first factor, $\nor D_F^2=\tr(D^\top D)=\tfrac1m\sum_{i\le j}\nor{v^{(i)}}^2$,
where the rows $v^{(i)}$ of $V$ have scale $1$; by \eqref{eq:moment-bounds}, $j$ being
structural, $\nor{\nor D_F}_{L^{2p}}\le\scc/\sqrt m$. For the second, $P$ is a function
of the finite-width columns, hence of the inputs and of the noises of the \colmul\
lines, so $Y$ is independent of $P$. Conditionally on $P$, the rows of $YP$ are
independent $\cN(0,P)$, with $P$ an orthogonal projector of rank at most $k$; hence
$\nor{YP}_F^2$ is chi-squared with at most $jk$ degrees of freedom, and
$\nor{\nor{YP}_F}_{L^{2p}}\le\scc$, a constant depending only on $p$ and $jk$, not on
$m$. Therefore
\[
\nor{\mathrm{(II)}}_{L^p}\le\frac{\scc}{\sqrt m}.
\]

\emph{Term \textnormal{(III)}.}  Since $\mu^{\mathrm{col}}=GH^{+}=ZCH^{+}$, we
have $\mathrm{(III)}=(vZ)(CH^{+})$. The matrix
$(CH^{+})(CH^{+})^\top=C(H^\top H)^{+}C^\top=\tfrac1mC(C^\top C)^{+}C^\top$ is $\tfrac1m$
times an orthogonal projector, so $\nor{xCH^{+}}^2\le\nor x^2/m$ for every row $x$, and
$\nor{\mathrm{(III)}}\le m^{-1/2}\nor{vZ}$. Since $m\in\nhidd$,
$\lmin(\bar C^\top\bar C)=\lmin(\bar\Gamma)\ge\lambda$ as for the \colmul\ lines, so
$\bar C$ is invertible with $\nor{\bar C^{-1}}_{\op}\le\lambda^{-1/2}$, and
$Z=\bG\bar C^{-1}$. Hence
\[
\nor{\mathrm{(III)}}\le(\lambda m)^{-1/2}\nor{v\bG},
\qquad
v\bG=(v-\bar v)\bG+\bar v\bG.
\]
\begin{itemize}
\item If $n\in\nhidd$:
  $\nor{(v-\bar v)\bG}_{L^p}\le\nor{v-\bar v}_{L^{2p}}\nor{\bG}_{L^{2p}}\le\scc\sqrt n\sum_{m'\in\nhidd(r-1)}m'^{-1/2}$
  by the induction hypothesis and \eqref{eq:linear-growth}, the columns of $\bG$
  having scale $\sqrt n$, and
  $\nor{\bar v\bG}_{L^p}\le\scc$ by Corollary~\ref{cor:fluctuations}. Since
  $\sqrt{n/m}\le\sqrt\rho$, and $\sqrt{n/m}\le1$ if $n\le m$,
  \[
  \nor{\mathrm{(III)}}_{L^p}\le\scc\sqrt{\frac nm}\sum_{m'\in\nhidd(r-1)}\frac1{\sqrt{m'}}+\frac{\scc}{\sqrt m}
  \le\scc\sum_{m'\in\nhidd(r-1)\cup\cur m}\frac1{\sqrt{m'}} .
  \]
\item If $n\notin\nhidd$, as for the readout, then $v=\bar v$ is deterministic
  (Remark~\ref{rem:nonhidden}), and  by Definition~\ref{def:executions} $v\bG$ is
  a centred Gaussian vector with covariance $\nor v^2\,\bar\Gamma$, where
  $\nor{\bar\Gamma}\le\scc$; hence $\nor{v\bG}_{L^p}\le\scc$ and\
  $\nor{\mathrm{(III)}}_{L^p}\le\scc/\sqrt m$, without using $\rho$.
\end{itemize}

\emph{Conclusion.} If $k=0$ then $P=0$ and $\mu^{\mathrm{col}}=0$, and (II), (III)
vanish. If $k\ge1$, then $m\in\nhidd(r)$,  the column arguments of $\sW$ being
used before line $r$. In both cases,  adding the bounds for (I), (II)
and (III) and using $\nhidd(r-1)\cup\cur m\subseteq\nhidd(r)$,
$\nor{u-\bar u}_{L^p}\le\nor{\mathrm{(I)}}_{L^p}+\nor{\mathrm{(II)}}_{L^p}+\nor{\mathrm{(III)}}_{L^p}
\le\scc\sum_{m'\in\nhidd(r)}m'^{-1/2}$, which completes the induction.

\section{Training in the NTK parametrization}
\label{sec:training}

We now consider finitely many steps of gradient descent. The program describing
training is not forward--backward, so Definition~\ref{def:executions} does not cover
it. Assumption~\ref{ass:nondeg} (non-degeneracy) also fails in general: after one step the forward pass queries the
initial matrix on a column $h_1$ that differs from $h_0$ only slightly, so the
normalized Gram matrix of $(h_0,h_1)$ degenerates as the width grows. In the NTK parametrization, however, the weights
stay close to their initialization and the tangent kernel is nearly constant during
training \cite{jacot,Lee2020,chizat2019lazy}: every normalized hidden variable moves
only by $o(1)$, and the order-one effects are confined to the finitely many
outputs. We therefore compare the trained
network with the initial one at finite width, by deterministic perturbation bounds,
and the initial one with its limit, by Theorem~\ref{thm:main}.
This result is a quantitative counterpart of the architectural universality of NTK
training dynamics \cite{yang2021tp2b}, and gives a fixed-horizon
discrete-time analogue for every architecture expressed by a program. The
longer-time shallow gradient-flow result of \cite{mosig26} uses additional
quadratic-loss, spectral and width assumptions.

\subsection{Setting}
\label{subsec:ntk-setting}

We fix the following setting and notation for the rest of the section. Let $\cA$ be the forward pass of the architecture under study: a $\netsor$ program (Subsection~\ref{subsec:programs}) consisting of \colmul\ and \nonlin\ lines, whose inputs are data columns and matrices, and whose \nonlin\ functions have bounded and Lipschitz partial
derivatives. We assume that its output $\sy:\Col(d_{\mathrm{out}})$ is produced by a
\colmul\ line and is not the argument of other lines, and that every column other
than the data inputs and $\sy$ has length in $\nhidd$, the hidden widths of
$\cA$ (Definition~\ref{def:structural}). A value of the data inputs is
a point $x\in\R^{d_{\mathrm{in}}}$, $d_{\mathrm{in}}$ being the sum of their
dimensions, and we write $z(x)$ for the execution of a variable $\sz$ at $x$, and $y(x)$ for that of the output $\sy$. Let
$x_1,\dots,x_B\in\R^{d_{\mathrm{in}}}$ be the training points, with labels
$\gamma_1,\dots,\gamma_B\in\R^{d_{\mathrm{out}}}$, and let
$\cX\subset\R^{d_{\mathrm{in}}}$ be a finite set containing them, together with
the test points at which the network is evaluated. The loss is
$\cL:=\tfrac1B\sum_{i\le B}\ell(y(x_i),\gamma_i)$, where
$\ell:\R^{d_{\mathrm{out}}}\times\R^{d_{\mathrm{out}}}\to\R$ is such that each $\ell(\cdot,\gamma)$ is $C^1$ with Lipschitz gradient $\nabla\ell(\cdot,\gamma)$, and we write $\Lip(\nabla\ell):=\max_{i\le B}\Lip(\nabla\ell(\cdot,\gamma_i))$. Throughout this section
$\abs\cdot$ is the Euclidean norm on $\R^{d_{\mathrm{out}}}$, and $\nor\cdot_{\op}$
the operator norm of a matrix.

Training for $T$ steps is described by a program $\cT$ built from $\cA$. Its inputs are the
$\Mat$-inputs $\sW_0$ of $\cA$, the data inputs, with one copy for each $x\in\cX$,
and the coordinate seeds
$\varepsilon_1,\dots,\varepsilon_{d_{\mathrm{out}}}:\Row(d_{\mathrm{out}})$, the rows
of $\Id_{d_{\mathrm{out}}}$. As in Subsection~\ref{subsec:backward-passes}, the seed
$\varepsilon_c$ selects the scalar output $\varepsilon_c\,\sy(x)=y_c(x)$, the $c$-th
coordinate of the output, whose gradient is computed by the backward pass with
seed $\varepsilon_c$. The lines of $\cT$ form the blocks
\[
\cB_0,\ \cU_0,\ \cB_1,\ \cU_1,\ \dots,\ \cU_{T-1},\ \cB_T ,
\]
where $\cB_t$ computes the architecture and its gradients with the matrices
$\sW_t$, and $\cU_t$ updates them to $\sW_{t+1}$. The block $\cB_t$ consists of
the lines of $\cA$ at every $x\in\cX$, with matrices
$\sW_t$, followed by the backward passes \eqref{eq:chain-rule} of the scalar
outputs $f=\varepsilon_c\,\sy(x)$ for every $c\le d_{\mathrm{out}}$ and $x\in\cX$, without
the lines whose output length is not a hidden width. For a vector
variable $\sz$ of $\cB_0$ we write $\sz_t$ for its copy in $\cB_t$. For a column
variable $\sz$ of $\cA$ other than a data input, let
$R_{\sz,t}(x)\in\R^{d_{\mathrm{out}}\times\dim\sz}$ be the matrix whose $c$-th row is
the row $\partial f/\partial\sz$ of the backward pass with seed $\varepsilon_c$ in
$\cB_t$: that is, $\sv_\sz$ if $\sz$ is produced by a \colmul\ line and $\su_\sz$ if
by a \nonlin\ line, in the notation \eqref{eq:uv-notation}. We call $R_{\sz,t}(x)$
the \emph{output Jacobian} of $\sz$ at $x$: its $c$-th row is
$\partial y_c(x)/\partial\sz$, computed with the matrices $\sW_t$. If $\sz$ is not
an ancestor of $\sy$, the backward passes contain no row for $\sz$, and we set
$R_{\sz,t}(x):=0$, its true value. Thus $R_{\sy,t}=\Id_{d_{\mathrm{out}}}$ and, summing over the uses of
$\sW$,
\[
\nabla_\sW\,y_c(x)=\sum_{\sg=\sW\sh}R_{\sg,t}(x)_{c}^{\top}\,h_t(x)^\top
\qquad\text{at }\sW=\sW_t,
\]
the sum running over the \colmul\ lines of $\cA$ with matrix $\sW$, and
$R_{\sg,t}(x)_c$ denoting the $c$-th row. The block $\cU_t$ performs one step of
gradient descent. It computes the scalars $y_{c,t}(x_i)=\varepsilon_c\,y_t(x_i)$ by
\pairl\ lines; the columns
$\sk_{\sg,i,t}:=R_{\sg,t}(x_i)^\top\nabla\ell_{i,t}$, where
$\nabla\ell_{i,t}:=\nabla\ell(y_t(x_i),\gamma_i)$, by \nonlin\ lines whose arguments are
the rows of $R_{\sg,t}(x_i)$, used as columns through $\sharp$, and the scalars
$y_{c,t}(x_i)$; and, for every $\sW:\Mat(n,m)$, the \gdl\ line
\begin{equation}
\label{eq:ntk-gd}
\sW_{t+1}=\sW_t-\Delta^\sW_t,
\qquad
\Delta^\sW_t:=\frac{\eta}{Bm}\sum_{i\le B}\ \sum_{\sg=\sW\sh}\sk_{\sg,i,t}\,h_t(x_i)^\top .
\end{equation}
By the formula for $\nabla_\sW y_c$, this is gradient descent on $\cL$ with learning
rate $\eta$ on $\theta=\sqrt m\,\sW$, the NTK parametrization. The blocks $\cU_t$ use
$\sharp$ and scalar arguments, so $\cT$ is not forward--backward. Its finite-width
execution is defined as in Definition~\ref{def:executions}, a \gdl\ line being
realized as the update of the matrix; we write $z_t(x)$, $R_{\sz,t}(x)$ and $W_t$ for
the executions. We do not define an infinite-width execution of $\cT$, only of
the forward--backward program $\cT_0$ below.

The \emph{initial program} $\cT_0$ is the initial segment of $\cT$ preceding the
first update block: its inputs and the block $\cB_0$, that is, the lines of $\cA$ at
the points of $\cX$ and their backward passes, all at initialization. Each line of
$\cT_0$ is a line of a copy of $\cA$ or of one of the backward passes; conditions
(1)--(5) of Definition~\ref{def:fb-program} concern single lines and hold for each
backward pass by Proposition~\ref{prop:admissible}, hence $\cT_0$ is
forward--backward. Unlike $\cT$, it therefore has both executions of
Definition~\ref{def:executions}, and Theorem~\ref{thm:main} applies to it. Its
finite-width execution consists of the $z_0(x)$ and $R_{\sz,0}(x)$. The program
$\cT_0$ has the same hidden widths as $\cA$, since the backward passes only add
\rowmul\ lines with output dimension in $\nhidd$; we set $N:=\min\nhidd$.

\begin{example}[Example~\ref{ex:rnn}, one step of training]
\label{ex:rnn-train}
Let $\cA$ be the forward pass, lines~1--6, of Program~\ref{alg:rnn-backprop}, with
$d_{\mathrm{out}}=1$, so that $\se=\varepsilon_1=1$. Take $T=1$, a single training
point $x=(x_1,x_2)\in\R^{2d}$ with label $\gamma\in\R$, $\cX=\cur x$, and write
$\ell'(y):=\partial_y\ell(y,\gamma)$. Thus, for $T=1$, the training program $\cT$ has the three blocks
$\cB_0,\cU_0,\cB_1$: here $\cB_0$ is Program~\ref{alg:rnn-backprop} (the
architecture $\cA$ at $x$ with the initial matrices, plus its backward passes),
so $\cT_0=\cB_0$; $\cU_0$ is lines 12--17 of Program~\ref{alg:rnn-train} below;
and $\cB_1$ repeats the forward lines 1--6 with the updated matrices together
with the backward lines 7--11. The block $\cU_0$ and the forward lines of
$\cB_1$ are
\begin{algorithm}[H]
\floatname{algorithm}{Program}
\caption{One step of gradient descent on Program~\ref{alg:rnn-backprop}}
\label{alg:rnn-train}
\begin{algorithmic}
\setcounter{algln}{11}
\State \algline $\ss=\se\sy:\Scal$ \Comment{\pairl}
\State \algline $\sk_o=\ell'(\ss)\,\se^\sharp:\Col(1)$ \Comment{\nonlin}
\State \algline $\sk_i=\ell'(\ss)\,\sv_i^\sharp:\Col(n)$, \quad $i=1,2,3$ \Comment{\nonlin}
\State \algline $\sW_x'=\sW_x-\tfrac\eta d\,(\sk_1\sx_1^\top+\sk_2\sx_2^\top)$ \Comment{\gdl}
\State \algline $\sW_h'=\sW_h-\tfrac\eta n\,\sk_3\sh_1^\top$ \Comment{\gdl}
\State \algline $\sW_o'=\sW_o-\tfrac\eta n\,\sk_o\sh_2^\top$ \Comment{\gdl}
\State \algline lines 1--6 in Program~\ref{alg:rnn-backprop} with $\sW_x',\sW_h',\sW_o'$, producing $\sg_1',\sh_1',\sg_3',\sg_2',\sh_2',\sy'$
\end{algorithmic}
\end{algorithm}
Line~14 stands for three lines, and $\cB_1$ also contains the backward lines~7--11
at the new matrices, which are needed only for a further step. By
\eqref{eq:chain-rule}, $R_{\sg_i,0}(x)=\sv_i$ and $R_{\sy,0}(x)=1$, so
$\sk_{\sg_i,1,0}=\sk_i$ and $\sk_{\sy,1,0}=\sk_o$, and lines~15--17 are
\eqref{eq:ntk-gd}, with $m=d$ for $\sW_x$, which is used by two \colmul\ lines, and
$m=n$ for $\sW_h,\sW_o$. Program~\ref{alg:rnn-train} violates
Definition~\ref{def:fb-program}(1) at lines~13--17 and (2) at lines~13--14, through
the scalar $\ss$. It also shows why Theorem~\ref{thm:main} cannot be applied to
$\cT$: line~18 gives
$\sg_3'=\sW_h\sh_1'-\tfrac\eta n(\sh_1^\top\sh_1')\,\sk_3$, so $\sW_h$ is queried on
both $\sh_1$ and $\sh_1'$. Since
$\nor{g_1'-g_1}\le\tfrac\eta d\,\abs{\ell'(s)}
\bigl(\nor{v_1}\nor{x_1}^2+\nor{v_2}\abs{x_2^\top x_1}\bigr)$ is of order one, so is
$\nor{h_1'-h_1}$. The Gram matrix $\Gamma$ of $(h_1,h_1')/\sqrt n$ then satisfies
$\lambda_{\min}(\Gamma)\le\nor{h_1'-h_1}^2/(2n)=O(1/n)$, and
Assumption~\ref{ass:nondeg} fails.
\end{example}

\subsection{Main result}
\label{subsec:ntk-result}

The \emph{tangent kernel} at step $t$ is the matrix
\begin{equation}
\label{eq:ntk-kernel}
\Theta_t(x,x'):=\sum_{\sW:\Mat(n,m)}\frac1m\sum_{\sg=\sW\sh,\ \sg'=\sW\sh'}
R_{\sg,t}(x)\,R_{\sg',t}(x')^\top\;h_t(x)^\top h'_t(x')\in\R^{d_{\mathrm{out}}\times d_{\mathrm{out}}},
\end{equation}
for $x,x'\in\cX$, the inner sum running over pairs of \colmul\ lines of $\cA$ with
matrix $\sW$; the cross terms account for weight sharing. Its \emph{limit}
$\bar\Theta(x,x')$, which is a deterministic kernel, is defined by the same formula, with $R_{\sg,t}(x)R_{\sg',t}(x')^\top$
replaced by $\bar R_\sg(x)\bar R_{\sg'}(x')^*$ and $h_t(x)^\top h'_t(x')$ by
$\bar h(x)^*\bar h'(x')$, computed in the infinite-width execution of $\cT_0$. The \emph{limiting dynamics} is the recursion, started from the
Gaussian outputs of the infinite-width execution of $\cT_0$,
\begin{equation}
\label{eq:limit-dynamics}
\bar y_0(x):=\bar y(x),
\qquad
\bar y_{t+1}(x)=\bar y_t(x)-\frac\eta B\sum_{i\le B}\bar\Theta(x,x_i)\,\nabla\ell(\bar y_t(x_i),\gamma_i),
\qquad x\in\cX .
\end{equation}
It is a deterministic, nonlinear function of a Gaussian vector.

\begin{theorem}[Quantitative NTK training]
\label{thm:ntk}
Let $\cT_0$ satisfy Assumption~\ref{ass:nondeg}, let $N=\min\nhidd\ge3$, and fix
$T\in\N$ and $p\ge1$. There is a coupling of the finite-width execution of $\cT$ with
the infinite-width execution of $\cT_0$ such that
\begin{enumerate}
\item[\emph{(i)}]
$\displaystyle\nor{\max_{t\le T}\max_{x\in\cX}\abs{y_t(x)-\bar y_t(x)}}_{L^p}\le\scc\sqrt{\frac{\log N}N}$;
\item[\emph{(ii)}] for every vector variable $\sz$ of $\cT_0$ of length in $\nhidd$,
$\displaystyle\nor{\max_{t\le T}\frac{\nor{z_t-\bar z}}{\kappa_\sz}}_{L^p}\le\scc\sqrt{\frac{\log N}N}$;
\item[\emph{(iii)}]
$\displaystyle\nor{\max_{t\le T}\max_{x,x'\in\cX}\nor{\Theta_t(x,x')-\bar\Theta(x,x')}_{\op}}_{L^p}\le\scc\sqrt{\frac{\log N}N}$,
\end{enumerate}
where $\scc$ depends only on $p$, $T$, $\eta$, $\Lip(\nabla\ell)$,
$\max_{i\le B}\abs{\nabla\ell(0,\gamma_i)}$, $\lambda$, $\rho$ and
the structural constants of $\cT_0$.
\end{theorem}

 By (ii) and (iii), the hidden variables and the tangent kernel stay at their limits
at initialization: $z_t$ is close to $\bar z$ and $\Theta_t$ to $\bar\Theta$ for every
$t\le T$. Only the outputs move by an amount not vanishing as $N\to\infty$, and by
(i) they follow the recursion \eqref{eq:limit-dynamics}. Their limit
$(\bar y_t(x))_{t\le T,\,x\in\cX}$ is the image of the Gaussian vector
$(\bar y(x))_{x\in\cX}$ under a deterministic map, and it is not Gaussian in general.
For the quadratic loss $\ell(y,\gamma)=\tfrac12\abs{y-\gamma}^2$ the map is affine,
\[
\bar y_{t+1}(x)=\bar y_t(x)-\frac\eta B\sum_{i\le B}\bar\Theta(x,x_i)\bigl(\bar y_t(x_i)-\gamma_i\bigr),
\]
so the limit is Gaussian, and (i) bounds the $p$-Wasserstein distance between the
law of $(y_t(x))_{t\le T,\,x\in\cX}$ and this Gaussian law by $\scc\sqrt{\log N/N}$,
for every $p\ge1$. If moreover $\eta$ is at most $2B$ divided by the largest
eigenvalue of the block matrix $(\bar\Theta(x_i,x_j))_{i,j\le B}$, the limiting
training residuals $(\bar y_t(x_i)-\gamma_i)_{i\le B}$ do not increase in norm, and
$\max_{x\in\cX}\abs{\bar y_t(x)-\bar y_0(x)}$ grows at most linearly in $\eta t$.

Theorem~\ref{thm:ntk} quantifies, for finitely many steps of gradient descent, the
convergence to the limiting dynamics proved for fully connected networks in
\cite{jacot,Lee2020} and for general architectures in \cite{yang2021tp2b}. Most
quantitative results during training compare the trained network with its
linearization, deterministically or with high probability: \cite{chizat2019lazy}, in
terms of the scale of the model; \cite{Lee2020}, with deviations of order $n^{-1/2}$
of the tangent kernel and of the network from its linearization; \cite{arora}, for
ReLU networks of width polynomial in the depth and in the inverse precision.
Lemma~\ref{lem:laziness} below is a statement of this kind, valid for every
realization of the initial matrices. Distributional bounds after training were
obtained in \cite{mosig26} for networks with one hidden layer trained by gradient
flow, with the rate $\sqrt{\log n/n}$ in $W_2$ at a single test point and for times
growing polynomially in the width, and for quantum neural networks in
\cite{girardi2025trained,melchor2025quantitative}. Theorem~\ref{thm:ntk} has the same
rate, for a fixed number of steps, for every architecture expressed by a $\netsor$
program as in Subsection~\ref{subsec:ntk-setting} for which $\cT_0$ satisfies
Assumption~\ref{ass:nondeg}, and jointly in
the inputs, the steps, the hidden variables and the tangent kernel.

\subsection{Proof of Theorem~\ref{thm:ntk}}
\label{subsec:ntk-proof}

We recall the notation of Subsections~\ref{subsec:ntk-setting} and~\ref{subsec:ntk-result}.
The finite-width execution of $\cT$ is determined by the values $W_0$ of its
$\Mat$-inputs, and $W_t$ denotes the value of $\sW$ after the first $t$ \gdl\ lines
\eqref{eq:ntk-gd}. For a vector variable $\sz$ of $\cB_0$ and $x\in\cX$, $z_t(x)$ is the
execution of its copy in $\cB_t$, computed with the matrices $W_t$; in particular
$z_0(x)$ belongs to the finite-width execution of $\cT_0$. For a column variable $\sz$
of $\cA$ other than a data input, $R_{\sz,t}(x)\in\R^{d_{\mathrm{out}}\times\dim\sz}$ is
its output Jacobian in $\cB_t$: its $c$-th row is the row $\partial y_c(x)/\partial\sz$
computed by the backward pass with seed $\varepsilon_c$, so that
$R_{\sy,t}(x)=\Id_{d_{\mathrm{out}}}$, and $R_{\sz,t}(x)=0$ if $\sz$ is not an ancestor
of $\sy$. We write $\nabla\ell_{i,t}:=\nabla\ell(y_t(x_i),\gamma_i)$, $\Theta_t$ for the
tangent kernel \eqref{eq:ntk-kernel}, $\bar z$, $\bar R_\sz$, $\bar\Theta$ for the
corresponding quantities of the infinite-width execution of $\cT_0$, $\bar y_t$ for
the limiting dynamics \eqref{eq:limit-dynamics}, and $N=\min\nhidd$.

Lemmas~\ref{lem:exact-chain} and~\ref{lem:laziness} below are deterministic: they
hold for the execution of $\cT$ started from arbitrary values $W_0$ of the
$\Mat$-inputs. They compare the trained network with the initial one, and bound the
difference by two quantities computed from $W_0$. The first, $\Xi$, is the size of
the network at initialization, each norm being divided by its typical size. The second, $S$,
controls the backward passes: when the columns move by an amount of order one, a
row multiplying the derivative of a nonlinearity moves by an amount of the order of $S$. 

For values $W_0$ of the $\Mat$-inputs, which determine $z_0(x)$ and
$R_{\sz,0}(x)$, let
\[
\Xi:=1+\max_{x\in\cX}\Bigl(\max_{\sz}\frac{\nor{z_0(x)}}{\kappa_\sz}+\max_{\sz'}\nor{R_{\sz',0}(x)}_F+\abs{y_0(x)}\Bigr)+\max_{\sW}\nor{W_0}_{\op} ,
\]
the maxima running over the column variables $\sz$ of $\cA$ of hidden length, the
column variables $\sz'$ of $\cA$ other than the data inputs, and the matrices
$\sW:\Mat(n,m)$ with $m\in\nhidd$; and let $S$ be the largest absolute entry of the
output Jacobians $R_{\sh,0}(x)$, $\sh$ a \nonlin\ output of $\cA$ and $x\in\cX$ ($S:=0$ if $\cA$ has no \nonlin\ lines). The rows of
these matrices are the row arguments of the \cononlin\ lines of $\cT_0$ with
non-constant coefficient. The constant $1$ makes $\Xi\ge1$, so that lower powers
of $\Xi$ are bounded by higher ones.

The next identity is the chain rule along the program, with exact remainders.

\begin{lemma}[Exact chain rule]
\label{lem:exact-chain}
Fix $x\in\cX$ and two families of matrices $\sW$ and $\sW'=\sW-\Delta^\sW$, and denote
by $z$, $z'$ the corresponding executions of $\cA$ at $x$, by $R_\sz$ the matrices
computed with $\sW$, and $\delta z:=z'-z$. Then
\begin{equation}
\label{eq:exact-chain}
y'-y=-\sum_{\sg=\sW\sh}R_\sg\,\Delta^\sW h'+\sum_{\sh=\psi(\sz_1,\dots,\sz_d)}R_\sh\,r_\sh,
\qquad
r_\sh:=\psi(z')-\psi(z)-\sum_{j\le d}D_j\psi(z)\,\delta z_j ,
\end{equation}
the first sum over the \colmul\ lines and the second over the \nonlin\ lines of $\cA$,
with $\psi(z):=\psi(z_1,\dots,z_d)$.
\end{lemma}
\begin{proof}
Index the column variables of $\cA$ as $\sz_l$, in program order, and let $\mathcal I$
be the set of indices of the data inputs. For $l\notin\mathcal I$ and every $j$ we
define a matrix $J_{lj}$. If $\sz_l=\sW\sz_k$ is a \colmul\ line, $J_{lj}:=W$ for
$j=k$ and $J_{lj}:=0$ otherwise. If $\sz_l=\psi(\sz_{k_1},\dots,\sz_{k_d})$ is a
\nonlin\ line, $J_{lj}:=\sum_{i:\,k_i=j}D_i\psi(z)$ is the sum of the derivatives in
the slots occupied by $\sz_j$, and it is $0$ if $\sz_j$ is not an argument. Then, for
$l\notin\mathcal I$,
\begin{equation}
\label{eq:exact-line}
\delta z_l=\sum_jJ_{lj}\,\delta z_j+\nu_l,
\end{equation}
where $\nu_l:=-\Delta^\sW z'_k$ for a \colmul\ line, since
$W'z'_k-Wz_k=W\delta z_k-\Delta^\sW z'_k$, and $\nu_l:=r_{\sz_l}$ for a \nonlin\ line,
by the definition of $r_{\sz_l}$. The backward passes compute $R_\sy=\Id$ and, for
every other $\sz_j$ that is not a data input,
\[
R_{\sz_j}=\sum_{l\notin\mathcal I}R_{\sz_l}J_{lj} .
\]
This is \eqref{eq:chain-rule} for the coordinate seeds: only the lines using $\sz_j$
contribute, and $R_{\sz_j}=0$ if $\sz_j$ is not an ancestor of $\sy$. Multiplying
\eqref{eq:exact-line} by $R_{\sz_l}$ and summing over $l\notin\mathcal I$,
\[
\sum_{l\notin\mathcal I}R_{\sz_l}\nu_l=\sum_{l\notin\mathcal I}R_{\sz_l}\delta z_l
-\sum_j\Bigl(\sum_{l\notin\mathcal I}R_{\sz_l}J_{lj}\Bigr)\delta z_j .
\]
In the last sum, the terms with $j\in\mathcal I$ vanish, since $\delta z_j=0$ for the
data inputs. For $\sz_j=\sy$ the bracket vanishes, $\sy$ being the argument of no
line, and for every other $j$ the bracket is $R_{\sz_j}$. Hence the right-hand side
is $R_\sy\,\delta y=y'-y$, while the left-hand side is the right-hand side of
\eqref{eq:exact-chain}.
\end{proof}

For $\sW:\Mat(n_\sW,m_\sW)$, we measure how far $\sW$ has moved after $s$ steps on
the scale of the NTK parametrization, $\sqrt{m_\sW}\,\nor{W_s-W_0}_{\op}$, if
$m_\sW\in\nhidd$, and through its action on the data otherwise; in the latter case the
arguments of $\sW$ are data inputs, by the assumptions of
Subsection~\ref{subsec:ntk-setting}. Set
\[
A_t:=\max_{s\le t}\,\max\Bigl\{\max_{\sW:\,m_\sW\in\nhidd}\sqrt{m_\sW}\,\nor{W_s-W_0}_{\op},\
\max_{\sW:\,m_\sW\notin\nhidd}\ \max_{\sh,\,x}\nor{(W_s-W_0)\,h(x)}\Bigr\},
\]
where $\sh$ runs over the arguments of $\sW$ and $x$ over $\cX$, and
\[
\delta:=N^{-1/2}+S,
\qquad
v_t:=\delta A_t .
\]
Thus $A_0=0$, and $t\mapsto A_t$ is nondecreasing. The quantity $\delta$ is small: it
bounds $m^{-1/2}$ for every $m\in\nhidd$, and the entries of the rows that read the
derivatives of the nonlinearities at initialization. In this subsection, $\poly$
denotes a polynomial with nonnegative coefficients, depending only on
$\Lip(\nabla\ell)$, $\max_{i\le B}\abs{\nabla\ell(0,\gamma_i)}$ and the structural
constants of $\cT_0$, whose value may change from one occurrence to the next;
$\poly_1,\dots,\poly_4$ denote fixed polynomials of this kind, introduced in the next
lemma. It bounds the motion of every variable by $A_t$, gives a recursion for $A_t$ in which the
learning rate multiplies each step, and bounds the kernel and the one-step remainder
of the outputs.

\begin{lemma}[Laziness]
\label{lem:laziness}
Consider the execution of $\cT$ started from arbitrary values $W_0$ of the
$\Mat$-inputs, and let $\Xi$, $S$, $A_t$, $\delta$ and $v_t$ be as above. There are
polynomials $\poly_1,\poly_2,\poly_3$ in two variables and $\poly_4$ in three such
that the following hold for all $x,x'\in\cX$. Unless indicated otherwise,
$\poly_1,\poly_2,\poly_3$ are evaluated at $(\Xi,v_t)$ and $\poly_4$ at
$(\Xi,A_t,v_t)$.
\begin{enumerate}
\item[\emph{(a)}] \emph{Motion of the variables.} For $s\le t\le T$, every column
variable $\sz$ of $\cA$ and every row variable $\sr$ of the backward passes at $x$,
\[
\nor{z_s(x)-z_0(x)}\le A_t\,\poly_1,
\qquad
\nor{r_s(x)-r_0(x)}\le\delta A_t\,\poly_2 .
\]
\item[\emph{(b)}] \emph{Motion of the weights.} For $t<T$,
\[
A_{t+1}\le A_t+\eta\,(1+A_t)\,\poly_3 .
\]
\item[\emph{(c)}] \emph{Sizes and kernel.} For $t\le T$, every column variable $\sh$
of $\cA$ of hidden length and every column variable $\sz$ of $\cA$ other than the data
inputs,
\[
\nor{h_t(x)}\le\kappa_\sh\,\poly_4,
\qquad
\nor{R_{\sz,t}(x)}_F\le\poly_4,
\qquad
\max_{i\le B}\abs{\nabla\ell_{i,t}}\le\poly_4,
\]
and $\nor{\Theta_t(x,x')-\Theta_0(x,x')}_{\op}\le\delta\,\poly_4$.
\item[\emph{(d)}] \emph{One step of the outputs.} For $t<T$, the remainder $E_t(x)$
defined by
\begin{equation}
\label{eq:ntk-step}
y_{t+1}(x)-y_t(x)=-\frac\eta B\sum_{i\le B}\Theta_t(x,x_i)\,\nabla\ell_{i,t}+E_t(x)
\end{equation}
satisfies $\abs{E_t(x)}\le\eta^2\delta\,\poly_4(\Xi,A_{t+1},v_{t+1})$.
\end{enumerate}
\end{lemma}

\begin{proof}
Polynomials with nonnegative coefficients are nondecreasing in each variable on
$[0,\infty)$, and so is $t\mapsto A_t$; we use this without mention. Since
$m^{-1/2}\le N^{-1/2}\le\delta$ for $m\in\nhidd$, we have $A_t/\sqrt m\le v_t$ for such
$m$, so that $\nor{W_s-W_0}_{\op}\le v_t$ and $\nor{W_s}_{\op}\le\Xi+v_t$ for $s\le t$.
Also $S\le\delta$. All variables are evaluated at the same $x$ unless indicated, and
we prove (a), (c), (b) and (d), in this order.

\emph{(a).} Fix $s\le t$. For the columns we show, by induction over the lines of
$\cA$ in program order, that $\nor{z_s-z_0}\le A_t\,\poly(\Xi,v_t)$. Data inputs do not
move. For a \colmul\ line $\sg=\sW\sh$ with $\sW:\Mat(n,m)$ and $m\in\nhidd$,
\[
g_s-g_0=(W_s-W_0)h_s+W_0(h_s-h_0);
\]
since $\nor{h_0}\le\sqrt m\,\Xi$, $\nor{W_0}_{\op}\le\Xi$, and
$\nor{h_s-h_0}\le A_t\,\poly(\Xi,v_t)$ by induction,
\[
\nor{g_s-g_0}\le\frac{A_t}{\sqrt m}\bigl(\sqrt m\,\Xi+A_t\,\poly(\Xi,v_t)\bigr)+\Xi A_t\,\poly(\Xi,v_t)
\le A_t\,\poly(\Xi,v_t).
\]
If $m\notin\nhidd$, the argument $\sh$ is a data input, and
$\nor{g_s-g_0}=\nor{(W_s-W_0)h}\le A_t$. A \nonlin\ line $\sz=\psi(\sz_1,\dots,\sz_d)$
satisfies $\nor{z_s-z_0}\le\sum_j\nor{D_j\psi}_\infty\nor{z_{j,s}-z_{j,0}}$.

For the rows we show, by downward induction over the lines of the backward passes,
that $\nor{r_s-r_0}\le\delta A_t\,\poly(\Xi,v_t)$. Seeds do not move. For a \rowmul\
line $\su=\sv\sW$ with $\sW:\Mat(n,m)$, the output length $m$ is in $\nhidd$ by
Definition~\ref{def:fb-program}(5), and $\nor{v_0}\le\Xi$, $\sv$ being a seed or a row
of some $R_{\sg,0}(x)$; hence
\[
\nor{u_s-u_0}\le\nor{v_s-v_0}\nor{W_s}_{\op}+\nor{v_0}\nor{W_s-W_0}_{\op}
\le\nor{v_s-v_0}(\Xi+v_t)+\Xi\,\delta A_t .
\]
For a \cononlin\ line with all $\chi_i\equiv1$, that is, a sum $\sv=\sum_i\su_i$ of
contributions, the bounds add. The remaining \cononlin\ lines are
$\sv=\su\,D_j\psi(\sz_1,\dots,\sz_d)$, whose row argument $\su$ is a row of
$R_\sh(x)$ for the \nonlin\ output $\sh=\psi(\sz_1,\dots,\sz_d)$; this is why $S$ is
defined over these rows. With $\chi:=D_j\psi$, since
$\nor{u\diag(w)}\le\max_a\abs{u_a}\nor w$,
\[
\nor{v_s-v_0}\le\nor{\chi}_\infty\nor{u_s-u_0}
+S\,\Lip(\chi)\Bigl(\sum_{k\le d}\nor{z_{k,s}-z_{k,0}}^2\Bigr)^{1/2},
\]
and the last term is at most $\delta A_t\,\poly(\Xi,v_t)$ by the bound on the columns.
Summing the finitely many polynomials obtained for the lines of $\cA$ and of the
backward passes gives $\poly_1$ and $\poly_2$.

\emph{(c).} Let $t\le T$. By (a) and the definition of $\Xi$, for every column $\sh$
of hidden length $m$, for which $\kappa_\sh=\sqrt m$, every column $\sz$ other than the
data inputs, and $i\le B$,
\[
\nor{h_t}\le\sqrt m\,(\Xi+v_t\poly_1),
\qquad
\nor{R_{\sz,t}}_F\le\Xi+\sqrt{d_{\mathrm{out}}}\,v_t\poly_2,
\]
\[
\abs{\nabla\ell_{i,t}}\le\abs{\nabla\ell(0,\gamma_i)}+\Lip(\nabla\ell)\bigl(\abs{y_0(x_i)}+A_t\poly_1\bigr)
\le(1+A_t)\,\poly(\Xi,v_t).
\]
For the kernel, let $\sg=\sW\sh$ and $\sg'=\sW\sh'$ be two \colmul\ lines with
$\sW:\Mat(n,m)$, and write $h_s:=h_s(x)$, $h'_s:=h'_s(x')$, $R_s:=R_{\sg,s}(x)$ and
$R'_s:=R_{\sg',s}(x')$. If $m\in\nhidd$, by the Cauchy--Schwarz inequality and the
bounds above,
\[
\frac1m\abs{h_t^\top h'_t-h_0^\top h'_0}
\le\frac1m\bigl(\nor{h_t-h_0}\nor{h'_t}+\nor{h_0}\nor{h'_t-h'_0}\bigr)
\le\delta A_t\,\poly(\Xi,v_t),
\]
and $\tfrac1m\abs{h_t^\top h'_t}\le(\Xi+v_t\poly_1)^2$; if $m\notin\nhidd$, the product
of the data inputs does not change. Likewise
$\nor{R_tR_t'^\top-R_0R_0'^\top}_{\op}\le\nor{R_t-R_0}_F\nor{R'_t}_F+\nor{R_0}_F\nor{R'_t-R'_0}_F
\le\delta A_t\,\poly(\Xi,v_t)$ and $\nor{R_0R_0'^\top}_{\op}\le\Xi^2$. Writing
$a_tb_t-a_0b_0=(a_t-a_0)b_t+a_0(b_t-b_0)$ for each term of \eqref{eq:ntk-kernel}, a
finite sum, gives $\nor{\Theta_t(x,x')-\Theta_0(x,x')}_{\op}\le\delta A_t\,\poly(\Xi,v_t)$.
Summing the polynomials obtained gives $\poly_4$, to be enlarged in (d).

\emph{(b).} For $\sW:\Mat(n,m)$ with $m\in\nhidd$, by \eqref{eq:ntk-gd},
$\nor{ab^\top}_{\op}=\abs a\nor b$, $\abs{R^\top w}\le\nor R_F\abs w$ and the bounds in
the proof of (c),
\[
\sqrt m\,\nor{\Delta^\sW_t}_{\op}
\le\frac{\eta}{B\sqrt m}\sum_{i\le B}\sum_{\sg=\sW\sh}\nor{R_{\sg,t}(x_i)}_F\abs{\nabla\ell_{i,t}}\nor{h_t(x_i)}
\le\eta\,(1+A_t)\,\poly_3(\Xi,v_t),
\]
and likewise $\nor{\Delta^\sW_th(x)}\le\eta(1+A_t)\poly_3(\Xi,v_t)$ for the other
matrices, the data being structural constants. Since $W_{t+1}-W_0=W_t-W_0-\Delta^\sW_t$,
(b) follows.

\emph{(d).} Apply Lemma~\ref{lem:exact-chain} with $\sW=\sW_t$ and
$\Delta^\sW=\Delta^\sW_t$, so that $\sW'=\sW_{t+1}$. By \eqref{eq:ntk-gd}, the term of
the first sum in \eqref{eq:exact-chain} indexed by $\sg=\sW\sh$ is
\[
-\frac{\eta}{Bm}\sum_{i\le B}\sum_{\sg'=\sW\sh'}R_{\sg,t}(x)R_{\sg',t}(x_i)^\top\nabla\ell_{i,t}\;h'_t(x_i)^\top h_{t+1}(x).
\]
With $h_t(x)$ in place of $h_{t+1}(x)$, and since
$h'_t(x_i)^\top h_t(x)=h_t(x)^\top h'_t(x_i)$, the first sum equals
$-\frac\eta B\sum_i\Theta_t(x,x_i)\nabla\ell_{i,t}$ by \eqref{eq:ntk-kernel}. Hence
\eqref{eq:ntk-step} holds, $E_t(x)$ being the sum of the errors made in this
replacement and of the Taylor terms $R_{\sh,t}r_\sh$ of the second sum. Both are
bounded through the one-step displacements. Let $D_t:=\eta(1+A_t)\poly_3(\Xi,v_t)$,
which bounds $\sqrt m\nor{\Delta^\sW_t}_{\op}$ and $\nor{\Delta^\sW_th(x)}$ by the proof of (b). By
induction over the lines of $\cA$, for every column $\sz$,
\begin{equation}
\label{eq:one-step}
\nor{z_{t+1}(x)-z_t(x)}\le D_t\,\poly(\Xi,v_{t+1}):
\end{equation}
for $\sg=\sW\sh$ with $m\in\nhidd$,
$g_{t+1}-g_t=-\Delta^\sW_th_{t+1}+W_t(h_{t+1}-h_t)$, with
$\nor{\Delta^\sW_th_{t+1}}\le D_t\,(\Xi+v_{t+1}\poly_1)$ by the proof of (c) and
$\nor{W_t}_{\op}\le\Xi+v_t$; for $m\notin\nhidd$, $g_{t+1}-g_t=-\Delta^\sW_th$; and
\nonlin\ lines are Lipschitz. The replacement of $h_{t+1}(x)$ by $h_t(x)$ costs nothing
if $m\notin\nhidd$, $\sh$ being then a data input, and otherwise, by (c) and
\eqref{eq:one-step}, at most
\begin{multline*}
\frac{\eta}{Bm}\sum_{i\le B}\sum_{\sg'=\sW\sh'}\nor{R_{\sg,t}(x)}_F\nor{R_{\sg',t}(x_i)}_F\abs{\nabla\ell_{i,t}}\nor{h'_t(x_i)}\nor{h_{t+1}(x)-h_t(x)}\\
\le\eta\,m^{-1/2}D_t\,\poly(\Xi,A_{t+1},v_{t+1}).
\end{multline*}
For the Taylor terms, Taylor's formula with Lipschitz gradient gives, for each
coordinate $a$, $\abs{(r_\sh)_a}\le\frac12\Lip(D\psi)\sum_j(\delta z_{j,a})^2$, with
$\delta z_j:=z_{j,t+1}-z_{j,t}$. By (a), the entries of $R_{\sh,t}$ are at most
$S+\delta A_t\poly_2\le\delta(1+A_t\poly_2)$, so that, by \eqref{eq:one-step},
\[
\abs{R_{\sh,t}\,r_\sh}\le\sqrt{d_{\mathrm{out}}}\,\delta\,(1+A_t\poly_2)\,\tfrac12\Lip(D\psi)\sum_j\nor{\delta z_j}^2
\le\delta\,D_t^2\,\poly(\Xi,A_{t+1},v_{t+1}).
\]
Both errors are therefore at most $\eta^2\delta\,\poly(\Xi,A_{t+1},v_{t+1})$, since
$m^{-1/2}\le\delta$ and $D_t\le\eta\,(1+A_{t+1})\,\poly_3(\Xi,v_{t+1})$; enlarging
$\poly_4$ gives (d). The remainder is read by a row before it is estimated: a
quadratic error in the columns is harmless because the row that reads it has
coordinates of order $S$.
\end{proof}

Lemma~\ref{lem:laziness} keeps the learning rate explicit: the normalized
displacement $A_t$ of the weights obeys the scalar recursion (b), in which $\eta$
multiplies each step, and the remainder in \eqref{eq:ntk-step} is quadratic in $\eta$.
Subsection~\ref{subsec:training-time} uses this at a fixed training time $\eta T$. For
Theorem~\ref{thm:ntk} a cruder consequence suffices, and in its proof $\poly$ may also
depend on $T$ and $\eta$. Since $S\le\Xi$ and $N\ge1$, we have $\delta\le2\Xi$ and
$v_t\le2\Xi A_t$, so iterating (b) from $A_0=0$ gives $A_t\le\poly(\Xi)$ for $t\le T$.
Then (a), (c) and (d) give, for $x,x'\in\cX$, every column variable $\sz$ of $\cA$ and
every row variable $\sr$ of the backward passes,
\begin{equation}
\label{eq:laziness-poly}
\begin{gathered}
\nor{z_t(x)-z_0(x)}\le\poly(\Xi),\\
\nor{r_t(x)-r_0(x)}+\nor{\Theta_t(x,x')-\Theta_0(x,x')}_{\op}+\abs{E_s(x)}\le\poly(\Xi)\,\delta
\end{gathered}
\end{equation}
for $t\le T$ and $s<T$, while the quantities bounded by $\kappa_\sh\poly_4$ and
$\poly_4$ in (c) are at most $\kappa_\sh\poly(\Xi)$ and $\poly(\Xi)$.

The moments of $\Xi$ and $S$ rest on two standard Gaussian estimates that we borrow from \cite{vershynin2025hdp}.

\begin{lemma}[Gaussian estimates]
\label{lem:gaussian-facts}
For every $q\ge1$, the following hold with $\scc$ an absolute constant.
\begin{itemize}
\item[\emph{(i)}] If $A\in\R^{n\times m}$ has i.i.d.\ $\cN(0,1)$ entries, then
  $\nor{\nor A_{\op}}_{L^q}\le\scc\bigl(\sqrt n+\sqrt m+\sqrt q\bigr)$.
\item[\emph{(ii)}] If $\xi_1,\dots,\xi_K$, $K\ge2$, are standard normal variables, not
  necessarily independent, then
  $\nor{\max_{k\le K}\abs{\xi_k}}_{L^q}\le\scc\sqrt{q\log K}$.
\end{itemize}
\end{lemma}
\begin{proof}
We use \cite{vershynin2025hdp} for all the references that follow. A standard normal variable is subgaussian
(Example~2.6.5), with $\psi_2$ norm an absolute constant. A variable with
$\nor X_{\psi_2}\le\scc$ has $\nor X_{L^q}\le\scc\sqrt q$
(Proposition~2.6.6(ii)), and so does a variable with
$\mathbb P\{\abs X\ge u\}\le2e^{-u^2}$ for all $u\ge0$ (Proposition~2.6.1,
(i)$\Rightarrow$(ii)). (i) By Theorem~4.4.3 there is an absolute constant $c_0$
such that, for every $u>0$, with probability at least $1-2e^{-u^2}$,
$\nor A_{\op}\le c_0(\sqrt n+\sqrt m+u)$. Hence
$X:=(\nor A_{\op}/c_0-\sqrt n-\sqrt m)_+$ has the tail above, so
$\nor X_{L^q}\le\scc\sqrt q$, and $\nor A_{\op}\le c_0(\sqrt n+\sqrt m+X)$. (ii) By
Proposition~2.7.6, which does not require independence and holds for the maximum of
the absolute values, $\nor{\max_k\abs{\xi_k}}_{\psi_2}\le\scc\sqrt{\log K}$.
\end{proof}

\begin{proof}[Proof of Theorem~\ref{thm:ntk}]
 Step~1 is preparatory; (ii) is proved in Step~2, (iii) in Step~3, and (i) in
Step~4.

\emph{Step 1 (coupling and moments).} We enlarge the coupling of
Theorem~\ref{thm:main} for $\cT_0$, which satisfies \eqref{eq:main-coupling}, to carry
the $\Mat$-inputs $\sW_0$: conditionally on the finite-width execution of $\cT_0$, we
sample them, with independent randomness, from their conditional law
(Section~\ref{sec:conditional}). The pair formed by the matrices and the execution
then has its original law, so the execution is almost surely the one computed from
the matrices. We work on this space throughout: the finite-width execution of
$\cT$, $\Xi$ and $S$ are defined on it, and Lemmas~\ref{lem:exact-chain}
and~\ref{lem:laziness} hold pointwise.

We show that $\nor \Xi_{L^q}\le\scc$ for every $q<\infty$. The normalized variables of
$\cT_0$ entering $\Xi$, namely $z_0(x)/\kappa_\sz$, the rows of $R_{\sz',0}(x)$ and
$y_0(x)/\sqrt{d_{\mathrm{out}}}$, satisfy
$\nor{z_0/\kappa_\sz}_{L^q}\le\nor{\bar z/\kappa_\sz}_{L^q}+\nor{(z_0-\bar z)/\kappa_\sz}_{L^q}\le\scc$,
by \eqref{eq:linear-growth} and \eqref{eq:main-coupling}; the matrices $R_\sy=\Id$ and
$R_{\sz'}=0$ are deterministic. For the operator norms, let $\sW:\Mat(n,m)$ with
$m\in\nhidd$. The matrix $\sqrt m\,W_0\in\R^{n\times m}$ has i.i.d.\ $\cN(0,1)$
entries, so by Lemma~\ref{lem:gaussian-facts}(i)
\[\nor{\nor{W_0}_{\op}}_{L^q}\le\scc\bigl(\sqrt{n/m}+1+\sqrt{q/m}\bigr),\]
which is bounded: if $n\in\nhidd$ then $n/m\le\rho$, while if
$n\notin\nhidd$ then $n$ is an input or output dimension, hence a
structural constant. As $\Xi$ is at most $1$ plus the
sum of finitely many of these quantities, $\nor \Xi_{L^q}\le\scc$.

We show that $\nor S_{L^q}\le\scc\sqrt{\log N/N}$ for every $q<\infty$. Let $r$ be a
row of some $R_{\sh,0}(x)$, a row variable of $\cT_0$ of length $n\in\nhidd$. By
Lemma~\ref{lem:coordinatewise}, $\bar r_a=n^{-1/2}F_r(\zeta_a)$ with
$\abs{F_r(y)}\le\scc(1+\abs y)$ and $\zeta_1,\dots,\zeta_n$ i.i.d.\ $\cN(0,\Id_D)$, $D$
structural. Since $\abs{\zeta_a}\le\sqrt D\max_k\abs{\zeta_{a,k}}$ and the $nD\ge2$
coordinates $\zeta_{a,k}$ are standard normal, Lemma~\ref{lem:gaussian-facts}(ii)
gives $\nor{\max_a\abs{\zeta_a}}_{L^q}\le\scc\sqrt{qD\log(nD)}\le\scc\sqrt{\log n}$
for $n\ge2$. Hence
$\nor{\max_a\abs{\bar r_a}}_{L^q}\le\scc\,n^{-1/2}\bigl(1+\sqrt{\log n}\bigr)\le\scc\sqrt{\log n/n}$
for $n\ge3$, and, since $n\ge N\ge3$ and $s\mapsto\log s/s$ is decreasing on
$[e,\infty)$, this is at most $\scc\sqrt{\log N/N}$. Finally
$\max_a\abs{r_a-\bar r_a}\le\nor{r-\bar r}$, which is at most $\scc N^{-1/2}$ in $L^q$
by \eqref{eq:main-coupling}. Finitely many rows are involved, so
$\nor S_{L^q}\le\scc\sqrt{\log N/N}$.

 By H\"older's inequality and the moments of $\Xi$, for every random variable
$X\ge0$,
\begin{equation}
\label{eq:ntk-holder}
\nor{\poly(\Xi)\,X}_{L^p}\le\nor{\poly(\Xi)}_{L^{2p}}\nor X_{L^{2p}}\le\scc\nor X_{L^{2p}} .
\end{equation}
In particular, with $\delta=N^{-1/2}+S$ as in Lemma~\ref{lem:laziness},
$\nor{\poly(\Xi)\,\delta}_{L^p}\le\scc\sqrt{\log N/N}$, by the moments of $S$ and since
$N^{-1/2}\le\sqrt{\log N/N}$, $\log N\ge1$ for $N\ge3$.

\emph{Step 2 (proof of (ii)).} Let $\sz$ be a vector variable of $\cT_0$ of length
$n\in\nhidd$, and $t\le T$. Then
$\nor{z_t-\bar z}/\kappa_\sz\le\nor{z_t-z_0}/\kappa_\sz+\nor{z_0-\bar z}/\kappa_\sz$.
For a column, $\kappa_\sz=\sqrt n\ge\sqrt N$, so the first term is at most
$\poly(\Xi)N^{-1/2}$; for a row, $\kappa_\sz=1$ and the first term is at most
$\poly(\Xi)\,\delta$; both by \eqref{eq:laziness-poly}. Hence
\[
\max_{t\le T}\frac{\nor{z_t-\bar z}}{\kappa_\sz}\le\poly(\Xi)\,\delta+\frac{\nor{z_0-\bar z}}{\kappa_\sz}.
\]
The first term is at most $\scc\sqrt{\log N/N}$ in $L^p$ by Step~1, and the second at
most $\scc N^{-1/2}$ by \eqref{eq:main-coupling}. This proves (ii).

\emph{Step 3 (proof of (iii)).} We first compare the kernels at initialization.
Since $\varepsilon_iR_{\sg,0}(x)$ is the backward row $v_\sg(x)$ with seed
$\varepsilon_i$, the $(i,j)$ entries of $\Theta_0(x,x')$ and $\bar\Theta(x,x')$ are
$\Theta_{\varepsilon_i\varepsilon_j}(x,x')$ and
$\bar\Theta_{\varepsilon_i\varepsilon_j}(x,x')$ in the notation of \cref{cor:ntk};
its hypothesis holds, since the rows and columns involved have length in $\nhidd$ or
are inputs (seeds and data).
Bounding the maximum over the finitely many $(x,x')\in\cX^2$ and the operator norm by
sums of entries, \cref{cor:ntk} gives, for every $q<\infty$,
\begin{equation}
\label{eq:ntk-theta0}
\begin{aligned}
\nor{\max_{x,x'}\nor{\Theta_0(x,x')-\bar\Theta(x,x')}_{\op}}_{L^q}
&\le\sum_{x,x'\in\cX}\sum_{i,j\le d_{\mathrm{out}}}\nor{\Theta_{\varepsilon_i\varepsilon_j}(x,x')-\bar\Theta_{\varepsilon_i\varepsilon_j}(x,x')}_{L^q}\\
&\le\scc\sum_{m\in\nhidd}\frac1{\sqrt m}\le\scc N^{-1/2}.
\end{aligned}
\end{equation}
Let $\omega_t:=\max_{x,x'}\nor{\Theta_t(x,x')-\bar\Theta(x,x')}_{\op}$, so that
$\Omega_0:=\omega_0$ is the quantity bounded in \eqref{eq:ntk-theta0}. By the triangle
inequality and \eqref{eq:laziness-poly}, for every $t\le T$,
\begin{equation}
\label{eq:ntk-omega}
\omega_t\le\poly(\Xi)\,\delta+\Omega_0 .
\end{equation}
The right-hand side does not depend on $t$. By Step~1 and \eqref{eq:ntk-theta0}, its
$L^p$ norm is at most $\scc\sqrt{\log N/N}$. This proves (iii).

\emph{Step 4 (proof of (i)).}\ Let
$e_t:=\max_{x\in\cX}\abs{y_t(x)-\bar y_t(x)}$. Subtracting \eqref{eq:limit-dynamics}
from \eqref{eq:ntk-step}, writing
\begin{multline*}
\Theta_t(x,x_i)\nabla\ell_{i,t}-\bar\Theta(x,x_i)\nabla\ell(\bar y_t(x_i),\gamma_i)\\
=\bigl(\Theta_t-\bar\Theta\bigr)(x,x_i)\,\nabla\ell_{i,t}+\bar\Theta(x,x_i)\bigl(\nabla\ell_{i,t}-\nabla\ell(\bar y_t(x_i),\gamma_i)\bigr),
\end{multline*}
and using $\abs{\nabla\ell(y,\gamma_i)-\nabla\ell(y',\gamma_i)}\le\Lip(\nabla\ell)\abs{y-y'}$, we obtain, for
$t<T$,
\[
e_{t+1}\le(1+\eta\Lip(\nabla\ell)\vartheta)\,e_t+\eta\,\omega_t\max_i\abs{\nabla\ell_{i,t}}+\max_x\abs{E_t(x)},
\qquad
\vartheta:=\max_{x,x'}\nor{\bar\Theta(x,x')}_{\op},
\]
where $\vartheta$ is a structural constant by \eqref{eq:pairing-repr}. Iterating, as
in the discrete Gr\"onwall inequality,
\[
\max_{t\le T}e_t\le(1+\eta\Lip(\nabla\ell)\vartheta)^T\Bigl(e_0+\sum_{s<T}\bigl(\eta\,\omega_s\max_i\abs{\nabla\ell_{i,s}}+\max_x\abs{E_s(x)}\bigr)\Bigr).
\]
 Here $\max_i\abs{\nabla\ell_{i,s}}\le\poly(\Xi)$ and
$\max_x\abs{E_s(x)}\le\poly(\Xi)\,\delta$ by \eqref{eq:laziness-poly}, and $\omega_s$ is
bounded by \eqref{eq:ntk-omega}. Hence
\[
\max_{t\le T}e_t\le\scc\,e_0+\poly(\Xi)\bigl(\delta+\Omega_0\bigr).
\]
Finally $\nor{e_0}_{L^p}\le\scc N^{-1/2}$ by \eqref{eq:main-coupling}, $\sy(x)$ being a
column of $\cT_0$ with $\kappa_\sy=\sqrt{d_{\mathrm{out}}}$, and the second term is at
most $\scc\sqrt{\log N/N}$ in $L^p$ by \eqref{eq:ntk-holder}, the moments of $S$ and
\eqref{eq:ntk-theta0}. This proves (i).
\end{proof}

\subsection{Dependence on the training time}
\label{subsec:training-time}

The constant of Theorem~\ref{thm:ntk} depends on $T$ and $\eta$ separately. In
probability, the bound holds uniformly over all $T$ and $\eta$ with a given training
time $\eta T$ (Proposition~\ref{prop:fixed-time}). In $L^p$ it does not, and at a
fixed learning rate the error can be of order one after $\log_2N+O(1)$ steps
(Proposition~\ref{prop:breakdown}).

\begin{proposition}[Fixed training time]
\label{prop:fixed-time}
Under the hypotheses of Theorem~\ref{thm:ntk}, let $\tau>0$ and consider the
coupling of Step~1 of its proof, which does not depend on $T$ and $\eta$. For every
$\varepsilon>0$ there are $K,N_0<\infty$ such that, for all $N\ge N_0$, $T\in\N$ and
$\eta>0$ with $\eta T\le\tau$,
\begin{equation}
\label{eq:fixed-time-prob}
\Prob\Bigl(\max_{t\le T}\max_{x\in\cX}\abs{y_t(x)-\bar y_t(x)}>K\sqrt{\log N/N}\Bigr)\le\varepsilon .
\end{equation}
The same holds for the quantities bounded in (ii) and (iii) of
Theorem~\ref{thm:ntk}.
\end{proposition}

\begin{proof}
Let $\delta$, $A_t$, $v_t$ and $\poly_1,\dots,\poly_4$ be as in
Lemma~\ref{lem:laziness}, and recall the notations $e_t:=\max_{x\in\cX}\abs{y_t(x)-\bar y_t(x)}$ and $\Omega_0= \max_{x,x'}\nor{\Theta_0(x,x')-\bar\Theta(x,x')}_{\op}$ from the proof of
Theorem~\ref{thm:ntk}. Set
\[
\Phi_\tau:=\exp\bigl(\tau\,\poly_3(\cdot,1)\bigr),
\qquad
G_\tau:=\cur{\Phi_\tau(\Xi)\,\delta\le1}.
\]
We first prove a pathwise bound: there is a nondecreasing function
$\Psi_\tau:[1,\infty)\to[1,\infty)$, depending only on $\tau$, $\Lip(\nabla\ell)$,
$\max_{i\le B}\abs{\nabla\ell(0,\gamma_i)}$ and the structural constants of $\cT_0$,
such that on $G_\tau$, for every $T\in\N$ and $\eta>0$ with $\eta T\le\tau$,
\begin{equation}
\label{eq:fixed-time}
\max_{t\le T}e_t\le\Psi_\tau(\Xi)\,\bigl(e_0+\delta+\Omega_0\bigr).
\end{equation}
Fix $T\in\N$ and $\eta>0$ with $\eta T\le\tau$. On $G_\tau$ we claim that, for every
$t\le T$,
\begin{equation}
\label{eq:tube}
1+A_t\le\bigl(1+\eta\,\poly_3(\Xi,1)\bigr)^t\le\Phi_\tau(\Xi),
\qquad v_t\le1 .
\end{equation}
For $t=0$, $A_0=v_0=0$. If \eqref{eq:tube} holds at $t<T$, then by
Lemma~\ref{lem:laziness}(b) and the monotonicity of $\poly_3$,
\[
1+A_{t+1}\le(1+A_t)\bigl(1+\eta\,\poly_3(\Xi,v_t)\bigr)
\le\bigl(1+\eta\,\poly_3(\Xi,1)\bigr)^{t+1}\le e^{\eta T\poly_3(\Xi,1)}\le\Phi_\tau(\Xi),
\]
and $v_{t+1}=\delta A_{t+1}\le\delta\,\Phi_\tau(\Xi)\le1$ on $G_\tau$.

Let $Q_\tau:=\poly_4\bigl(\cdot,\Phi_\tau(\cdot),1\bigr)$. By
Lemma~\ref{lem:laziness}(c), (d), the triangle inequality and \eqref{eq:tube}, on
$G_\tau$ and for $t<T$, $\abs{E_t(x)}\le\eta^2\delta\,Q_\tau(\Xi)$,
$\max_i\abs{\nabla\ell_{i,t}}\le Q_\tau(\Xi)$ and
$\omega_t\le\Omega_0+\delta\,Q_\tau(\Xi)$. Inserting these bounds in the recursion of
Step~4 of the proof of Theorem~\ref{thm:ntk}, with $c:=\Lip(\nabla\ell)\,\vartheta$,
\[
e_{t+1}\le(1+\eta c)\,e_t+\eta\,Q_\tau(\Xi)\bigl(\Omega_0+\delta\,Q_\tau(\Xi)\bigr)+\eta^2\delta\,Q_\tau(\Xi).
\]
Since $\eta\sum_{k<T}(1+\eta c)^k\le\eta T\,e^{c\eta T}\le\tau e^{c\tau}$ and
$\eta\le\eta T\le\tau$, iterating gives
\[
\max_{t\le T}e_t\le e^{c\tau}e_0+\tau e^{c\tau}\bigl(Q_\tau(\Xi)\,\Omega_0+\delta\,Q_\tau(\Xi)^2+\tau\delta\,Q_\tau(\Xi)\bigr),
\]
which is \eqref{eq:fixed-time} with
$\Psi_\tau:=e^{c\tau}\bigl(1+\tau Q_\tau+\tau Q_\tau^2+\tau^2Q_\tau\bigr)$. The constant
$\vartheta$ is structural, so $\Phi_\tau$ and $\Psi_\tau$ depend only on the quantities
above.

Since $\Phi_\tau$ is nondecreasing, for every $M\ge1$ we have
$G_\tau^c\subseteq\cur{\Xi>M}\cup\cur{\delta>\Phi_\tau(M)^{-1}}$, so that, by Markov's
inequality and Step~1 of the proof of Theorem~\ref{thm:ntk},
\[
\Prob(G_\tau^c)\le\frac{\scc}M+\scc\,\Phi_\tau(M)\sqrt{\frac{\log N}N},
\]
with $\scc$ independent of $N$, $T$, $\eta$ and $M$. Letting $N\to\infty$ and then
$M\to\infty$ gives $\Prob(G_\tau^c)\to0$. Let $X:=e_0+\delta+\Omega_0$; by
\eqref{eq:main-coupling}, Step~1 and \eqref{eq:ntk-theta0},
$\E X\le\scc\sqrt{\log N/N}$. On $G_\tau\cap\cur{\Xi\le M}$, the maximum in
\eqref{eq:fixed-time-prob} is at most $\Psi_\tau(M)X$, so the probability in
\eqref{eq:fixed-time-prob} is at most
\[
\Prob(G_\tau^c)+\Prob(\Xi>M)+\Prob\Bigl(X>\frac{K}{\Psi_\tau(M)}\sqrt{\frac{\log N}N}\Bigr)
\le\frac{2\scc}M+\scc\,\Phi_\tau(M)\sqrt{\frac{\log N}N}+\frac{\scc\,\Psi_\tau(M)}K .
\]
Choosing $M$, then $K$, then $N_0$ gives \eqref{eq:fixed-time-prob}; the bound does not
depend on $T$ and $\eta$. Finally, on $G_\tau$, by Lemma~\ref{lem:laziness}(a), (c)
and \eqref{eq:tube}, $\nor{z_t-z_0}/\kappa_\sz\le\delta\,\Phi_\tau(\Xi)\,\poly_1(\Xi,1)$
for the columns of hidden length, $\nor{r_t-r_0}\le\delta\,\Phi_\tau(\Xi)\,\poly_2(\Xi,1)$
for the rows, and $\omega_t\le\Omega_0+\delta\,Q_\tau(\Xi)$ for $t\le T$; the same
argument, with \eqref{eq:main-coupling} for $z_0-\bar z$, applies to (ii) and (iii)
of Theorem~\ref{thm:ntk}.
\end{proof}

The negative result uses the simplest architecture with a hidden layer, trained
with a loss that is unbounded below.

\begin{example}[A linear network]
\label{ex:linear}
Let $\cA$ be the linear network with one hidden layer of width $N$, with input
$\sx:\Col(1)$ of value $x=1$ and output $\sy:\Col(1)$, trained on $\cX=\cur x$ with
the loss $\ell(y,\gamma_1)=-\tfrac12y^2$, for any label $\gamma_1$. Then
$\nabla\ell(y,\gamma_1)=-y$, $\Lip(\nabla\ell)=1$ and $\nabla\ell(0,\gamma_1)=0$.
Here $d_{\mathrm{out}}=1$, the seed is $\se=\varepsilon_1=1$, and one step of gradient
descent is the following program.
\begin{algorithm}[H]
\floatname{algorithm}{Program}
\caption{One step of gradient descent on a linear network with the loss $-\tfrac12y^2$}
\label{alg:linear}
\begin{algorithmic}
\Require $\sx:\Col(1)$ \Comment{data}
\Require $\sW_1:\Mat(N,1)$, \quad $\sW_2:\Mat(1,N)$
\Require $\se:\Row(1)$ \Comment{seed}
\State \algline $\sg=\sW_1\sx:\Col(N)$ \Comment{\colmul}
\State \algline $\sy=\sW_2\sg:\Col(1)$ \Comment{\colmul}
\State \algline $\sv=\se\sW_2:\Row(N)$ \Comment{\rowmul}
\State \algline $\ss=\se\sy:\Scal$ \Comment{\pairl}
\State \algline $\sk_\sg=-\ss\,\sv^\sharp:\Col(N)$ \Comment{\nonlin}
\State \algline $\sk_\sy=-\ss\,\se^\sharp:\Col(1)$ \Comment{\nonlin}
\State \algline $\sW_1'=\sW_1-\eta\,\sk_\sg\sx^\top$ \Comment{\gdl}
\State \algline $\sW_2'=\sW_2-\tfrac\eta N\,\sk_\sy\sg^\top$ \Comment{\gdl}
\State \algline lines 1--3 with $\sW_1',\sW_2'$, producing $\sg',\sy',\sv'$
\end{algorithmic}
\end{algorithm}
Lines 1--3 form the initial program $\cT_0$: line~3 is the backward pass, with
$\sv=\sv_\sg$ in the notation \eqref{eq:uv-notation}, the \rowmul\ line
$\sv\sW_1:\Row(1)$ being removed since $1\notin\nhidd$. Lines~4--8 form the update
block $\cU_0$: with $R_{\sg,0}=\sv$ and $R_{\sy,0}=1$ they are \eqref{eq:ntk-gd}, with
$m=1$ for $\sW_1$ and $m=N$ for $\sW_2$. Training for $T$ steps repeats lines~4--9
with the current matrices. The only hidden width is $N$, so $\rho=1$, and
Assumption~\ref{ass:nondeg} holds with $\lambda=1$, the only Gram matrix in it being
$\tfrac1N\E\nor{\bar g}^2=1$. Hence the example satisfies the hypotheses of
Theorem~\ref{thm:ntk}.

Since $x=1$ and $\se=1$, we have $g_t=W_{1,t}\in\R^N$ and $v_t=W_{2,t}\in\R^{1\times N}$,
so that $y_t:=y_t(x)=v_tg_t$ and $R_{\sg,t}=v_t$. In the infinite-width execution of
$\cT_0$, $\bar g$ and $\bar v$ are independent centred Gaussian vectors with
covariances $\Id_N$ and $\tfrac1N\Id_N$ (Definition~\ref{def:executions}). Hence
$\bar y\sim\cN(0,1)$, $\bar\Theta=\E\nor{\bar v}^2+\tfrac1N\E\nor{\bar g}^2=2$, and the
limiting dynamics \eqref{eq:limit-dynamics} reads $\bar y_{t+1}=(1+2\eta)\bar y_t$.
\end{example}

\begin{proposition}[Breakdown after logarithmically many steps]
\label{prop:breakdown}
In Example~\ref{ex:linear}, let $p\ge1$.
\begin{enumerate}
\item[\emph{(i)}] For every $\eta>0$ there is $C(\eta,p)<\infty$ such that, for every
$N\ge3$, every coupling of the two executions and every $T\ge\log_2N+C(\eta,p)$,
\[
\nor{y_T-\bar y_T}_{L^p}\ge1 .
\]
\item[\emph{(ii)}] For every $\tau>0$ and $N\ge3$, along $\eta=\tau/T$,
\[
\inf\nor{y_T-\bar y_T}_{L^p}\to\infty\qquad\text{as }T\to\infty,
\]
the infimum running over all couplings of the two executions.
\end{enumerate}
\end{proposition}

\begin{proof}
In \eqref{eq:ntk-kernel}, $\sW_1$ (with $m=1$) contributes $\nor{v_t}^2\,x^\top x$ and
$\sW_2$ (with $m=N$) contributes $\tfrac1N\nor{g_t}^2$, so that
$\Theta_t=\nor{v_t}^2+\nor{g_t}^2/N$. Since $\nabla\ell_{1,t}=-y_t$, lines~7 and~8 of
Program~\ref{alg:linear} read
\[
g_{t+1}=g_t+\eta\,y_t\,v_t^\top,
\qquad
v_{t+1}=v_t+\frac\eta N\,y_t\,g_t^\top,
\]
and expanding $y_{t+1}=v_{t+1}g_{t+1}$ gives
\begin{equation}
\label{eq:rem-recursion}
y_{t+1}=(1+\eta\,\Theta_t)\,y_t+\frac{\eta^2}N\,y_t^3 .
\end{equation}
By the inequality between arithmetic and geometric means and the
Cauchy--Schwarz inequality,
$\Theta_t=\nor{v_t}^2+\bigl(\nor{g_t}/\sqrt N\bigr)^2\ge2\nor{v_t}\nor{g_t}/\sqrt N\ge2\abs{y_t}/\sqrt N$,
since $y_t=v_tg_t$. All terms in
\eqref{eq:rem-recursion} have the sign of $y_t$, so
$\abs{y_{t+1}}\ge(2\eta/\sqrt N)\,y_t^2$ and, by induction,
$\abs{y_T}\ge(2\eta/\sqrt N)^{2^T-1}\abs{y_0}^{2^T}$. Conditionally on $g_0$,
$y_0\sim\cN(0,\nor{g_0}^2/N)$. For $q\ge2$ this gives
$\nor{y_0}_{L^q}=\nor{\nor{g_0}/\sqrt N}_{L^q}\nor Z_{L^q}\ge\nor Z_{L^q}$, with
$Z\sim\cN(0,1)$, since $\E\nor{g_0}^2/N=1$; and $\nor Z_{L^q}\ge\sqrt{q/e}$, by
$\E\abs Z^q=2^{q/2}\Gamma(\tfrac{q+1}2)/\sqrt\pi$ and
$\Gamma(s)\ge\sqrt{2\pi}\,s^{s-1/2}e^{-s}$. Taking $q=p\,2^T$, for every coupling
and every $T\ge1$,
\begin{equation}
\label{eq:T-lower}
\nor{y_T-\bar y_T}_{L^p}
\ge\nor{y_T}_{L^p}-\nor{\bar y_T}_{L^p}
\ge\frac{\sqrt N}{2\eta}\,\beta_T^{\,2^T}-(1+2\eta)^T\nor{Z}_{L^p},
\end{equation}
where $\beta_T:=2\eta\sqrt{p\,2^T/(eN)}$.

(i) If $2^T\ge eN/(\eta^2p)$, then $\beta_T\ge2$, and the right-hand side of
\eqref{eq:T-lower} is at least
$\tfrac{\sqrt3}{2\eta}\,2^{2^T}-(1+2\eta)^T\nor Z_{L^p}$, which is at least $1$ for
$T\ge T_1(\eta,p)$. Hence (i) holds with
$C(\eta,p):=\max\{\log_2(e/(\eta^2p)),T_1(\eta,p)\}$.

(ii) If $\eta=\tau/T$, then $\beta_T=2\tau\sqrt{p/(eN)}\,2^{T/2}/T\to\infty$ as
$T\to\infty$, while $(1+2\eta)^T\le e^{2\tau}$; hence the right-hand side of
\eqref{eq:T-lower} tends to infinity.
\end{proof}

\begin{remark}
\label{rem:T-dependence}
 In Example~\ref{ex:linear}, let $a_t:=\nor{v_t}^2$,
$b_t:=\nor{g_t}^2/N$ and $c_t:=y_t/\sqrt N$. Expanding the updates in the proof above
gives
\[
a_{t+1}=a_t+2\eta c_t^2+\eta^2c_t^2b_t,
\qquad
b_{t+1}=b_t+2\eta c_t^2+\eta^2c_t^2a_t,
\qquad
c_{t+1}=\bigl(1+\eta(a_t+b_t)\bigr)c_t+\eta^2c_t^3 ,
\]
and $\Theta_t=a_t+b_t$. This recursion does not depend on $N$; at initialization
$a_0,b_0\to1$ in probability and $\sqrt N\,c_0=y_0\to\cN(0,1)$ in law. The limiting dynamics
$\bar y_{t+1}=(1+2\eta)\bar y_t$ is its linearization at the fixed point
$(a,b,c)=(1,1,0)$, which is unstable. Hence, for a typical initialization, $c_t$
becomes of order one after $\log N/(2\log(1+2\eta))$ steps. From then on the
tangent kernel changes by order one: the network leaves the kernel regime
\cite{chizat2019lazy} and, for this loss, diverges.
We list some consequences and considerations:
\begin{enumerate}
\item[(a)] Theorem~\ref{thm:ntk}(i) bounds the left-hand side in
Proposition~\ref{prop:breakdown}(i) by $\scc(T)\sqrt{\log N/N}$ for every $N\ge3$,
with $\scc(T)$ depending also on $\eta$ and $p$. Hence $\scc(T)\ge\sqrt{N/\log N}$
whenever $3\le N\le2^{T-C(\eta,p)}$, and the largest such $N$ gives
$\scc(T)\ge c_1\,2^{T/2}T^{-1/2}$ for $T\ge C(\eta,p)+2$, with $c_1=c_1(\eta,p)>0$: the
dependence on $T$ is not an artifact of the proof. Taking $N=3$ in
\eqref{eq:T-lower} gives $\log\log\scc(T)\ge T\log2$ for $T\ge T_0(\eta,p)$; this
doubly exponential growth comes from stating Theorem~\ref{thm:ntk} with one constant
for all $N\ge3$.
\item[(b)] By Proposition~\ref{prop:breakdown}(ii), no bound in $L^p$ depends on $T$
and $\eta$ only through the training time $\eta T$, even at fixed width, whereas
Proposition~\ref{prop:fixed-time} gives such a bound in probability. The divergence
in $L^p$ comes from the initializations with $\abs{y_0}$ of order $\sqrt N$, on which,
as $\eta\to0$, the recursion above blows up before the training time $\tau$; their probability is exponentially small
in $N$.
\item[(c)] The loss of Example~\ref{ex:linear} is unbounded below, which is what lets
the outputs escape. For the quadratic loss, comparisons with the linearized dynamics
are known on time scales growing with the width \cite{boixadsera2023tight,mosig26}.
\end{enumerate}
\end{remark}

\section{Conclusion and future work}
\label{sec:conclusion}

At initialization, Theorem~\ref{thm:main} couples the forward and backward
passes of a tensor program with their infinite-width counterparts, even when
the same weight matrix is used in both passes. Under
Assumption~\ref{ass:nondeg}, the joint $L^p$ error of all normalized forward
and backward variables is at most $\scc\sum_{m\in\nhidd}m^{-1/2}$ for every
$p\ge1$. This rate is sharp in general for the full execution
(Remark~\ref{rem:optimality}). The types of the variables also explain the
form of gradient independence used in the proof. In the infinite-width
execution, every non-seed row is centred conditionally on the forward columns.
The coupling gives quantitative bounds for the empirical kernels and the
tangent kernel at initialization.

During gradient descent in the NTK parametrization, the outputs track the
limiting kernel dynamics, while the normalized hidden variables and the tangent
kernel stay close to their limits at initialization. Theorem~\ref{thm:ntk}
controls all three errors in $L^p$ at the rate $\sqrt{\log N/N}$ for a fixed
learning rate and a fixed number of steps, where $N=\min\nhidd$. The same rate
holds in probability uniformly over $\eta T\le\tau$ for each fixed $\tau>0$
(Proposition~\ref{prop:fixed-time}). A linear network trained with a negative
quadratic loss shows that the corresponding uniform $L^p$ bound can fail
(Proposition~\ref{prop:breakdown}).

\emph{Longer time horizons.}
For each fixed $\tau>0$ and $q>0$, we expect that the error remains at most
$C_{\tau,q}\sqrt{\log N/N}$ outside an event of probability $O(N^{-q})$,
uniformly over $\eta T\le\tau$. A separate question is how long the error
continues to vanish in probability as the training time grows with $N$.
At fixed learning rate, Example~\ref{ex:linear} gives an $L^p$ output error
of at least one after $\lceil\log_2N+C(\eta,p)\rceil$ steps. It remains open
whether the approximation holds in probability on this time scale under the
general hypotheses of Theorem~\ref{thm:ntk}. For networks with one hidden
layer trained by gradient flow on the quadratic loss, \cite{mosig26} proves
bounds for times growing polynomially with the width under additional
hypotheses.

\emph{Faster rates for outputs.}
The lower bound in Remark~\ref{rem:optimality} concerns the full normalized
execution. For fully connected networks, faster rates are known for a fixed
number of output coordinates under suitable non-degeneracy assumptions
\cite{trevisan2023wide,Favaro2025}. Can one obtain such rates for programs
with weight sharing and backward lines, or for the outputs after training?
The factor $\sqrt{\log N}$ in our training bound enters through the largest
coordinate of the backward rows. An estimate that uses how these rows
contribute to a fixed output may improve on the bound obtained from their
largest coordinate.

\emph{Comparable widths.}
The constant in Theorem~\ref{thm:main} can depend on the ratio $\rho$ of the
largest hidden width to the smallest. This dependence enters when a \rowmul\
line maps a row of hidden length $n$ to a row of length $m<n$. For programs
without \rowmul\ lines, the widths may grow at arbitrary relative rates
\cite{base-article}. We do not know whether the dependence on $\rho$ is
necessary for the backward pass.

\emph{Non-degeneracy.}
For $\netsor$ programs, one can remove the non-degeneracy assumption by
eliminating redundant multiplication lines. A linear relation between their
arguments in the infinite-width execution holds identically at finite width
\cite[Section~3]{base-article}. In a forward--backward program, each limiting
coordinate is still a function of the Gaussian variables at that coordinate.
This suggests that the same reduction may apply to Assumption~\ref{ass:nondeg}.
When a scalar observable feeds into a later line, however, its finite-width
fluctuations can prevent a limiting relation from holding exactly at finite
width.

\emph{Activations.}
The backward pass requires bounded and Lipschitz activation derivatives.
For ReLU, the difficulty is to control the coordinates at which a finite-width
preactivation and its infinite-width counterpart have different signs. At
those coordinates the derivatives differ by one, however close the two
preactivations are. Allowing derivatives of polynomial growth raises a
different question: how can one control the joint moments of a backward row
and the forward variables that multiply it?

\emph{Beyond the NTK regime.}
In parametrizations that allow feature learning \cite{YH21}, the normalized
hidden features can move by order one during training. The perturbation
estimate around initialization used in Section~\ref{sec:training} then no
longer controls the dynamics. Can one describe the joint infinite-width
execution when weight updates feed information from the backward pass into
later forward passes and the hidden features evolve with the outputs?

\subsection*{Acknowledgements and AI disclosure}

E.M.G. 
acknowledges the MUR FIS3 Consolidator Grant OTODDLE CUP I53C25002170001 funded by the Italian government.
The author also thanks
Dario Trevisan for the insightful discussions on the topics of the paper.

The author used Large Language Models (LLMs) to improve the clarity and grammar of the
exposition, to construct examples and to produce sketches of proofs for some of the intermediate lemmas and remarks.
Each argument was checked for correctness and rewritten in a more readable and simpler fashion.
The author takes full
responsibility for the content of the paper.

\printbibliography

@misc{base-article,
      title={Quantitative Gaussian-Process limits of Tensor Programs}, 
      author={Andrea Agazzi and Mosig García, Eloy and Dario Trevisan},
      year={2026},
      eprint={2607.06290},
      archivePrefix={arXiv},
      primaryClass={cs.LG},
      url={https://arxiv.org/abs/2607.06290}, 
}

@article{Favaro2025,
  title={Quantitative CLTs in deep neural networks},
  author={Favaro, Stefano and Hanin, Boris and Marinucci, Domenico and Nourdin, Ivan and Peccati, Giovanni},
  journal={Probability Theory and Related Fields},
  volume={191},
  number={3},
  pages={933--977},
  year={2025},
  publisher={Springer},
  doi={10.1007/s00440-025-01360-1}
}

@book{billingsley1995probability,
  author    = {Billingsley, Patrick},
  title     = {Probability and Measure},
  edition   = {3},
  publisher = {Wiley},
  address   = {New York},
  year      = {1995}
}

@Article{BasteriTrevisan2023,
author={Basteri, Andrea
and Trevisan, Dario},
title={Quantitative Gaussian approximation of randomly initialized deep neural networks},
journal={Machine Learning},
year={2024},
month={Sep},
day={01},
volume={113},
number={9},
pages={6373-6393},
issn={1573-0565},
doi={10.1007/s10994-024-06578-z},
url={https://doi.org/10.1007/s10994-024-06578-z}
}

@article{celli2026wide,
  title={Wide neural networks with general weights: convergence rate and explicit dependence on the hyper-parameters},
  author={Celli, Lucia},
  journal={arXiv preprint arXiv:2601.21539},
  year={2026}
}

@article{giovagnini2026universalitydeepneuralnetworks,
      title={Universality in Deep Neural Networks: An approach via the Lindeberg exchange principle}, 
      author={Filippo Giovagnini and Sotirios Kotitsas and Marco Romito},
      year={2026},
      journal={arxiv preprintarxiv:2605.02771}
}

@article{Lee2020,
   title={Wide neural networks of any depth evolve as linear models under gradient descent
                  *},
   volume={2020},
   ISSN={1742-5468},
   url={http://dx.doi.org/10.1088/1742-5468/abc62b},
   DOI={10.1088/1742-5468/abc62b},
   number={12},
   journal={Journal of Statistical Mechanics: Theory and Experiment},
   publisher={IOP Publishing},
   author={Lee, Jaehoon and Xiao, Lechao and Schoenholz, Samuel S and Bahri, Yasaman and Novak, Roman and Sohl-Dickstein, Jascha and Pennington, Jeffrey},
   year={2020},
   month=dec, pages={124002} }

@article{trevisan2023wide,
author = {Dario Trevisan},
title = {{Wide deep neural networks with Gaussian weights are very close to Gaussian processes}},
volume = {36},
journal = {The Annals of Applied Probability},
number = {6},
publisher = {Institute of Mathematical Statistics},
pages = {5556 -- 5600},
year = {2026},
doi = {10.1214/26-AAP2361},
URL = {https://doi.org/10.1214/26-AAP2361}
}

@inbook{villani_transport,
author = {Villani, Cédric},
year = {2008},
month = {01},
pages = {xxii+973},
title = {Optimal transport -- Old and new},
volume = {338},
doi = {10.1007/978-3-540-71050-9}
}

@misc{yang0,
      title={Scaling Limits of Wide Neural Networks with Weight Sharing: Gaussian Process Behavior, Gradient Independence, and Neural Tangent Kernel Derivation}, 
      author={Greg Yang},
      year={2020},
      eprint={1902.04760},
      archivePrefix={arXiv},
      primaryClass={cs.NE}
}

@article{girardi2025trained,
  title={Trained quantum neural networks are gaussian processes},
  author={Girardi, Filippo and De Palma, Giacomo},
  journal={Communications in Mathematical Physics},
  volume={406},
  number={4},
  pages={92},
  year={2025},
  publisher={Springer}
}

@inproceedings{melchor2025quantitative,
  title={Quantitative Convergence of Trained Quantum Neural Networks to a Gaussian Process: A. Melchor Hernandez et al.},
  author={Melchor Hernandez, Anderson and Girardi, Filippo and Pastorello, Davide and De Palma, Giacomo},
  booktitle={Annales Henri Poincar{\'e}},
  pages={1--57},
  year={2025},
  organization={Springer}
}

@misc{yang1,
      title={Tensor Programs I: Wide Feedforward or Recurrent Neural Networks of Any Architecture are Gaussian Processes}, 
      author={Greg Yang},
      year={2021},
      eprint={1910.12478},
      archivePrefix={arXiv},
      primaryClass={cs.NE},
      url={https://arxiv.org/abs/1910.12478}, 
}

@misc{yang2,
      title={Tensor Programs II: Neural Tangent Kernel for Any Architecture},
      author={Greg Yang},
      year={2020},
      eprint={2006.14548},
      archivePrefix={arXiv},
      primaryClass={cs.LG},
      url={https://arxiv.org/abs/2006.14548}
}

@inproceedings{jacot,
  title     = {Neural Tangent Kernel: Convergence and Generalization in Neural Networks},
  author    = {Jacot, Arthur and Gabriel, Franck and Hongler, Cl{\'e}ment},
  booktitle = {Advances in Neural Information Processing Systems},
  volume    = {31},
  year      = {2018}
}

@inbook{arora,
author = {Arora, Sanjeev and Du, Simon S. and Hu, Wei and Li, Zhiyuan and Salakhutdinov, Ruslan and Wang, Ruosong},
title = {On exact computation with an infinitely wide neural net},
year = {2019},
publisher = {Curran Associates Inc.},
address = {Red Hook, NY, USA},
booktitle = {Proceedings of the 33rd International Conference on Neural Information Processing Systems},
articleno = {731},
numpages = {10}
}

@article{Penrose_1955, 
title={A generalized inverse for matrices}, 
volume={51}, DOI={10.1017/S0305004100030401}, 
number={3}, 
journal={Mathematical Proceedings of the Cambridge Philosophical Society}, 
author={Penrose, R.}, 
year={1955}, 
pages={406–413}
}

@book{schurcompl,
  address = {New York},
  author = {Zhang, Fuzhen},
  doi = {10.1007/b105056},
  isbn = {0387242716 9780387242712 0387242732 9780387242736 1280337451 9781280337451},
  publisher = {Springer},
  refid = {62873009},
  series = {Numerical Methods and Algorithms},
  title = {The {Schur} Complement and its Applications},
  volume = 4,
  year = 2005
}

@article{greville,
 ISSN = {00361445},
 URL = {http://www.jstor.org/stable/2028054},
 author = {T. N. E. Greville},
 journal = {SIAM Review},
 number = {1},
 pages = {15--22},
 publisher = {Society for Industrial and Applied Mathematics},
 title = {Some Applications of the Pseudoinverse of a Matrix},
 urldate = {2026-03-16},
 volume = {2},
 year = {1960}
}

@Article{Rosenthal1970,
author={Rosenthal, Haskell P.},
title={On the subspaces of {$L^p$} ({$p>2$}) spanned by sequences of independent random variables},
journal={Israel Journal of Mathematics},
year={1970},
month={Sep},
day={01},
volume={8},
number={3},
pages={273-303},
issn={1565-8511},
doi={10.1007/BF02771562},
url={https://doi.org/10.1007/BF02771562}
}

@misc{mosig26,
      title={Quantitative convergence of trained single layer neural networks to Gaussian processes}, 
      author={Mosig García, Eloy and Andrea Agazzi and Dario Trevisan},
      year={2026},
      eprint={2509.24544},
      archivePrefix={arXiv},
      primaryClass={stat.ML},
      url={https://arxiv.org/abs/2509.24544},
}

@inproceedings{hanin2020finite,
  author    = {Hanin, Boris and Nica, Mihai},
  title     = {Finite Depth and Width Corrections to the Neural Tangent Kernel},
  booktitle = {International Conference on Learning Representations},
  year      = {2020}
}

@inproceedings{yang2021tp2b,
  title={Tensor Programs {IIb}: Architectural Universality of Neural Tangent Kernel Training Dynamics},
  author={Yang, Greg and Littwin, Etai},
  booktitle={Proceedings of the 38th International Conference on Machine Learning},
  series={Proceedings of Machine Learning Research},
  volume={139},
  pages={11762--11772},
  publisher={PMLR},
  year={2021}
}

@Inbook{Ando2005,
author="Ando, Tsuyoshi",
editor="Zhang, Fuzhen",
title="Schur Complements and Matrix Inequalities: Operator-Theoretic Approach",
bookTitle="The Schur Complement and Its Applications",
year="2005",
publisher="Springer US",
address="Boston, MA",
pages="137--162",
isbn="978-0-387-24273-6",
doi="10.1007/0-387-24273-2\_6",
url="https://doi.org/10.1007/0-387-24273-2\_6"
}

@book{rao1973linear,
  title={Linear Statistical Inference and its Applications},
  author={Rao, Calyampudi Radhakrishna},
  edition={2nd},
  year={1973},
  publisher={John Wiley \& Sons}
}

@book{vershynin2025hdp,
  author    = {Vershynin, Roman},
  title     = {High-Dimensional Probability: An Introduction with Applications in Data Science},
  edition   = {2},
  publisher = {Cambridge University Press},
  year      = {2025},
  note      = {To appear; pre-publication version of November 28, 2025}
}

@inproceedings{chizat2019lazy,
  author    = {Chizat, L{\'e}na{\"\i}c and Oyallon, Edouard and Bach, Francis},
  title     = {On Lazy Training in Differentiable Programming},
  booktitle = {Advances in Neural Information Processing Systems},
  volume    = {32},
  year      = {2019}
}

@InProceedings{YH21,
  title = 	 {Tensor Programs IV: Feature Learning in Infinite-Width Neural Networks},
  author =       {Yang, Greg and Hu, Edward J.},
  booktitle = 	 {Proceedings of the 38th International Conference on Machine Learning},
  pages = 	 {11727--11737},
  year = 	 {2021},
  editor = 	 {Meila, Marina and Zhang, Tong},
  volume = 	 {139},
  series = 	 {Proceedings of Machine Learning Research},
  month = 	 {18--24 Jul},
  publisher =    {PMLR},
  url = 	 {https://proceedings.mlr.press/v139/yang21c.html}
}

@book{neal1996bayesian,
  author    = {Neal, Radford M.},
  title     = {Bayesian Learning for Neural Networks},
  series    = {Lecture Notes in Statistics},
  volume    = {118},
  publisher = {Springer},
  address   = {New York},
  year      = {1996},
  doi       = {10.1007/978-1-4612-0745-0}
}

@inproceedings{matthews2018gaussian,
  author    = {de G. Matthews, Alexander G. and Hron, Jiri and Rowland, Mark and Turner, Richard E. and Ghahramani, Zoubin},
  title     = {Gaussian Process Behaviour in Wide Deep Neural Networks},
  booktitle = {International Conference on Learning Representations},
  year      = {2018}
}

@inproceedings{lee2018deep,
  author    = {Lee, Jaehoon and Bahri, Yasaman and Novak, Roman and Schoenholz, Samuel S. and Pennington, Jeffrey and Sohl-Dickstein, Jascha},
  title     = {Deep Neural Networks as {G}aussian Processes},
  booktitle = {International Conference on Learning Representations},
  year      = {2018}
}

@inproceedings{novak2019bayesian,
  author    = {Novak, Roman and Xiao, Lechao and Lee, Jaehoon and Bahri, Yasaman and Yang, Greg and Hron, Jiri and Abolafia, Daniel A. and Pennington, Jeffrey and Sohl-Dickstein, Jascha},
  title     = {Bayesian Deep Convolutional Networks with Many Channels are {G}aussian Processes},
  booktitle = {International Conference on Learning Representations},
  year      = {2019}
}

@inproceedings{garrigaalonso2019deep,
  author    = {Garriga-Alonso, Adri{\`a} and Rasmussen, Carl Edward and Aitchison, Laurence},
  title     = {Deep Convolutional Networks as Shallow {G}aussian Processes},
  booktitle = {International Conference on Learning Representations},
  year      = {2019}
}

@inproceedings{hron2020infinite,
  author    = {Hron, Jiri and Bahri, Yasaman and Sohl-Dickstein, Jascha and Novak, Roman},
  title     = {Infinite Attention: {NNGP} and {NTK} for Deep Attention Networks},
  booktitle = {Proceedings of the 37th International Conference on Machine Learning},
  series    = {Proceedings of Machine Learning Research},
  volume    = {119},
  publisher = {PMLR},
  year      = {2020}
}

@article{hanin2023random,
  author  = {Hanin, Boris},
  title   = {Random Neural Networks in the Infinite Width Limit as {G}aussian Processes},
  journal = {The Annals of Applied Probability},
  volume  = {33},
  number  = {6A},
  pages   = {4798--4819},
  year    = {2023},
  doi     = {10.1214/23-AAP1933}
}

@inproceedings{bracale2021largewidth,
  author    = {Bracale, Daniele and Favaro, Stefano and Fortini, Sandra and Peluchetti, Stefano},
  title     = {Large-Width Functional Asymptotics for Deep {G}aussian Neural Networks},
  booktitle = {International Conference on Learning Representations},
  year      = {2021}
}

@inproceedings{du2019graph,
  author    = {Du, Simon S. and Hou, Kangcheng and P{\'o}czos, Barnab{\'a}s and Salakhutdinov, Ruslan and Wang, Ruosong and Xu, Keyulu},
  title     = {Graph Neural Tangent Kernel: Fusing Graph Neural Networks with Graph Kernels},
  booktitle = {Advances in Neural Information Processing Systems},
  volume    = {32},
  year      = {2019}
}

@inproceedings{alemohammad2021recurrent,
  author    = {Alemohammad, Sina and Wang, Zichao and Balestriero, Randall and Baraniuk, Richard},
  title     = {The Recurrent Neural Tangent Kernel},
  booktitle = {International Conference on Learning Representations},
  year      = {2021}
}

@inproceedings{du2019gradient,
  author    = {Du, Simon S. and Zhai, Xiyu and P{\'o}czos, Barnab{\'a}s and Singh, Aarti},
  title     = {Gradient Descent Provably Optimizes Over-parameterized Neural Networks},
  booktitle = {International Conference on Learning Representations},
  year      = {2019}
}

@inproceedings{allenzhu2019convergence,
  author    = {Allen-Zhu, Zeyuan and Li, Yuanzhi and Song, Zhao},
  title     = {A Convergence Theory for Deep Learning via Over-Parameterization},
  booktitle = {Proceedings of the 36th International Conference on Machine Learning},
  series    = {Proceedings of Machine Learning Research},
  volume    = {97},
  pages     = {242--252},
  publisher = {PMLR},
  year      = {2019}
}

@article{zou2020gradient,
  author  = {Zou, Difan and Cao, Yuan and Zhou, Dongruo and Gu, Quanquan},
  title   = {Gradient Descent Optimizes Over-parameterized Deep {ReLU} Networks},
  journal = {Machine Learning},
  volume  = {109},
  number  = {3},
  pages   = {467--492},
  year    = {2020},
  doi     = {10.1007/s10994-019-05839-6}
}

@inproceedings{schoenholz2017deep,
  author    = {Schoenholz, Samuel S. and Gilmer, Justin and Ganguli, Surya and Sohl-Dickstein, Jascha},
  title     = {Deep Information Propagation},
  booktitle = {International Conference on Learning Representations},
  year      = {2017}
}

@inproceedings{pennington2017resurrecting,
  author    = {Pennington, Jeffrey and Schoenholz, Samuel S. and Ganguli, Surya},
  title     = {Resurrecting the Sigmoid in Deep Learning through Dynamical Isometry: Theory and Practice},
  booktitle = {Advances in Neural Information Processing Systems},
  volume    = {30},
  year      = {2017}
}

@inproceedings{yaida2020nongaussian,
  author    = {Yaida, Sho},
  title     = {Non-{G}aussian Processes and Neural Networks at Finite Widths},
  booktitle = {Proceedings of The First Mathematical and Scientific Machine Learning Conference},
  series    = {Proceedings of Machine Learning Research},
  volume    = {107},
  publisher = {PMLR},
  year      = {2020}
}

@inproceedings{dyer2020asymptotics,
  author    = {Dyer, Ethan and Gur-Ari, Guy},
  title     = {Asymptotics of Wide Networks from {F}eynman Diagrams},
  booktitle = {International Conference on Learning Representations},
  year      = {2020}
}

@inproceedings{huang2020dynamics,
  author    = {Huang, Jiaoyang and Yau, Horng-Tzer},
  title     = {Dynamics of Deep Neural Networks and Neural Tangent Hierarchy},
  booktitle = {Proceedings of the 37th International Conference on Machine Learning},
  series    = {Proceedings of Machine Learning Research},
  volume    = {119},
  pages     = {4542--4551},
  publisher = {PMLR},
  year      = {2020}
}

@book{roberts2022principles,
  author    = {Roberts, Daniel A. and Yaida, Sho and Hanin, Boris},
  title     = {The Principles of Deep Learning Theory},
  publisher = {Cambridge University Press},
  year      = {2022}
}

@inproceedings{eldan2021nonasymptotic,
  author    = {Eldan, Ronen and Mikulincer, Dan and Schramm, Tselil},
  title     = {Non-asymptotic Approximations of Neural Networks by {G}aussian Processes},
  booktitle = {Proceedings of Thirty Fourth Conference on Learning Theory},
  series    = {Proceedings of Machine Learning Research},
  volume    = {134},
  pages     = {1754--1775},
  publisher = {PMLR},
  year      = {2021}
}

@inproceedings{klukowski2022rate,
  author    = {Klukowski, Adam},
  title     = {Rate of Convergence of Polynomial Networks to {G}aussian Processes},
  booktitle = {Proceedings of Thirty Fifth Conference on Learning Theory},
  series    = {Proceedings of Machine Learning Research},
  volume    = {178},
  publisher = {PMLR},
  year      = {2022}
}

@article{cammarota2024quantitative,
  author  = {Cammarota, Valentina and Marinucci, Domenico and Salvi, Michele and Vigogna, Stefano},
  title   = {A Quantitative Functional Central Limit Theorem for Shallow Neural Networks},
  journal = {Modern Stochastics: Theory and Applications},
  volume  = {11},
  number  = {1},
  pages   = {85--108},
  year    = {2024},
  doi     = {10.15559/23-VMSTA238}
}

@misc{wiederhold2026lifting,
  author        = {Wiederhold, Luis and Ayday, Nil and Ghoshdastidar, Debarghya},
  title         = {Lifting Finite-Sample {G}aussian Approximation of Wide Neural Networks to Functional Convergence},
  year          = {2026},
  eprint        = {2610.18166},
  archivePrefix = {arXiv}
}

@article{balasubramanian2024gaussian,
  author  = {Balasubramanian, Krishnakumar and Goldstein, Larry and Ross, Nathan and Salim, Adil},
  title   = {{G}aussian Random Field Approximation via {S}tein's Method with Applications to Wide Random Neural Networks},
  journal = {Applied and Computational Harmonic Analysis},
  volume  = {72},
  pages   = {101668},
  year    = {2024},
  doi     = {10.1016/j.acha.2024.101668}
}

@inproceedings{bordino2024nonasymptotic,
  author    = {Bordino, Alberto and Favaro, Stefano and Fortini, Sandra},
  title     = {Non-asymptotic Approximations of {G}aussian Neural Networks via Second-Order {P}oincar{\'e} Inequalities},
  booktitle = {Proceedings of the 6th Symposium on Advances in Approximate Bayesian Inference},
  series    = {Proceedings of Machine Learning Research},
  volume    = {253},
  pages     = {45--78},
  publisher = {PMLR},
  year      = {2024}
}

@article{apollonio2025normal,
  author  = {Apollonio, Nicola and De Canditiis, Daniela and Franzina, Giovanni and Stolfi, Paola and Torrisi, Giovanni Luca},
  title   = {Normal Approximation of Random {G}aussian Neural Networks},
  journal = {Stochastic Systems},
  volume  = {15},
  number  = {1},
  pages   = {88--110},
  year    = {2025},
  doi     = {10.1287/stsy.2023.0033}
}

@misc{celli2025entropic,
  author        = {Celli, Lucia and Peccati, Giovanni},
  title         = {Entropic Bounds for Conditionally {G}aussian Vectors and Applications to Neural Networks},
  year          = {2025},
  eprint        = {2504.08335},
  archivePrefix = {arXiv}
}

@article{carvalho2023wide,
title = {Wide neural networks: From non-Gaussian random fields at initialization to the NTK geometry of training},
journal = {Journal of Mathematical Analysis and Applications},
volume = {566},
number = {1},
pages = {131123},
year = {2027},
issn = {0022-247X},
doi = {https://doi.org/10.1016/j.jmaa.2026.131123},
url = {https://www.sciencedirect.com/science/article/pii/S0022247X26007353},
author = {Luís Carvalho and João L. Costa and José Mourão and Gonçalo Oliveira}
}

@misc{terjek2025mlps,
  author       = {Terj{\'e}k, D{\'a}vid and Gonz{\'a}lez-S{\'a}nchez, Diego},
  title        = {{MLPs} at the {EOC}: Concentration of the {NTK}},
  year         = {2025},
  eprint       = {2501.14724},
  archivePrefix= {arXiv},
  primaryClass = {cs.LG}
}

@misc{zhou2026minimax,
  author       = {Zhou, Junyu and Wang, Puyu and Wagner, Dennis and Lei, Yunwen and Kloft, Marius and Ying, Yiming},
  title        = {Minimax-Optimal Generalization Bounds for Smooth Deep Neural Networks Trained by (Stochastic) Gradient Descent},
  year         = {2026},
  eprint       = {2606.06772},
  archivePrefix= {arXiv},
  primaryClass = {stat.ML}
}

@misc{boixadsera2023tight,
  author       = {Boix-Adser{\`a}, Enric and Littwin, Etai},
  title        = {Tight conditions for when the {NTK} approximation is valid},
  year         = {2023},
  eprint       = {2305.13141},
  archivePrefix= {arXiv},
  primaryClass = {cs.LG}
}

@article{balasubramanian2025universality,
author = {Krishnakumar Balasubramanian and Nathan Ross},
title = {{Finite-dimensional Gaussian approximation for deep neural networks: Universality in random weights}},
volume = {32},
journal = {Bernoulli},
number = {4},
publisher = {Bernoulli Society for Mathematical Statistics and Probability},
pages = {3042 -- 3062},
year = {2026},
doi = {10.3150/26-BEJ1978},
URL = {https://doi.org/10.3150/26-BEJ1978}
}
\end{document}